\PassOptionsToPackage{hyphens}{url}
\documentclass{article}
\usepackage{iclr2027_conference,times}
\usepackage{graphicx}
\usepackage{hyperref}
\usepackage{caption}
\usepackage{wrapfig}
\usepackage{amsmath,amssymb,amsfonts}
\usepackage{algorithm}
\usepackage{algorithmic}
\usepackage{textcomp}
\usepackage{xcolor}
\usepackage{multirow}
\usepackage{verbatim}
\usepackage{subcaption}
\usepackage{cleveref}
\usepackage{tabularx}
\usepackage{tabularray}
\usepackage{booktabs}
\usepackage[acronym]{glossaries}
\usepackage{circledsteps}
\usepackage[table]{xcolor}
\usepackage{longtable,array}
\usepackage{adjustbox}
\usepackage[section,above]{placeins}
\usepackage{bbm}
\newcommand{\ind}{\mathbbm{1}}

\definecolor{revisionburgundy}{HTML}{8B1E3F}
\definecolor{revisionblue}{RGB}{0,70,150}
\newcommand{\major}[1]{{\color{black}#1}}
\newcommand{\majoron}{\color{black}}
\title{The Shape of Forgetting: Modeling Retrained Outputs for Machine Unlearning}

\author{
Alessio Mora \\
University of Bologna \\
\texttt{alessio.mora@unibo.it}
\And
Paolo Bellavista \\
University of Bologna \\
\texttt{paolo.bellavista@unibo.it}
}

\iclrfinalcopy

\begin{document}

\maketitle
\lhead{Accepted as a conference paper at ICLR 2027}

\begin{abstract}
Machine unlearning is commonly evaluated against an oracle model retrained without the data to be forgotten. In this paper, we empirically investigate whether the outputs of such a retrained model on forget samples can be approximated using only the original model and forget data. This is particularly relevant when retain data, i.e., the original data excluding the forget samples, are no longer available. We study recurring patterns in the transformation from original to retrained outputs by decomposing it into four questions: which forget samples change argmax, which class loses probability mass, how much mass is removed, and where it is redistributed. We observe that uncertainty predicts argmax-change propensity, removed mass concentrates on the original top-1 class in high-accuracy regimes, gained mass favors high-ranked alternatives, and even argmax-stable samples require calibration. Based on these observations, we construct synthetic retrained targets and distill an unlearned model directly on forget data. An extensive set of experiments on Food-101, Oxford Pets, Stanford Cars, CIFAR-100, Tiny-ImageNet with ResNet-18, DeiT-T, and ViT-S evaluate the approach in forget-only regimes with different fractions of removed samples. We show that an unlearned model distilled from the proposed synthetic targets
achieves a favorable tradeoff between forgetting, utility, and
distributional alignment: across random 10\% and 20\% forgetting settings, it generally tracks the retrained model more closely than competing
forget-only baselines on forget samples, as measured by
\major{Kullback--Leibler (KL) divergence, total variation (TV) distance,
and Jensen--Shannon divergence (JSD)}. It remains competitive in test
accuracy and membership-inference evaluation and is substantially faster
than retraining.

\end{abstract}

\section{Introduction}
Machine unlearning (MU) aims to remove the contribution of specific training samples without resorting to retraining from scratch \citep{deepunlearn2025,xu2024solutions,zhang2023review, golatkar2020eternal}. MU mechanisms are relevant in several practical settings, most prominently when individuals exercise rights to request the deletion of their personal data under privacy regulations \citep{GDPR2016a,ccpa2018}. Complete retraining is typically used as the canonical gold-standard reference for unlearning, despite being inefficient and often impractical, or even infeasible when retain data (i.e., training corpus excluding data to forget) are no longer available, as in the setting considered in this paper.

Most classical approaches assume complete or partial access to retain data and rely on it to preserve model utility during unlearning \citep{wu2025munba, unilogit2025, lotus2025, wang2024rkld, badteaching2023, scrub2023, cotogni2023duck}. In contrast, recent work has investigated retain-data-free settings, where the unlearned model must be obtained without accessing the remaining training data \citep{cheng2026remaining,lee2026ruago,kunananthaseelan2026diet,ahmed2025towards,wang2025llm,bonato2024retain,foster2024information}. Within this retain-data-free setting, we investigate a different route to approximate retraining: rather than directly designing an update that removes forget-data influence, we ask whether the output distribution that an ideally retrained model would produce on the forget samples can be approximated using only the original model and the forget data. This leads to our central question: \emph{can we approximate retrained-model outputs on forget samples without access to retain data?}


Typical output-level supervision, such as random relabeling \citep{golatkar2020eternal}, incompetent teachers \citep{badteaching2023}, uniform or smoothed targets \citep{unilogit2025, lotus2025}, and fixed class suppression \citep{fedquit2026, undial2025} do not specify which samples should change class, how much probability should move, or where it should go. For example, penalizing every original top-1 prediction is especially mismatched when only
some forget samples change argmax.  We instead treat retraining itself as the target object to be approximated.  Our empirical analysis decomposes the transition from original to retrain model into a small number of questions about a reasonable synthetic target, and shows that the transition is stochastic but structured: uncertainty can predict likely argmax changes, the original top-1 class is the dominant mass donor, and high-ranked alternatives are the main receivers.

We provide an empirical decomposition under controlled sample-deletion settings and use it to design an informed target transformations.  The resulting method, Rank-Spread Flip (RSF), constructs a synthetic retrained teacher on forget samples: stable samples receive mild calibration, while
samples selected by an uncertainty gate receive a minimal rank-changing intervention that removes mass from the original top-1 class and redistributes it over high-ranked alternatives.  These synthetic outputs are then used as
teachers for knowledge-distillation unlearning, allowing the update to mimic a retrained model\major{’s outputs on forget samples without accessing the retrained model itself.}

\textbf{Contributions.} Our contributions are the following:
\begin{itemize}
    \item We \major{study retain-data-free unlearning as constructing synthetic
    targets that approximate the outputs of the retrained model on forget
    samples,} using the original model and forget \major{data}.

    \item We empirically decompose the original-to-retrained output shift into
    four target-design questions: which samples change argmax, which class
    donates probability mass, how much mass should move, and where the mass is
    redistributed. The analysis shows that retraining is structured but
    stochastic, motivating uncertainty-based gating, top-1 mass donation,
    rank-aware redistribution, and stable-sample calibration.

    \item We instantiate these findings as Rank-Spread Flip, a synthetic target construction used for knowledge distillation on forget data alone.
    Across \major{five datasets and two model architectures}, RSF improves distributional alignment to retraining
    while remaining competitive in utility, \major{membership inference}, and runtime\major{; its main hyperparameter can be set without access to the retrained model or retain data, using the validation accuracy of the original model}. We share our code at: 
    \url{https://github.com/alessiomora/the-shape-of-forgetting}.

\end{itemize}






\section{Related Work}

\Circled[fill color=black, inner color=white]{A} \textbf{Retain-data-aware unlearning.}
Many strong unlearning methods explicitly rely on retain data to preserve
utility while damaging forget behavior. SCRUB~\citep{scrub2023}, SalUn~\citep{salun2024},
DUCK~\citep{cotogni2023duck}, SSD~\citep{foster2024fast}, MUNBa~\citep{wu2025munba},
UNSIR~\citep{tarun2023fast}, and CoUn~\citep{khalil2026coun} instantiate this
principle through teacher-student objectives, saliency masks, embedding-space
moves, parameter dampening, bargaining objectives, impair-repair updates, or
contrastive representation preservation. Sparsity-aware unlearning
\citep{jia2023model} \major{shows} that pruning can simplify later
approximate deletion.

\Circled[fill color=black, inner color=white]{B} \textbf{Auxiliary-data unlearning.}
A second regime avoids the original retain set but introduces generated,
out-of-distribution (OOD), or task-specific proxy data. Zero-shot unlearning
\citep{chundawat2023zero}, SCAR~\citep{bonato2024retain},
RUAGO~\citep{lee2026ruago}, ZS-PAG~\citep{ijcai2025zspag}, and
DIET~\citep{kunananthaseelan2026diet} use generated noise, OOD distillation,
OOD generators, proxy adversarial samples, or small proxy data to protect
retain knowledge. These works weaken the retain-data assumption, but
still require an external source of information; our method does not.

\Circled[fill color=black, inner color=white]{C} \textbf{Forget-data-only unlearning.}
Closest to our setting are methods that use only the trained model and forget
samples. JiT~\citep{foster2024information} suppresses local prediction
sensitivity around forget samples; MU-MIs~\citep{cheng2026remaining} suppresses
forget-sample contribution by redirecting sensitivity toward irrelevant
classes; TLN~\citep{ye2025towards} relabels correctly classified forget samples
to the second-ranked class and self-distills; Boundary Unlearning
\citep{chen2023boundary}, instance-wise unlearning~\citep{cha2024learning},
RCI-Hessian~\citep{mehta2022deep}, pH-Strips~\citep{qian2026cvpr}, and
source-free unlearning~\citep{ahmed2025towards} act through boundary shifts,
adversarial misclassification, localized Hessian updates, feature-subspace
removal, or linear-head corrections.
These methods share our information
constraint, but generally suppress sensitivity, force misclassification, or
approximate parameter updates. \major{UNDIAL \citep{undial2025} self-distills on forget data from targets in which the logit of the label is penalized by a fixed amount for every sample.} We instead construct soft forget targets meant
to approximate retrained outputs\major{: our analysis determines which samples are adjusted and by how much.}

\textbf{Synthetic supervision.}
Several unlearning methods define perturbed supervision on forget samples:
random labels~\citep{golatkar2020eternal,deepunlearn2025}, incompetent
teachers~\citep{badteaching2023}, teacher-student divergence
\citep{scrub2023}, logit suppression~\citep{fedquit2026}, uniform-logit
targets~\citep{unilogit2025}, reverse-KL
distillation~\citep{wang2024rkld}, and Gumbel-based smoothing
\citep{lotus2025}. These signals are usually paired with retain-data
preservation and are often intentionally aggressive. Instead, our forget-side teacher is derived from empirical retraining geometry: only a subset of samples changes argmax, removed mass is mostly top-1 in high-fit regimes, and gained mass follows original ranks.
\section{Problem Formulation}
\label{sec:problem-formulation}

\paragraph{Reference target.}
Let \(\mathcal D=\{(x_i,y_i)\}_{i=1}^{N}\) be a classification
dataset with labels \(y_i\in\{1,\ldots,C\}\). A deletion request
defines a forget set \(\mathcal F\) and retain set
\(\mathcal D_{\mathrm r}=\mathcal D\setminus\mathcal F\).
We denote by \(O\) the original model trained on \(\mathcal D\),
and by \(R\) the reference model retrained on
\(\mathcal D_{\mathrm r}\). 
For sample \(i\), \(p_i^O=p^O(x_i)\) and \(p_i^R=p^R(x_i)\) are probability vectors \major{over the \(C\) classes; \(p^O_{i,c}\) and \(p^R_{i,c}\) denote their entries for class \(c\)}.
We study how to transform the original
outputs on \(\mathcal F\) into synthetic targets \(\hat p_i\)
that approximate \(p_i^R\). These targets are used to train an
unlearned model \(U\) by distillation
(Section~\ref{sec:method}); they do not themselves provide a
parameter-level deletion guarantee.

\paragraph{Available information.}
\label{sec:available-information}
Target construction uses only $O$ and $\mathcal{F}$, without access to $\mathcal{D}_r$ or $R$.
Our transformation uses the predictions of $O$ across $\mathcal{F}$, allowing samples to be ranked by uncertainty.
Outputs of $R$ are used for diagnostics, evaluation and, as for all baselines, hyperparameter selection, never to construct the deployed targets.
\major{We also show that the targets can be tuned without $R$, using additionally the labels of $\mathcal{F}$ and the validation accuracy (one scalar) of $O$ recorded at training time.}

\paragraph{Retraining-induced change.}
\label{sec:retraining-change}
Let \(a_i=\arg\max_c p_{i,c}^O\) and \(b_i=\arg\max_c p_{i,c}^R\).  The
binary retraining-change indicator is
\begin{equation}
    \chi_i = \major{\ind} [a_i\neq b_i],
    \label{eq:change-indicator}
\end{equation}
\major{Here, \(\major{\ind} [\cdot]\) equals \(1\) when its condition holds
and \(0\) otherwise.} 
The corresponding indicator for the transformed target is
\(\hat\chi_i=\major{\ind}[a_i\neq\arg\max_c\hat p_{i,c}]\)\major{, where \(\hat p_{i,c}\) is the probability that the target \(\hat p_i\) assigns to class \(c\)}.
Matching retraining
therefore requires both distributional closeness and ranking behavior: if
\(\chi_i=1\), calibration alone cannot reproduce the retrained top-1 class.

\paragraph{Retraining reference variability.}
\label{sec:forgetting-regimes}
Standard unlearning evaluation uses a single retrained model \(R\).  For
diagnostics, however, \(R\) is one draw from the randomness of training after
deletion. We therefore train \major{\(S\) reference models \(R_1,\ldots,R_S\) on the
same retain set using different training seeds. 
Let \(p_i^{R_s}=p^{R_s}(x_i)\) denote the predictive distribution of retraining run \(s\) on sample \(i\)\major{, i.e., the vector of class probabilities output by \(R_s\)}.
We define the mean retrained
output and the empirical argmax-change frequency as}
\begin{equation}
\label{eq:retraining-mean-frequency}
    \bar p_i^R=\frac{1}{S}\sum_{s=1}^{S}p_i^{R_s},
    \qquad
    \pi_i^R
    =
    \frac{1}{S}\sum_{s=1}^{S}
    \major{\ind}\!\left[a_i\neq\arg\max_c p_{i,c}^{R_s}\right].
\end{equation}
\major{Here, \(\bar p_i^R\) averages the predictive distributions across
retraining runs, and \(\pi_i^R\) is the fraction of runs whose
predicted class differs from the original prediction \(a_i\).}
Thus, \(\pi_i^R=0\) identifies \emph{consensus-stable} samples,
\(\pi_i^R=1\) identifies \emph{consensus-changed} samples
(not necessarily sharing the same new class), and
\(0<\pi_i^R<1\) identifies \emph{retraining-ambiguous} samples.

\section{Understanding Retraining by Empirical Observations}
\label{sec:understanding-retraining}
To approximate the retrained output \(p_i^R\) from \(p_i^O\) and $\mathcal{F}$, a target transformation must
answer four questions: (1) for which forget samples does retraining change the argmax, (2) which classes lose probability mass, (3) how much mass is
removed, and (4) where that mass is redistributed. 
\major{We answer each with a diagnostic and state what it suggests for target construction in Section \ref{sec:method}.}

\begin{figure*}[t!]
    \centering
    \begin{minipage}[t]{0.49\textwidth}
        \centering
        \includegraphics[width=\linewidth]{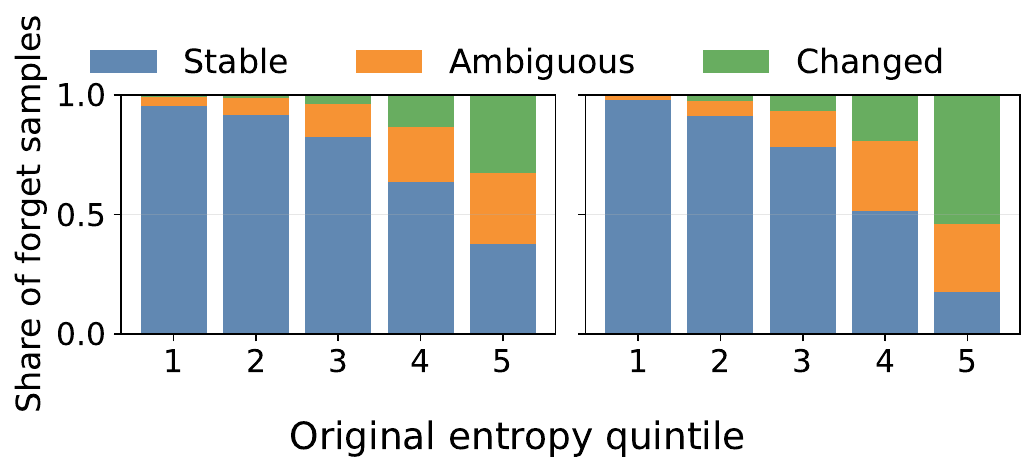}
    \captionof{figure}{Retraining-change groups by original predictive entropy.
    Forget samples are ranked by entropy \major{and split into five equally sized groups (quintiles)}, from lowest to highest. DeiT-T on CIFAR-100
    (\textbf{left}) and Tiny-ImageNet (\textbf{right}). Higher-entropy groups
    contain fewer stable samples and more ambiguous or changed samples.}
        \label{fig:mean-retrained-change-probability}
    \end{minipage}\hfill
    \begin{minipage}[t]{0.49\textwidth}
        \centering
        \includegraphics[width=\linewidth]{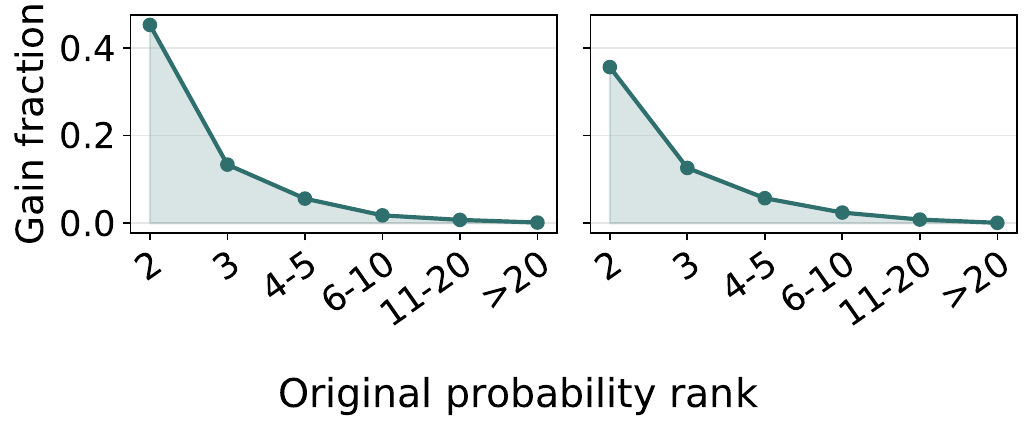}
        \captionof{figure}{Fraction of positive retraining gain by original probability rank for changed samples (\major{whose original and mean-retrained argmax differ)}. DeiT-T on CIFAR-100 (\textbf{left}) and Tiny-ImageNet (\textbf{right}). Wide bins are per-class averages. Gain concentrates on
        high-ranked alternatives.}
        \label{fig:mean-retrained-receiver-rank}
    \end{minipage}
\end{figure*}

\textbf{Experimental settings.}
In this section, we use a
class-balanced random deletion protocol (details and variants in the appendix), and we focus on classic settings: ResNet-18 trained from scratch,
ImageNet-pretrained DeiT-T and ViT-S, on CIFAR-100 and Tiny-ImageNet. If not differently indicated, $\mathcal{F}$ is a random 10\% subset of the training data. 
\major{Diagnostics use the mean retrained output \(\bar p_i^R\) and change probability \(\pi_i^R\) 
defined in Eq.~\eqref{eq:retraining-mean-frequency}.}

\begin{wraptable}{r}{0.54\textwidth}
\centering
\caption{Same-split variability across independent retraining runs. Forget-set accuracy (FA) reports the range across three retraining seeds; all other metrics are averaged over the three pairwise seeds.}
\label{tab:mean-retrained-stochasticity}
\scriptsize
\setlength{\tabcolsep}{2pt}
\resizebox{\linewidth}{!}{%
\begin{tabular}{lccccc}
\toprule
Setting & FA range & Argmax agree & Change \(F_1\) & TV & sym. KL \\
\midrule
CIFAR-100 / ResNet & 0.769--0.773 & 0.810 & 0.737 & 0.198 & 0.345 \\
CIFAR-100 / DeiT-T & 0.818--0.827 & 0.855 & 0.711 & 0.147 & 0.534 \\
T-ImageNet / DeiT-T & 0.751--0.752 & 0.813 & 0.782 & 0.193 & 0.565 \\
T-ImageNet / ViT-S & 0.840--0.845 & 0.871 & 0.734 & 0.131 & 0.429 \\
\bottomrule
\end{tabular}%
}
\end{wraptable}
\textbf{Which samples change argmax?}
\label{sec:premise-instability}
Retraining changes the predicted class only for a subset of forget samples,
and that subset is not deterministic across retraining seeds.
Table~\ref{tab:mean-retrained-stochasticity}
shows that \major{forget accuracy is similar across runs, but the runs disagree on individual predictions. We therefore use multiple retrainings to distinguish recurring changes from run-specific ones.}
The table compares pairs of retraining runs on forget samples:
argmax agreement measures whether they predict the same class,
change-mask \(F_1\) measures whether they change predictions on the
same samples, and TV and symmetric KL measure differences in their
predictive distributions \major{(definitions in Appendix~\ref{sec:appendix-evaluation-objective})}.
\major{We group forget samples by their change frequency across retraining runs \(\pi_i^R\): consensus-stable if \(\pi_i^R=0\), consensus-changed if
\(\pi_i^R=1\), and retraining-ambiguous if \(0<\pi_i^R<1\).}
Figure~\ref{fig:mean-retrained-change-probability} shows that original
uncertainty ranks this stochastic transition region.  Low-entropy samples are
mostly stable, while the highest-entropy quintile contains a large
argmax-changing fraction (roughly \(40\%\)--\(65\%\)).  The same monotone pattern holds for
Tiny-ImageNet / ViT-S
(Appendix Figure~\ref{fig:appendix-balanced10-change-probability}).
Appendix \ref{sec:appendix-diagnostics}
Figure~\ref{tab:appendix-balanced10-change-predictors} further compares
entropy with low confidence, low margin, and their combinations as
original-output predictors of retraining-induced argmax changes.
\textbf{Prescription.}  Use original uncertainty as a ranking signal for retraining-instability, and apply an explicit change budget to decide how many forget samples receive an argmax-changing target.

\textbf{Which class loses mass?}
\label{sec:premise-source}
\begin{table*}[t]
\centering

\begin{minipage}[t]{0.58\textwidth}
\centering
\caption{\major{
Where retraining removes probability mass.
FA is forget-set accuracy for original model \(O\) and the
mean retrained \(\bar p^R\); Change is their argmax-disagreement rate.
Top-1 fraction is the mean fraction of
each sample's removed mass coming from its original top-1 class over changed samples
(Eq.~\ref{eq:mean-top1-donor-share}).
Values near one show that this class accounts for nearly all
redistributed mass on average.}}
\label{tab:top1-source-compact}
\scriptsize
\setlength{\tabcolsep}{3pt}
\resizebox{\linewidth}{!}{%
\begin{tabular}{lccc}
\toprule
Setting & FA \(O/ \bar p^R\) & Change & Top-1 fraction \\
\midrule
CIFAR-100 / ResNet & 1.000 / 0.796 & 0.204 & 1.000 \\
CIFAR-100 / DeiT-T & 1.000 / 0.840 & 0.160 & 0.997 \\
T-ImageNet / DeiT-T & 0.992 / 0.773 & 0.224 & 0.961 \\
T-ImageNet / ViT-S & 1.000 / 0.859 & 0.141 & 0.998 \\
\bottomrule
\end{tabular}%
}
\end{minipage}\hfill%
\begin{minipage}[t]{0.37\textwidth}
\centering
\caption{Stable-sample calibration. KL is
\(D_{\mathrm{KL}}(\bar p^R\|\hat p)\); Moved is
\(D_{\mathrm{TV}}(p^O,\hat p)\), the probability mass moved from
the original prediction.}
\label{tab:stable-calibration-main}
\footnotesize
\setlength{\tabcolsep}{3pt}
\begin{tabular}{llcc}
\toprule
Setting & Target & KL & Moved \\
\midrule
CIFAR-100 & Identity & 0.381 & 0.000 \\
 DeiT-T & \(\tau=1.5\) & 0.218 & 0.023 \\
 & \(\tau=2.0\) & 0.257 & 0.143 \\
 & \(\tau=3.0\) & 0.841 & 0.560 \\
\midrule
T-ImageNet & Identity & 0.417  & 0.000 \\
ViT-S & \(\tau=1.5\) & 0.228  & 0.012 \\
 & \(\tau=2.0\) & 0.207  & 0.085 \\
 & \(\tau=3.0\) & 0.693 & 0.477 \\
\bottomrule
\end{tabular}
\end{minipage}

\end{table*}
\major{Retraining may remove probability from the original top-1 class,
from other classes, or from both. The redistributed mass can make a
competitor become the new winner, even if the original top-1 probability
does not decrease.} 
We therefore ask which classes tend to lose probability mass when retraining changes the predicted class.
Define \(\ell_{i,c}=\max\{0,p^O_{i,c}-\bar p^R_{i,c}\}\) as the probability removed from class \(c\), and
\(\chi_i^{\bar R}=\major{\ind} [a_i\neq\arg\max_c\bar p^R_{i,c}]\)
as the mean-reference change mask\major{, with
\(N_{\mathrm{chg}}=\sum_{i\in\mathcal F}\chi_i^{\bar R}\) changed samples.
Table~\ref{tab:top1-source-compact} reports the mean fraction of removed mass coming from the original top-1 class:}
\begin{equation}
    \major{\text{Top-1 fraction}
    =
    \frac{1}{N_{\mathrm{chg}}}
    \sum_{i:\,\chi_i^{\bar R}=1}
    \frac{\ell_{i,a_i}}{\sum_c \ell_{i,c}},}
    \label{eq:mean-top1-donor-share}
\end{equation}
 \major{where \(\ell_{i,a_i}\) is the probability removed from the original top-1 class \(a_i\) of sample \(i\).
The top-1 fraction} ranges from 0.961 to 1.000; this means that, on average, nearly all removed mass comes from the original top-1 class (for samples that change argmax after retraining).
\textbf{Prescription.} Use the original top-1 class as the donor for the argmax-changing branch, consistent with the observed concentration of removed probability mass in the settings studied here.

\textbf{How much mass should move?}
\label{sec:premise-moved-mass}
\major{The preceding observations identify uncertainty as a signal of argmax change and prescribe the original top-1 class as the main source of removed mass. 
We examine the probability removed from the top-1 class, $\ell_{i,a_i}$ (where $a_i = \arg\max_c p^O_{i,c}$ is the original predicted class and $\ell_{i,c}$ is defined above). When we restrict the analysis to samples whose predicted top-1 class changes after retraining (i.e., whose original and mean-retrained argmax differ), Spearman correlations between uncertainty indicators (entropy, confidence, margin) and removed mass are weak or change sign across settings} (Appendix~\ref{sec:appendix-diagnostics}, Table~\ref{tab:appendix-balanced10-moved-mass}). \major{Thus, uncertainty helps identify which predictions are likely to change, but does not consistently predict how much probability mass is removed from the top-1 class.} \textbf{Prescription.} Do not fit a per-sample removed mass from confidence; use a simple rank-changing intervention, such as the minimal mass needed to cross the decision boundary.

\textbf{Where should mass go?}
\label{sec:premise-destination}
\major{We rank classes by their original predicted probabilities, with
rank \(1\) assigned to the original top-1 class \(a_i\).}
Let \major{\(v_{i,c}=\)} \(\max\{0,\bar p^R_{i,c}-p^O_{i,c}\}\) be the probability gained by class \(c\) for sample \(i\) under mean retraining.
\major{Figure~\ref{fig:mean-retrained-receiver-rank} reports the \emph{gain fraction} of each original rank: the share of the total gained mass, over mean-reference changed samples, that goes to classes of that rank.}
The runner-up class (the class with the second-highest probability) is important but not sufficient: rank 2 receives \major{45.2\% of the gained mass on CIFAR-100 / DeiT-T and 35.6\%} on Tiny-ImageNet / DeiT-T, while ranks 3--10 also receive substantial mass.
Tiny-ImageNet / ViT-S
confirms the pattern: $\approx$\(64\%\) of new top-1 classes lie in original ranks
\(2\text{--}5\) and $\approx$\(76\%\) in ranks \(2\text{--}10\)
(full results in ~Appendix \ref{sec:appendix-diagnostics} Table~\ref{tab:appendix-balanced10-receiver-rank}). 
\textbf{Prescription.} Use the original non-top-1 tail as a receiver prior: prioritize high-ranked alternatives, while allowing probability mass to spread beyond the runner-up.

\textbf{Does the output of argmax-stable samples remain unchanged?}
For samples whose original and retrained argmax agree, retraining can still change the predictive distribution. Table~\ref{tab:stable-calibration-main} compares \major{two targets for these samples:} identity\major{, which keeps the original output} (\(\hat p_i=p_i^O\)), 
\major{and temperature smoothing, \(\hat p_{i,c}=(p^O_{i,c})^{1/\tau}/\sum_{k}(p^O_{i,k})^{1/\tau}\), i.e., a softmax of the original logits divided by a temperature \(\tau>1\),} which softens the original probability vector while preserving the argmax. \major{Identity leaves a nonzero KL to \(\bar p_i^R\). Mild temperatures (\(\tau=1.5\)--\(2\)) lower it while moving little probability mass, whereas a larger one (\(\tau=3\)) over-smooths and worsens the match.}
\textbf{Prescription.} Use mild argmax-preserving calibration for the stable branch, rather than identity.

\textbf{Bridge to target construction.}
The diagnostics above suggest that approximating retraining is not a single
calibration step, but a conditional target-construction problem.  First,
samples should be ranked by retraining-instability and only a budgeted subset
should receive an argmax-changing \major{target}.  Second, when \major{argmax changes},
the original top-1 class is the natural donor, the moved mass should
be just large enough to alter the ranking, and the receiver should favor
high-ranked non-top-1 alternatives rather than a single class or a uniform
tail.  Third, argmax-stable samples should still receive mild calibration. Section~\ref{sec:method} turns these prescriptions into a practical transformation.

\section{Building Forget Targets from Original Outputs}
\label{sec:method}

Section~\ref{sec:understanding-retraining} motivates an output transformation with two branches, based on whether a sample's predicted class is likely to change after retraining. \emph{Stable-looking} samples (unlikely to change predicted class) receive calibration, which smooths confidence without altering the prediction. \emph{Unstable-looking} samples (likely to change predicted class) have just enough probability removed from the original top-1 class to change the prediction, redistributed over high-ranked alternatives. \major{An entropy-based gate selects the branch, and both branches start from the same calibrated distribution.} We call this construction \emph{Rank-Spread Flip} (RSF); the resulting targets \(\hat p_i\) are used to train the unlearned model \(U\) by distillation on \(\mathcal{F}\).




\textbf{Gate.}
\label{sec:method-target-construction}
The first decision is whether a forget sample should be treated as stable or
as changing.  We use a gate \(g_i\) that selects the samples most
likely to change argmax under retraining. \major{We rank samples by predictive entropy \(H(p_i^O)\)
(defined in Appendix~\ref{sec:appendix-evaluation-objective}) and select the highest-entropy fraction:}
\begin{equation}
    g_i(\rho)
    =
    \major{\ind}\!\left[
    H(p_i^O) \text{ belongs to the top } \rho |\mathcal{F}|
    \text{ values over } \mathcal{F}
    \right].
    \label{eq:entropy-gate}
\end{equation}
\major{The change budget \(\rho\in[0,1]\) specifies the fraction of forget samples assigned an argmax-changing target.} It is the
main degree of freedom of the transformation we design: \major{at \(\rho=0\) all targets use the stable branch; increasing \(\rho\) assigns a larger fraction of forget samples to the changing branch.} 
Section \ref{sec:experimental-results} examines how performance varies with the choice of \(\rho\).
Therefore, the gate selects which transformation to apply as follows:
\begin{equation}
    \hat p_i =
    \begin{cases}
        p_i^{\major{\mathrm{stable}}}, & g_i(\rho)=0,\\
        p_i^{\major{\mathrm{change}}}, & g_i(\rho)=1.
    \end{cases}
    \label{eq:method-target}
\end{equation}
Below we explain how stable-sample synthetic targets $p_i^{\mathrm{stable}}$ (see stable branch) and changing-sample targets $p_i^{\mathrm{change}}$ (see changing branch) are constructed.

\textbf{Stable branch.}
\major{Section~\ref{sec:understanding-retraining} shows that retraining can
change the predictive distribution even when the original and
mean-retrained models predict the same class. On these samples, mild
temperature smoothing reduces KL divergence to \(\bar p_i^R\) without changing the predicted class.} However,
full temperature smoothing spreads probability over all classes, and the
stable-sample diagnostic does not tell us how to redistribute that mass
class-by-class.  We therefore use a conservative variant, \emph{top-1-tail
calibration}, which only smooths the binary confidence split between the
original top-1 class and the total non-top-1 tail.  Appendix~\ref{sec:appendix-diagnostics}
(Table~\ref{tab:appendix-balanced10-stable-calibration}) shows the resulting
tradeoff: compared with identity it reduces KL to retraining, while compared
with full temperature smoothing it keeps TV close to identity and moves much
less mass from \(p_i^O\). Let \(a_i=\arg\max_c p^O_{i,c}\) be the original top-1 class, and
\(T_i=1-p^O_{i,a_i}\) be the original tail mass. \major{This rule first smooths the split between
\(p^O_{i,a_i}\) and \(T_i\) using a fixed calibration temperature
\(\tau_S\), yielding the calibrated top-1 probability \(\tilde p_i^{\mathrm{top}}\)
and tail mass \(\tilde T_i\):}
\begin{equation}
    \label{eq:binary-calibration}
        \tilde p_i^{\mathrm{top}}
    =
    \frac{(p^O_{i,a_i})^{1/\tau_S}}
         {(p^O_{i,a_i})^{1/\tau_S}+T_i^{1/\tau_S}},
    \qquad
    \tilde T_i=1-\tilde p_i^{\mathrm{top}} ,
\end{equation}
and then redistributes \(\tilde T_i\) proportionally to the original tail:
\begin{equation}
    p^{{\mathrm{stable}}}_{i,a_i}=\tilde p_i^{\mathrm{top}},
    \qquad
    p^{{\mathrm{stable}}}_{i,c}
    =
    \tilde T_i
    \frac{p^O_{i,c}}{T_i}
    \quad\text{for }c\neq a_i .
    \label{eq:stable-top1-tail}
\end{equation}
When \(T_i=0\), we set \(p_i^{\mathrm{stable}}=p_i^O\). 
This branch changes the confidence of the top-1/tail split while preserving
the relative geometry inside the original tail and the original argmax.

\textbf{Changing branch.}
For samples selected by the gate, the changing branch starts from the stable
calibrated distribution \(p_i^{\mathrm{stable}}\), removes probability mass from the original
top-1 class \(a_i\), and redistributes it to non-top-1 classes. Define the runner-up class
under the calibrated distribution as $c_i^{(2)}=\arg\max_{c\neq a_i} p^{\mathrm{stable}}_{i,c}$.
\major{Let \(e_{a_i}\) be the one-hot vector for the original top-1 class \(a_i\).} 
Given a \major{scalar} moved mass \(m_i\) and a receiver distribution \(r_i\) \major{dividing this mass}  among alternatives (\major{a vector with} \(r_{i,a_i}=0\), \(\sum_c r_{i,c}=1\)), the target for the changing branch is \major{the probability vector}

\begin{equation}
p_i^{\mathrm{change}}
=
\underbrace{p_i^{\mathrm{stable}}}_{\text{calibrated starting distribution}}
-
\underbrace{m_i e_{a_i}}_{\text{remove mass from top-1}}
+
\underbrace{m_i r_i}_{\text{redistribute mass to alternatives}}
\label{eq:method-flip-target}
\end{equation}

The design question is therefore how to choose \(r_i\) and \(m_i\). From Section~\ref{sec:premise-moved-mass}, we know that the uncertainty of the original outputs is
useful to classify which samples should change, but it is not a reliable predictor of how much top-1 mass retraining removes once a sample
is selected.  \major{We therefore move only enough probability mass for the calibrated
runner-up class to overtake the original top-1 class. To redistribute this mass, RSF uses the calibrated non-top-1 probabilities as weights:}
\begin{equation}
    r_{i,c}
    =
    \frac{p^{\mathrm{stable}}_{i,c}\major{\ind}[c\neq a_i]}
         {1-p^{\mathrm{stable}}_{i,a_i}} .
    \label{eq:rank-spread-receiver}
\end{equation}
This preserves the original rank structure among alternatives while assigning
more mass to more plausible classes.  The moved mass is the minimal amount
that makes the runner-up overtake the donor under this distributed receiver, with \major{\(\varepsilon_{\mathrm{num}}>0\) a small additional probability
mass}:
\begin{equation}
    m_i
    =
    \min\left\{
    p^{\mathrm{stable}}_{i,a_i},
    \frac{p^{\mathrm{stable}}_{i,a_i}-p^{\mathrm{stable}}_{i,c_i^{(2)}}}
         {1+r_{i,c_i^{(2)}}}
    + \varepsilon_{\mathrm{num}}
    \right\}.
    \label{eq:rank-spread-flip}
\end{equation}
\major{Equivalently, in logit space this lowers the calibrated top-1 logit to the runner-up logit, up to $\varepsilon_{\text{num}}$, and leaves the other logits unchanged (Appendix \ref{sec:appendix-rsf-logit}).}
RSF therefore keeps the intervention minimal while spreading the removed
top-1 mass over the high-ranked tail, in line with the empirical observation from Section~\ref{sec:premise-destination} that retraining mass gains concentrate on high-ranked alternatives but remain distributed beyond the runner-up.  Appendix~\ref{sec:appendix-target-ladder}
ablates a runner-up-only flip and oracle variants, showing that\major{, at the target level,} merely
crossing the nearest boundary is less distributionally faithful than
rank-spread redistribution. Appendix Alg. \ref{alg:rsf-targets} outlines the RSF.

\textbf{Self-distillation unlearning with RSF synthetic targets.} We initialize the unlearned model \(U\) from the original model \(O\) and train it on the forget set \(\mathcal{F}\) via knowledge distillation \citep{hinton2015distilling, gou2021knowledge}, using the RSF synthetic targets:
\begin{equation} \mathcal{L}_{U}^{\mathrm{F}} = \frac{1}{|\mathcal{F}|} \sum_{i\in\mathcal{F}} D_{\mathrm{KL}}(\hat p_i\|p^U(x_i)). \label{eq:forget-only-kd-objective} \end{equation}

\section{Experimental Evaluation}
\label{sec:experimental-results}



\textbf{Tasks, Datasets and Models.}
We study sample unlearning for image classification. Unless stated otherwise, unlearning methods are evaluated in the strict forget-data-only regime: at unlearning time they receive the original model \(O\)  and the forget data \(F\), but not retain data \(D_r\). We use the random-deletion protocol in \citep{deepunlearn2025} with forget sets either \(10\%\) or \(20\%\) of the training data selected uniformly at random. We use five datasets, which are CIFAR-100 \citep{krizhevsky2009learning}, Tiny-ImageNet \citep{le2015tiny, deng2009imagenet}, Food-101 \citep{bossard2014food}, Oxford Pets \citep{parkhi12a}, Stanford Cars \citep{krause2013_cars}, and two model architectures DeiT-Tiny \citep{touvron2021training} and ViT-S/16 \citep{dosovitskiy2020image}.

\textbf{Baselines.}
We report results for the original model and the retrained model. We also include \textbf{Retrain-KD}, an oracle baseline that distills from the retrained model on forget data, \major{to test how closely forget-only distillation can match retraining when given the retrained model’s predictions.} We compare against \textbf{\major{ten}} baselines, which include \major{seven} native or directly applicable retain-data-free methods: \textbf{NegGrad}, Random Labels (\textbf{RL}) \citep{golatkar2020eternal}, \textbf{JiT} \citep{foster2024information}, \textbf{TLN} \citep{ye2025towards}, \textbf{UNDIAL} \citep{undial2025}, \textbf{\major{MUpHT}} \citep{qian2026cvpr} and \textbf{\major{MU-MIs}} ~\citep{cheng2026remaining}. 
We also consider three adaptations of methods originally designed with retain-data supervision: \textbf{QUIT} \citep{fedquit2026}, \textbf{UniLogit} \citep{unilogit2025}, and \textbf{SalUn} \citep{salun2024}. In these adaptations, we keep the forget mechanism of each method but we remove the usage of retain data (e.g., loss terms that distill from retain data). \major{Appendix \ref{sec:tuning-orig-models} details the hyperparameter tuning.}


\textbf{Evaluation Metrics.} MU methods are assessed along three axes \citep{salun2024}: forgetting efficacy, utility preservation and efficiency.
We use forget accuracy (\textbf{FA}) and \textbf{U-MIA} \citep{deepunlearn2025} to measure unlearning efficacy, and retain (\textbf{RA}) and test accuracy (\textbf{TA}) to assess utility. We also report the average gap (\textbf{Avg. Gap}) \citep{salun2024, deepunlearn2025} across FA, U-MIA, RA, and TA.
Since our method is designed to minimize the distributional discrepancy with the retrained model, we also measure the \textbf{KL} divergence, \textbf{TV} distance, and \major{Jensen--Shannon divergence (\textbf{JSD})} on forget data \major{(see Appendix~\ref{sec:appendix-evaluation-objective}
for definitions)}. For the last axis, we report run-time efficiency (\textbf{RTE}), defined as the ratio between retraining time and the computational time required for unlearning.

\subsection{Experimental Results}
We now evaluate RSF as a forget-only distillation target for training an
unlearned model with Eq.~\ref{eq:forget-only-kd-objective}.

\begin{table*}[t]
\centering
\small
\setlength{\tabcolsep}{3pt}
\begin{adjustbox}{max width=0.82\textwidth}
\begin{tabular}{@{}lccccccccc@{}}
\toprule
\midrule
\multicolumn{10}{c}{\textbf{Tiny-ImageNet / DeiT-Tiny}} \\
\midrule
Method & FA & RA & TA & U-MIA & Avg. Gap & KL & TV & \major{JSD} & RTE \\
\midrule
Original & 99.24\,{\scriptsize\textcolor{blue}{(24.68)}} & 99.15\,{\scriptsize\textcolor{blue}{(0.02)}} & 74.44\,{\scriptsize\textcolor{blue}{(0.16)}} & 64.16\,{\scriptsize\textcolor{blue}{(14.55)}} & 9.87 & -- & -- & \major{--} & -- \\
Retrained & 74.56$_{\pm0.08}$\,{\scriptsize\textcolor{blue}{(0.00)}} & 99.17$_{\pm0.02}$\,{\scriptsize\textcolor{blue}{(0.00)}} & 74.28$_{\pm0.10}$\,{\scriptsize\textcolor{blue}{(0.00)}} & 49.61$_{\pm0.08}$\,{\scriptsize\textcolor{blue}{(0.00)}} & 0.00 & 0.00 & 0.00 & \major{0.00} & 1.00 \\
\midrule
Retrain-KD & 75.05$_{\pm0.34}$\,{\scriptsize\textcolor{blue}{(0.49)}} & 89.64$_{\pm0.51}$\,{\scriptsize\textcolor{blue}{(9.53)}} & 71.31$_{\pm0.19}$\,{\scriptsize\textcolor{blue}{(2.97)}} & 51.89$_{\pm0.19}$\,{\scriptsize\textcolor{blue}{(2.27)}} & 3.83 & 0.15 & 0.11 & \major{0.03} & 7.21 \\
\midrule
QUIT\textsuperscript{$\dagger$} & 70.76$_{\pm1.07}$\,{\scriptsize\textcolor{blue}{(3.80)}} & 75.19$_{\pm1.04}$\,{\scriptsize\textcolor{blue}{(23.98)}} & 57.05$_{\pm0.58}$\,{\scriptsize\textcolor{blue}{(17.23)}} & 56.33$_{\pm0.18}$\,{\scriptsize\textcolor{blue}{(6.71)}} & 12.90 & 1.86 & 0.76 & \major{0.40} & 7.70 \\
UniLogit\textsuperscript{$\dagger$} & 0.33$_{\pm0.23}$\,{\scriptsize\textcolor{blue}{(74.23)}} & 0.45$_{\pm0.24}$\,{\scriptsize\textcolor{blue}{(98.72)}} & 0.44$_{\pm0.25}$\,{\scriptsize\textcolor{blue}{(73.85)}} & 49.84$_{\pm0.46}$\,{\scriptsize\textcolor{blue}{(0.23)}} & 61.73 & 5.18 & 0.96 & \major{0.63} & 9.65 \\
SalUn\textsuperscript{$\dagger$} & 3.98$_{\pm0.04}$\,{\scriptsize\textcolor{blue}{(70.57)}} & 4.29$_{\pm0.10}$\,{\scriptsize\textcolor{blue}{(94.88)}} & 4.03$_{\pm0.21}$\,{\scriptsize\textcolor{blue}{(70.25)}} & 50.56$_{\pm0.30}$\,{\scriptsize\textcolor{blue}{(0.95)}} & 59.14 & 4.66 & 0.95 & \major{0.62} & 10.58 \\
\midrule
NegGrad & 3.81$_{\pm3.43}$\,{\scriptsize\textcolor{blue}{(70.75)}} & 3.90$_{\pm3.31}$\,{\scriptsize\textcolor{blue}{(95.27)}} & 3.63$_{\pm3.08}$\,{\scriptsize\textcolor{blue}{(70.65)}} & 50.03$_{\pm0.70}$\,{\scriptsize\textcolor{blue}{(0.42)}} & 59.25 & 10.08 & 0.96 & \major{0.65} & 12.89 \\
RL & 2.74$_{\pm0.40}$\,{\scriptsize\textcolor{blue}{(71.82)}} & 3.07$_{\pm0.31}$\,{\scriptsize\textcolor{blue}{(96.10)}} & 3.01$_{\pm0.33}$\,{\scriptsize\textcolor{blue}{(71.28)}} & 50.95$_{\pm0.06}$\,{\scriptsize\textcolor{blue}{(1.33)}} & 60.11 & 4.69 & 0.95 & \major{0.62} & 11.69 \\
TLN & 73.30$_{\pm6.21}$\,{\scriptsize\textcolor{blue}{(1.26)}} & 75.13$_{\pm5.70}$\,{\scriptsize\textcolor{blue}{(24.04)}} & 59.98$_{\pm4.09}$\,{\scriptsize\textcolor{blue}{(14.30)}} & 54.78$_{\pm0.59}$\,{\scriptsize\textcolor{blue}{(5.16)}} & 12.00 & 1.47 & 0.66 & \major{0.33} & 10.47 \\
JiT & 73.27$_{\pm0.32}$\,{\scriptsize\textcolor{blue}{(1.29)}} & 73.28$_{\pm0.31}$\,{\scriptsize\textcolor{blue}{(25.89)}} & 60.23$_{\pm0.27}$\,{\scriptsize\textcolor{blue}{(14.06)}} & 56.54$_{\pm0.38}$\,{\scriptsize\textcolor{blue}{(6.92)}} & 12.01 & 1.50 & 0.36 & \major{0.20} & 8.90 \\
UNDIAL & 70.33$_{\pm3.15}$\,{\scriptsize\textcolor{blue}{(4.23)}} & 73.85$_{\pm2.60}$\,{\scriptsize\textcolor{blue}{(25.32)}} & 57.95$_{\pm2.82}$\,{\scriptsize\textcolor{blue}{(16.34)}} & 55.55$_{\pm0.13}$\,{\scriptsize\textcolor{blue}{(5.94)}} & 12.93 & 1.88 & 0.76 & \major{0.40} & 10.74 \\
\major{MUpHT} & \major{74.39$_{\pm0.11}$\,{\scriptsize\textcolor{blue}{(0.17)}}} & \major{76.59$_{\pm0.02}$\,{\scriptsize\textcolor{blue}{(22.58)}}} & \major{56.26$_{\pm0.11}$\,{\scriptsize\textcolor{blue}{(18.02)}}} & \major{55.37$_{\pm0.21}$\,{\scriptsize\textcolor{blue}{(5.76)}}} & \major{11.63} & \major{4.17} & \major{0.95} & \major{0.61} & \major{13.15} \\

\major{MU-MIs} & \major{73.49$_{\pm1.84}$\,{\scriptsize\textcolor{blue}{(1.07)}}} & \major{69.86$_{\pm7.69}$\,{\scriptsize\textcolor{blue}{(29.31)}}} & \major{58.53$_{\pm4.54}$\,{\scriptsize\textcolor{blue}{(15.75)}}} & \major{57.50$_{\pm1.26}$\,{\scriptsize\textcolor{blue}{(7.89)}}} & \major{13.51} & \major{1.52} & \major{0.38} & \major{0.21} & \major{5.07}\\
\midrule
\rowcolor{gray!12} RSF & 74.69$_{\pm0.51}$\,{\scriptsize\textcolor{blue}{(0.13)}} & 88.83$_{\pm0.56}$\,{\scriptsize\textcolor{blue}{(10.34)}} & 69.88$_{\pm0.34}$\,{\scriptsize\textcolor{blue}{(4.40)}} & 51.71$_{\pm0.28}$\,{\scriptsize\textcolor{blue}{(2.10)}} & 4.28 & 0.87 & 0.35 & \major{0.16} & 7.21 \\
\midrule
\multicolumn{10}{c}{\textbf{Food-101 / ViT-S}} \\
\midrule
Method & FA & RA & TA & U-MIA & Avg. Gap & KL & TV & \major{JSD} & RTE \\
\midrule
Original & 99.61\,{\scriptsize\textcolor{blue}{(14.50)}} & 99.68\,{\scriptsize\textcolor{blue}{(0.03)}} & 89.30\,{\scriptsize\textcolor{blue}{(0.24)}} & 60.75\,{\scriptsize\textcolor{blue}{(10.86)}} & 6.40 & -- & -- & \major{--} & -- \\
Retrained & 85.11$_{\pm0.07}$\,{\scriptsize\textcolor{blue}{(0.00)}} & 99.65$_{\pm0.02}$\,{\scriptsize\textcolor{blue}{(0.00)}} & 89.07$_{\pm0.02}$\,{\scriptsize\textcolor{blue}{(0.00)}} & 49.89$_{\pm0.44}$\,{\scriptsize\textcolor{blue}{(0.00)}} & 0.00 & 0.00 & 0.00 & \major{0.00} & 1.00 \\
\midrule
Retrain-KD & 85.35$_{\pm0.14}$\,{\scriptsize\textcolor{blue}{(0.24)}} & 94.33$_{\pm0.62}$\,{\scriptsize\textcolor{blue}{(5.32)}} & 85.56$_{\pm0.34}$\,{\scriptsize\textcolor{blue}{(3.51)}} & 53.77$_{\pm0.24}$\,{\scriptsize\textcolor{blue}{(3.87)}} & 3.24 & 0.13 & 0.08 & \major{0.03} & 6.46 \\
\midrule
QUIT\textsuperscript{$\dagger$} & 73.34$_{\pm1.03}$\,{\scriptsize\textcolor{blue}{(11.77)}} & 77.44$_{\pm0.67}$\,{\scriptsize\textcolor{blue}{(22.21)}} & 67.97$_{\pm0.73}$\,{\scriptsize\textcolor{blue}{(21.09)}} & 54.07$_{\pm0.21}$\,{\scriptsize\textcolor{blue}{(4.18)}} & 14.82 & 1.68 & 0.75 & \major{0.39} & 6.77 \\
UniLogit\textsuperscript{$\dagger$} & 0.34$_{\pm0.06}$\,{\scriptsize\textcolor{blue}{(84.78)}} & 0.48$_{\pm0.13}$\,{\scriptsize\textcolor{blue}{(99.17)}} & 0.43$_{\pm0.12}$\,{\scriptsize\textcolor{blue}{(88.64)}} & 50.24$_{\pm0.10}$\,{\scriptsize\textcolor{blue}{(0.35)}} & 68.24 & 4.60 & 0.97 & \major{0.64} & 6.13 \\
SalUn\textsuperscript{$\dagger$} & 31.42$_{\pm7.95}$\,{\scriptsize\textcolor{blue}{(53.69)}} & 31.63$_{\pm8.35}$\,{\scriptsize\textcolor{blue}{(68.03)}} & 29.97$_{\pm7.50}$\,{\scriptsize\textcolor{blue}{(59.10)}} & 52.89$_{\pm0.52}$\,{\scriptsize\textcolor{blue}{(3.00)}} & 45.96 & 3.08 & 0.80 & \major{0.49} & 7.28 \\
\midrule
NegGrad & 83.70$_{\pm17.37}$\,{\scriptsize\textcolor{blue}{(1.41)}} & 84.02$_{\pm17.96}$\,{\scriptsize\textcolor{blue}{(15.63)}} & 74.11$_{\pm14.55}$\,{\scriptsize\textcolor{blue}{(14.96)}} & 58.08$_{\pm0.78}$\,{\scriptsize\textcolor{blue}{(8.18)}} & 12.89 & 1.59 & 0.26 & \major{0.15} & 5.68 \\
RL & 2.31$_{\pm0.80}$\,{\scriptsize\textcolor{blue}{(82.80)}} & 2.33$_{\pm1.05}$\,{\scriptsize\textcolor{blue}{(97.32)}} & 2.30$_{\pm0.99}$\,{\scriptsize\textcolor{blue}{(86.77)}} & 49.96$_{\pm0.53}$\,{\scriptsize\textcolor{blue}{(0.07)}} & 66.74 & 4.34 & 0.97 & \major{0.64} & 7.32 \\
TLN & 84.96$_{\pm0.96}$\,{\scriptsize\textcolor{blue}{(0.15)}} & 86.26$_{\pm1.41}$\,{\scriptsize\textcolor{blue}{(13.39)}} & 74.68$_{\pm1.15}$\,{\scriptsize\textcolor{blue}{(14.39)}} & 56.71$_{\pm0.38}$\,{\scriptsize\textcolor{blue}{(6.81)}} & 8.84 & 0.92 & 0.42 & \major{0.20} & 6.58 \\
JiT & 92.35$_{\pm0.16}$\,{\scriptsize\textcolor{blue}{(7.24)}} & 91.98$_{\pm0.17}$\,{\scriptsize\textcolor{blue}{(7.67)}} & 80.22$_{\pm0.12}$\,{\scriptsize\textcolor{blue}{(8.84)}} & 58.83$_{\pm0.28}$\,{\scriptsize\textcolor{blue}{(8.94)}} & 8.16 & 0.99 & 0.20 & \major{0.11} & 6.46 \\
UNDIAL & 85.19$_{\pm0.74}$\,{\scriptsize\textcolor{blue}{(0.08)}} & 92.84$_{\pm0.46}$\,{\scriptsize\textcolor{blue}{(6.81)}} & 80.64$_{\pm0.65}$\,{\scriptsize\textcolor{blue}{(8.43)}} & 52.93$_{\pm0.36}$\,{\scriptsize\textcolor{blue}{(3.04)}} & 4.71 & 0.87 & 0.48 & \major{0.22} & 6.14 \\
\major{MUpHT} & \major{88.32$_{\pm0.10}$\,{\scriptsize\textcolor{blue}{(3.21)}}} & \major{90.34$_{\pm0.02}$\,{\scriptsize\textcolor{blue}{(9.31)}}} & \major{76.05$_{\pm0.02}$\,{\scriptsize\textcolor{blue}{(13.02)}}} & \major{55.60$_{\pm0.21}$\,{\scriptsize\textcolor{blue}{(5.71)}}} & \major{7.81} & \major{2.34} & \major{0.85} & \major{0.49} & \major{5.95} \\

\major{MU-MIs} & \major{91.58$_{\pm6.42}$\,{\scriptsize\textcolor{blue}{(6.47)}}} & \major{91.35$_{\pm7.73}$\,{\scriptsize\textcolor{blue}{(8.30)}}} & \major{80.95$_{\pm6.52}$\,{\scriptsize\textcolor{blue}{(8.12)}}} & \major{58.49$_{\pm1.90}$\,{\scriptsize\textcolor{blue}{(8.60)}}} & \major{7.87} & \major{0.95} & \major{0.21} & \major{0.11} & \major{3.24}\\
\midrule
\rowcolor{gray!12} RSF & 85.70$_{\pm0.47}$\,{\scriptsize\textcolor{blue}{(0.58)}} & 96.88$_{\pm0.04}$\,{\scriptsize\textcolor{blue}{(2.78)}} & 85.85$_{\pm0.23}$\,{\scriptsize\textcolor{blue}{(3.21)}} & 52.36$_{\pm0.24}$\,{\scriptsize\textcolor{blue}{(2.46)}} & 2.25 & 0.56 & 0.23 & \major{0.11} & 6.45 \\
\midrule
\multicolumn{10}{c}{\textbf{Oxford-IIIT Pets / ViT-S}} \\
\midrule
Method & FA & RA & TA & U-MIA & Avg. Gap & KL & TV & \major{JSD} & RTE \\
\midrule
Original & 100.00\,{\scriptsize\textcolor{blue}{(6.33)}} & 99.82\,{\scriptsize\textcolor{blue}{(0.10)}} & 91.91\,{\scriptsize\textcolor{blue}{(0.27)}} & 58.79\,{\scriptsize\textcolor{blue}{(9.16)}} & 3.86 & -- & -- & \major{--} & -- \\
Retrained & 93.67$_{\pm0.76}$\,{\scriptsize\textcolor{blue}{(0.00)}} & 99.92$_{\pm0.06}$\,{\scriptsize\textcolor{blue}{(0.00)}} & 91.64$_{\pm0.34}$\,{\scriptsize\textcolor{blue}{(0.00)}} & 49.63$_{\pm1.53}$\,{\scriptsize\textcolor{blue}{(0.00)}} & 0.00 & 0.00 & 0.00 & \major{0.00} & 1.00 \\
\midrule
Retrain-KD & 92.44$_{\pm1.58}$\,{\scriptsize\textcolor{blue}{(1.24)}} & 97.68$_{\pm0.66}$\,{\scriptsize\textcolor{blue}{(2.24)}} & 88.15$_{\pm0.22}$\,{\scriptsize\textcolor{blue}{(3.49)}} & 50.80$_{\pm4.05}$\,{\scriptsize\textcolor{blue}{(1.17)}} & 2.00 & 0.07 & 0.06 & \major{0.02} & 0.38 \\
\midrule
QUIT\textsuperscript{$\dagger$} & 51.33$_{\pm7.36}$\,{\scriptsize\textcolor{blue}{(42.34)}} & 61.73$_{\pm7.55}$\,{\scriptsize\textcolor{blue}{(38.19)}} & 53.22$_{\pm5.75}$\,{\scriptsize\textcolor{blue}{(38.42)}} & 48.40$_{\pm3.09}$\,{\scriptsize\textcolor{blue}{(1.22)}} & 30.17 & 1.60 & 0.57 & \major{0.30} & 3.18 \\
UniLogit\textsuperscript{$\dagger$} & 20.55$_{\pm11.05}$\,{\scriptsize\textcolor{blue}{(73.12)}} & 25.15$_{\pm12.60}$\,{\scriptsize\textcolor{blue}{(74.77)}} & 20.21$_{\pm9.96}$\,{\scriptsize\textcolor{blue}{(71.42)}} & 50.21$_{\pm1.53}$\,{\scriptsize\textcolor{blue}{(0.59)}} & 55.10 & 3.94 & 0.79 & \major{0.49} & 3.19 \\
SalUn\textsuperscript{$\dagger$} & 93.40$_{\pm5.89}$\,{\scriptsize\textcolor{blue}{(0.28)}} & 95.37$_{\pm3.08}$\,{\scriptsize\textcolor{blue}{(4.55)}} & 84.31$_{\pm3.42}$\,{\scriptsize\textcolor{blue}{(7.33)}} & 55.32$_{\pm1.18}$\,{\scriptsize\textcolor{blue}{(5.70)}} & 5.50 & 0.31 & 0.15 & \major{0.06} & 3.14 \\
\midrule
NegGrad & 92.65$_{\pm1.69}$\,{\scriptsize\textcolor{blue}{(1.02)}} & 96.60$_{\pm0.83}$\,{\scriptsize\textcolor{blue}{(3.32)}} & 86.44$_{\pm0.82}$\,{\scriptsize\textcolor{blue}{(5.19)}} & 54.31$_{\pm0.42}$\,{\scriptsize\textcolor{blue}{(4.69)}} & 3.79 & 0.28 & 0.11 & \major{0.05} & 2.75 \\
RL & 40.79$_{\pm3.23}$\,{\scriptsize\textcolor{blue}{(52.89)}} & 45.80$_{\pm3.11}$\,{\scriptsize\textcolor{blue}{(54.12)}} & 37.09$_{\pm4.37}$\,{\scriptsize\textcolor{blue}{(54.54)}} & 50.21$_{\pm4.47}$\,{\scriptsize\textcolor{blue}{(0.59)}} & 40.66 & 2.07 & 0.73 & \major{0.41} & 3.41 \\
TLN & 89.46$_{\pm1.15}$\,{\scriptsize\textcolor{blue}{(4.22)}} & 95.11$_{\pm1.26}$\,{\scriptsize\textcolor{blue}{(4.81)}} & 83.99$_{\pm1.21}$\,{\scriptsize\textcolor{blue}{(7.65)}} & 51.49$_{\pm1.22}$\,{\scriptsize\textcolor{blue}{(1.86)}} & 4.76 & 0.37 & 0.16 & \major{0.07} & 3.08 \\
JiT & 93.61$_{\pm0.96}$\,{\scriptsize\textcolor{blue}{(0.06)}} & 94.73$_{\pm0.05}$\,{\scriptsize\textcolor{blue}{(5.19)}} & 83.43$_{\pm0.09}$\,{\scriptsize\textcolor{blue}{(8.21)}} & 56.44$_{\pm0.79}$\,{\scriptsize\textcolor{blue}{(6.82)}} & 5.30 & 0.32 & 0.12 & \major{0.05} & 3.37 \\
UNDIAL & 96.17$_{\pm0.55}$\,{\scriptsize\textcolor{blue}{(2.49)}} & 96.59$_{\pm1.80}$\,{\scriptsize\textcolor{blue}{(3.33)}} & 86.44$_{\pm1.45}$\,{\scriptsize\textcolor{blue}{(5.19)}} & 55.70$_{\pm0.94}$\,{\scriptsize\textcolor{blue}{(6.07)}} & 4.27 & 0.24 & 0.18 & \major{0.06} & 3.17 \\
\major{MUpHT} & \major{95.21$_{\pm1.03}$\,{\scriptsize\textcolor{blue}{(1.54)}}} & \major{98.12$_{\pm0.07}$\,{\scriptsize\textcolor{blue}{(1.80)}}} & \major{83.51$_{\pm0.40}$\,{\scriptsize\textcolor{blue}{(8.13)}}} & \major{47.76$_{\pm0.65}$\,{\scriptsize\textcolor{blue}{(1.87)}}} & \major{3.34} & \major{1.55} & \major{0.72} & \major{0.37} & \major{4.04} \\
\major{MU-MIs} & \major{93.82$_{\pm0.49}$\,{\scriptsize\textcolor{blue}{(0.15)}}} & \major{94.58$_{\pm3.41}$\,{\scriptsize\textcolor{blue}{(5.34)}}} & \major{83.27$_{\pm3.30}$\,{\scriptsize\textcolor{blue}{(8.37)}}} & \major{58.31$_{\pm1.68}$\,{\scriptsize\textcolor{blue}{(8.68)}}} & \major{5.64} & \major{0.34} & \major{0.14} & \major{0.06} & \major{4.99}\\
\midrule
\rowcolor{gray!12} RSF & 92.55$_{\pm1.12}$\,{\scriptsize\textcolor{blue}{(1.13)}} & 97.39$_{\pm0.50}$\,{\scriptsize\textcolor{blue}{(2.53)}} & 87.45$_{\pm0.98}$\,{\scriptsize\textcolor{blue}{(4.18)}} & 56.50$_{\pm1.58}$\,{\scriptsize\textcolor{blue}{(6.87)}} & 3.81 & 0.19 & 0.10 & \major{0.04} & 2.62 \\
\bottomrule
\end{tabular}
\end{adjustbox}
\caption{Performance of MU methods under 10\% random data forgetting. Entries are reported as \(a_{\pm b}\), with mean \(a\) and standard deviation \(b\). The absolute gap against Retrained is given in blue.  Smaller gaps indicate better alignment with Retrained.  
Methods marked with \(\dagger\) were originally proposed for retain-data-aware settings and are run here without retain data.  RTE is the ratio between retraining time and method time (larger values indicate faster unlearning); gray row highlights RSF.}
\label{tab:eval1-compact-main-settings}
\end{table*}

\textbf{Overall unlearning performance.}
Table~\ref{tab:eval1-compact-main-settings} reports the
primary settings under \major{10\% random deletion}. Appendix
Table~\ref{tab:eval1-compact-appendix-settings-random10} covers the
remaining settings at 10\%, \major{and
Tables~\ref{tab:eval1-compact-random20-settings}
and~\ref{tab:eval1-compact-appendix-settings-random20} report
the 20\% results}. We compare all methods against
Retrain, the gold-standard reference, and include Retrain-KD as an
oracle that distills from retrained soft targets.
RSF \major{generally} provides the most balanced behavior across Avg.~Gap and distributional metrics: several baselines can match one isolated quantity, often by over-forgetting or by substantially degrading retain/test utility, but they do not consistently match the retrained model across forgetting, utility, \major{membership inference}, and output distribution.

\textbf{Distributional alignment.}
We measure how closely RSF approximates retrained predictions on forget samples with KL, TV\major{, and JSD} (Table~\ref{tab:eval1-compact-main-settings}; remaining settings in Appendix Tables~\ref{tab:eval1-compact-appendix-settings-random10}, \ref{tab:eval1-compact-random20-settings} and~\ref{tab:eval1-compact-appendix-settings-random20}). Retrain-KD shows that retrained outputs can be closely approximated by optimizing on forget data alone. Among non-oracle baselines with competitive Avg.~Gap, RSF generally gives the best alignment on all three metrics, so its target is not only closer to retraining before optimization but can also be learned by distillation on forget data. \major{The remaining gap to Retrain-KD has three sources} (Appendix~\ref{sec:appendix-target-ladder}, Table~\ref{tab:mean-retrained-flip-summary}): the entropy gate may select a different change set from retraining, the minimal flip can move less top-1 mass, and the rank-based receiver can allocate it differently.

\textbf{Sensitivity to the change budget $\rho$ (Eq. \major{\ref{eq:entropy-gate})}.}
\begin{figure*}[t]
\centering
\includegraphics[width=0.46\textwidth]{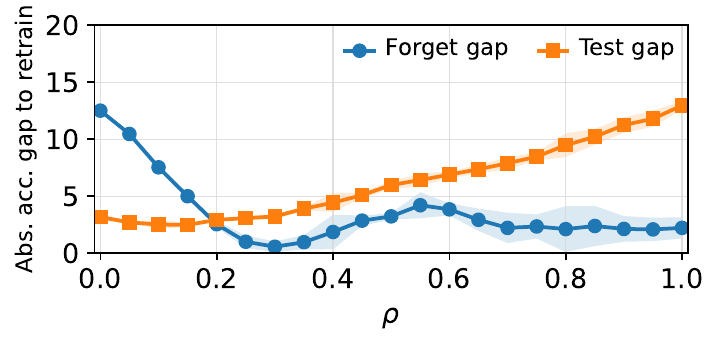}
\hfill
\includegraphics[width=0.46\textwidth]{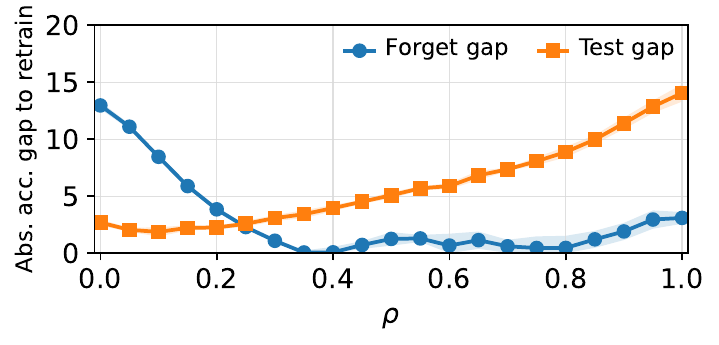}
\caption{Sensitivity of RSF to \(\rho\) on Food-101 with ViT-S, \textbf{left:} 10\% and \textbf{right:} 20\% random deletion. Absolute gaps to the retrained model in forget (FA) and test (TA) accuracy, in percentage points; lower is better. Only \(\rho\) varies; optimization setting is fixed. Sweeps for all settings are in Appendix~\ref{sec:appendix-rsf-sensitivity}.}
\label{fig:rsf-sensitivity-main}
\end{figure*}
RSF has one fundamental parameter, the  change budget \(\rho\).
Figure~\ref{fig:rsf-sensitivity-main} reports the absolute gaps to retraining in FA and TA for \major{one} setting, while
Appendix \ref{sec:appendix-rsf-sensitivity} reports extended diagnostic for all settings.  In this analysis, only \(\rho\) is varied: the KD optimizer, learning rate, number of epochs, and temperature are fixed within each setting.  
Increasing \(\rho\) from small values to moderate budgets sharply reduces the FA gap, showing that RSF moves quickly from under-forgetting toward retrained forget behavior, while the TA gap grows more gradually. Larger budgets (\(\rho > 0.6\)) would impose rank-changing targets on most forget samples, although retraining changes only a minority of argmax decisions. 

\paragraph{\major{Choosing $\rho$ without the retrained model.}}
\begin{wraptable}{r}{0.52\textwidth}
\vspace{-1.2em}
\centering
\footnotesize
\setlength{\tabcolsep}{3pt}
\caption{\major{Ways of choosing \(\rho\) (ten settings). Mean absolute gap to the accuracy of the retrained model, in percentage points (pp), worst setting in parentheses. Rows above the line use the retrained models; rows below do not. \emph{Search to X}: start at \(\rho=0.5\) and bisect until the FA of the unlearned model differs by at most 1 pp from a value X, which is the retrained FA (\(\mathrm{FA}_R\)), its estimate from entropy groups of the forget outputs (\(\widehat{\mathrm{FA}}_H\)), or the validation accuracy of the original model (\(\mathrm{VA}_O\)). \emph{Trials}: distillation runs needed to choose \(\rho\), mean (max).}}

\label{tab:rho-approaches}
\begin{tabular}{@{}lccc@{}}
\toprule
Approach & FA gap $\downarrow$ & TA gap $\downarrow$ & Trials \\
\midrule
Reference tuning & 0.88 {\scriptsize(2.36)} & 4.69 {\scriptsize(8.67)} & --\\ 
Search to $\mathrm{FA}_R$ & 0.82 {\scriptsize(1.59)} & 4.72 {\scriptsize(8.67)} & 3.2 (4) \\
\midrule
Search to $\widehat{\mathrm{FA}}_H$ & 5.40 {\scriptsize(9.90)} & 6.55 {\scriptsize(12.89)} & 3.8 (4) \\
\rowcolor{gray!12} Search to $\mathrm{VA}_O$ & 1.22 {\scriptsize(3.61)} & 4.25 {\scriptsize(8.67)} & 2.7 (4) \\
\bottomrule
\end{tabular}
\vspace{-1em}
\end{wraptable}
\major{Following \citet{deepunlearn2025}, we select hyperparameters, including $\rho$, by comparing against a retrained model, which is unavailable at deployment. We therefore ask whether $\rho$ can be set without it. We search for the $\rho$ at which the FA of the unlearned model matches a given value: starting from $\rho = 0.5$, we distill (Eq.~\ref{eq:forget-only-kd-objective}), measure the FA of the unlearned model, and bisect over $\rho \in \{0, 0.05, \dots, 1\}$ until this FA lies within 1 \major{percentage point} of the given value, for at most four trials (details and a worked example in Appendix~\ref{app:rho-rule}). We consider three choices of this value: the retrained FA ($\mathrm{FA}_R$), which requires the retrained model and serves as a reference; an estimate from the forget outputs alone, obtained by grouping forget samples by entropy ($\widehat{\mathrm{FA}}_H$; Appendix~\ref{app:rho-results}); and the validation accuracy of the original model ($\mathrm{VA}_O$), recorded at training time. $\mathrm{VA}_O$ is a proxy for the retrained FA: under random deletion, the forget set is a random draw from the training pool that the retrained model has not seen, so it should classify it about as accurately as the validation split \citep{scrub2023}. Table~\ref{tab:rho-approaches} compares the three searches with the $\rho$ of our main results, which is selected by comparison with the retrained model (reference tuning). Results are averaged over ten settings (five datasets, 10\% and 20\% deletion).  Searching to $\mathrm{VA}_O$ is within 0.35 points of reference tuning in FA gap, at 2.7 trials on average, whereas searching to $\widehat{\mathrm{FA}}_H$ misses by 5.4 points. Results per setting, and further alternatives such as reusing $\rho$ from other datasets, are in Appendix~\ref{app:rho-results}.\par}

\newcommand{\sd}[1]{{\scriptsize$\pm$#1}}
\begin{table*}[h]
\centering
\majoron
\caption{\major{Ablation of RSF (10\% deletion, same optimization settings and $\rho$, no oracle change masks). $\Delta$FA, $\Delta$RA, $\Delta$TA: absolute gaps to the retrained model in forget, retain and test accuracy (percentage points; three-seed mean, $\pm$ standard deviation). KL: divergence to its outputs on $\mathcal{F}$.
Lower is better. $\gamma$: fixed reduction of the calibrated top-1 logit, chosen per setting against the retrained model.}}
\label{tab:ablation-main}
\setlength{\tabcolsep}{2.5pt}
\resizebox{\textwidth}{!}{%
\begin{tabular}{@{}lcccccccccccc@{}}
\toprule
& \multicolumn{4}{c}{Food-101 / ViT-S} & \multicolumn{4}{c}{Tiny-ImageNet / DeiT-T} & \multicolumn{4}{c}{Oxford Pets / ViT-S} \\
\cmidrule(lr){2-5}\cmidrule(lr){6-9}\cmidrule(lr){10-13}
Variant & $\Delta$FA & $\Delta$RA & $\Delta$TA & KL & $\Delta$FA & $\Delta$RA & $\Delta$TA & KL & $\Delta$FA & $\Delta$RA & $\Delta$TA & KL \\
\midrule
\rowcolor{gray!12} RSF & 0.58\sd{0.47} & 2.78\sd{0.04} & 3.21\sd{0.23} & 0.56 & 0.13\sd{0.51} & 10.34\sd{0.56} & 4.40\sd{0.34} & 0.87 & 1.13\sd{1.12} & 2.53\sd{0.50} & 4.18\sd{0.98} & 0.19 \\
$\rho = 0$ & 12.53\sd{0.14} & 2.49\sd{0.12} & 3.17\sd{0.35} & 0.90 & 22.57\sd{0.18} & 9.38\sd{0.41} & 2.61\sd{0.09} & 1.16 & 5.69\sd{0.32} & 1.54\sd{0.58} & 2.49\sd{0.69} & 0.20 \\
$\rho = 1$ & 2.19\sd{0.93} & 11.84\sd{0.46} & 12.96\sd{0.37} & 1.19 & 3.63\sd{0.28} & 16.92\sd{1.05} & 10.72\sd{0.55} & 1.55 & 17.10\sd{3.52} & 13.27\sd{2.25} & 16.16\sd{2.01} & 1.21 \\
Random gate & 4.70\sd{0.73} & 4.25\sd{0.09} & 5.78\sd{0.36} & 0.79 & 6.15\sd{0.36} & 11.80\sd{0.54} & 6.53\sd{0.39} & 1.30 & 1.75\sd{1.12} & 2.73\sd{0.60} & 4.55\sd{0.82} & 0.28 \\
\midrule
Entropy, fixed $\gamma$ & 0.24\sd{0.33} & 3.23\sd{0.44} & 3.60\sd{0.36} & 0.58 & 2.03\sd{0.13} & 10.36\sd{0.61} & 3.95\sd{0.12} & 0.88 & 1.32\sd{0.67} & 2.48\sd{0.98} & 3.67\sd{0.79} & 0.20 \\
Random, fixed $\gamma$ & 0.05\sd{0.49} & 5.31\sd{0.33} & 6.75\sd{0.25} & 0.86 & 0.80\sd{0.16} & 12.52\sd{0.54} & 7.03\sd{0.68} & 1.25 & 0.79\sd{2.13} & 2.56\sd{0.41} & 4.90\sd{0.51} & 0.29 \\
\bottomrule
\end{tabular}}
\end{table*}

\paragraph{\major{Ablations.}}
\major{Table~\ref{tab:ablation-main} replaces one component of RSF at a time, under matched optimization and same $\rho$. We remove the changing branch ($\rho = 0$) or the gate (every forget sample is flipped, $\rho = 1$), and replace the entropy gate with a random gate that selects a fraction $\rho$ of forget samples uniformly at random. In RSF, the changing branch lowers the calibrated top-1 logit of each selected sample by its margin over the runner-up, so the reduction is set per sample (adaptive); we compare it with a fixed reduction $\gamma$, the same for all selected samples, under random or entropy gate. The results show that:
(i) both branches of Section~\ref{sec:method} are needed: without the changing branch the unlearned model keeps the original FA (FA gap 5.7--22.6\, percentage points), while flipping every forget sample raises the TA gap to 10.7--16.2\, percentage points;
(ii) entropy selection outperforms random selection: the random gate gives a higher KL and a larger TA gap in all settings under both adjustments, although on Oxford Pets with the adaptive reduction the TA difference is within one standard deviation;
(iii) with $\gamma$ chosen against the retrained model, a fixed reduction performs on par with the adaptive one, but it adds a second hyperparameter whose best value varies across settings (2 to 4.5).}
\section{Limitations}
\label{sec:limitations}

Our decomposition in Section~\ref{sec:understanding-retraining} is empirical.
RSF assumes that the original top-1 class is a meaningful donor: when \(O\) is inaccurate on \(\mathcal{F}\), \(a_i\) and \(y_i\) can diverge and top-1 removal may no longer approximate deletion semantics. Its rank-based receiver is conservative when retraining sends mass to classes that were not plausible under \(O\). 
\major{The rule for setting \(\rho\) without \(R\) assumes random deletion, under which the validation accuracy of \(O\) approximates the retrained forget accuracy.} \major{Finally, RSF operates on outputs: it approximates \(p_i^R\) on \(\mathcal{F}\) and does not constrain internal representations, which is outside our scope. A white-box audit (Appendix~\ref{app:whitebox-audit}) shows that forget samples remain distinguishable from unseen samples in the internal representations of the unlearned model, for RSF and even for Retrain-KD, which distills directly from \(R\).}
\section{Conclusion}
\label{sec:conclusion}

We studied MU as a target-construction problem: can the retrained output on forget samples be approximated from the original model and the forget data alone? We found that uncertainty predicts which samples change argmax; for those samples, mass is mostly removed from the original top-1 class and redistributed according to the original rank structure; argmax-stable samples benefit from mild calibration. These observations shaped RSF, a construction of synthetic targets for knowledge-distillation unlearning. \major{Models distilled from RSF targets generally match retrained outputs on forget samples more closely than the evaluated forget-only baselines, with competitive utility.}

\subsection*{AI use statement}

In this work, we used generative AI tools for: assist in the writing of proofs, propose or refine hypotheses, provide feedback on research  methodology or experiments, implement methods.
We have not used generative AI tools for: 
help develop theoretical models or conceptual frameworks, formulate mathematical claims, provide critical ingredients for proving mathematical claims, assist with translation, clean and reformat dataset, support qualitative, thematic data analysis, interpret results. Not applicable to this work: generate synthetic data sets.

Additionally, we used generative AI tools for: suggest experimental parameters, create or edit software code, summarize or analyse existing literature, identify relevant literature. We have reviewed all AI-assisted work. Generated code has been manually verified by one author of the paper. We take responsibility for the final content of this work, including text, claims or artifacts produced with the aid of generative AI.

\bibliographystyle{iclr2027_conference} 
\bibliography{reference}

@inproceedings{salun2024,
  title = {Towards Generic and Efficient Machine Unlearning via Weight Saliency},
  author = {Fan, Chongyu and Liu, Jiancheng and Zhang, Yihua and Wei, Dennis and Wong, Eric and Liu, Sijia},
  booktitle = {International Conference on Learning Representations},
  year = {2024},
  url = {https://github.com/OPTML-Group/Unlearn-Saliency}
}

@inproceedings{deepunlearn2025,
  title={Deep unlearn: Benchmarking machine unlearning for image classification},
  author={Cadet, Xavier F and Borovykh, Anastasia and Malekzadeh, Mohammad and Ahmadi-Abhari, Sara and Haddadi, Hamed},
  booktitle={2025 IEEE 10th European Symposium on Security and Privacy (EuroS\&P)},
  pages={939--962},
  year={2025},
  organization={IEEE}
}

@inproceedings{scrub2023,
  title = {{SCRUB}: A Tool for Selective Forgetting of Learned Behaviors in Deep Neural Networks},
  author = {Kurmanji, Meghdad and Triantafillou, Peter and Hayes, Jamie and Triantafillou, Eleni},
  booktitle = {International Conference on Machine Learning},
  year = {2023},
  url = {https://github.com/meghdadk/SCRUB}
}

@inproceedings{badteaching2023,
  title = {Can Bad Teaching Induce Forgetting? Unlearning in Deep Networks Using an Incompetent Teacher},
  author = {Chundawat, Vikram S. and Tarun, Ayush K. and Mandal, Murari and Kankanhalli, Mohan},
  booktitle = {AAAI Conference on Artificial Intelligence},
  volume = {37},
  number = {6},
  pages = {7210--7217},
  year = {2023},
  doi = {10.1609/aaai.v37i6.25879},
  url = {https://github.com/vikram2000b/bad-teaching-unlearning}
}

@inproceedings{lotus2025,
  title = {{LoTUS}: Large-Scale Machine Unlearning with a Taste of Uncertainty},
  author = {Spartalis, Christoforos N. and Semertzidis, Theodoros and Gavves, Efstratios and Daras, Petros},
  booktitle = {IEEE/CVF Conference on Computer Vision and Pattern Recognition},
  year = {2025},
  url = {https://github.com/cspartalis/LoTUS}
}

@article{fedquit2026,
  title = {{FedQUIT}: On-Device Federated Unlearning via a Quasi-Competent Virtual Teacher},
  author = {Mora, Alessio and Valerio, Lorenzo and Bellavista, Paolo and Passarella, Andrea},
  journal = {arXiv preprint},
  year = {2026}
}

@inproceedings{undial2025,
  title = {{UNDIAL}: Self-Distillation with Adjusted Logits for Robust Unlearning in Large Language Models},
  author = {Dong, Yijiang River and Lin, Hongzhou and Belkin, Mikhail and Huerta, Ramon and Vuli{\'c}, Ivan},
  booktitle = {Proceedings of the 2025 Conference of the Nations of the Americas Chapter of the Association for Computational Linguistics: Human Language Technologies},
  pages = {8827--8840},
  year = {2025},
  url = {https://github.com/dong-river/LLM_unlearning}
}

@inproceedings{unilogit2025,
  title = {Unilogit: Robust Machine Unlearning for {LLM}s Using Uniform-Target Self-Distillation},
  author = {Vasilev, Stefan and Herold, Christian and Liao, Baohao and Hashemi, Seyyed Hadi and Khadivi, Shahram and Monz, Christof},
  booktitle = {Findings of the Association for Computational Linguistics: ACL 2025},
  pages = {22453--22472},
  year = {2025},
  url = {https://github.com/eBay/Unilogit}
}

@article{xu2024solutions,
  title = {Machine Unlearning: Solutions and Challenges},
  author = {Xu, Jie and Wu, Zihan and Wang, Cong and Jia, Xiaohua},
  journal = {IEEE Transactions on Emerging Topics in Computational Intelligence},
  volume = {8},
  number = {3},
  pages = {2150--2168},
  year = {2024},
  doi = {10.1109/TETCI.2024.3379240}
}

@article{zhang2023review,
  title = {A Review on Machine Unlearning},
  author = {Zhang, Haibo and Nakamura, Toru and Isohara, Takamasa and Sakurai, Kouichi},
  journal = {SN Computer Science},
  volume = {4},
  number = {4},
  pages = {337},
  year = {2023},
  doi = {10.1007/s42979-023-01767-4}
}

@inproceedings{golatkar2020eternal,
  title={Eternal sunshine of the spotless net: Selective forgetting in deep networks},
  author={Golatkar, Aditya and Achille, Alessandro and Soatto, Stefano},
  booktitle={2020 IEEE/CVF Conference on Computer Vision and Pattern Recognition (CVPR)},
  pages={9301--9309},
  year={2020},
  organization={IEEE}
}

@inproceedings{ahmed2025towards,
  title={Towards source-free machine unlearning},
  author={Ahmed, Sk Miraj and Basaran, Umit Yigit and Raychaudhuri, Dripta S and Dutta, Arindam and Kundu, Rohit and Niloy, Fahim Faisal and Guler, Basak and Roy-Chowdhury, Amit K},
  booktitle={Proceedings of the IEEE/CVF Conference on Computer Vision and Pattern Recognition},
  pages={4948--4957},
  year={2025}
}

@inproceedings{wang2025llm,
  title={Llm unlearning via loss adjustment with only forget data},
  author={Wang, Yaxuan and Wei, Jiaheng and Liu, Yuhao and Pang, Jinlong and Liu, Quan and Shah, Ankit Parag and Bao, Yujia and Liu, Yang and Wei, Wei},
  booktitle={International Conference on Learning Representations},
  volume={2025},
  pages={43076--43104},
  year={2025}
}

@article{lee2026ruago,
  title={RUAGO: Effective and Practical Retain-Free Unlearning via Adversarial Attack and OOD Generator},
  author={Lee, SangYong and Chung, Sangjun and Woo, Simon},
  journal={Advances in Neural Information Processing Systems},
  volume={38},
  pages={145088--145121},
  year={2026}
}

@inproceedings{kunananthaseelan2026diet,
  title={DIET: Machine Unlearning on a Data-Diet},
  author={Kunananthaseelan, Nilakshan and Wu, Jing and Le, Trung and Haffari, Gholamreza and Harandi, Mehrtash},
  booktitle={Proceedings of the AAAI Conference on Artificial Intelligence},
  volume={40},
  number={27},
  pages={22698--22706},
  year={2026}
}

@inproceedings{bonato2024retain,
  title={Is retain set all you need in machine unlearning? restoring performance of unlearned models with out-of-distribution images},
  author={Bonato, Jacopo and Cotogni, Marco and Sabetta, Luigi},
  booktitle={European Conference on Computer Vision},
  pages={1--19},
  year={2024},
  organization={Springer}
}

@article{
foster2024information,
title={An Information Theoretic Approach to Machine Unlearning},
author={Jack Foster and Kyle Fogarty and Stefan Schoepf and Zack Dugue and Cengiz Oztireli and Alexandra Brintrup},
journal={Transactions on Machine Learning Research},
issn={2835-8856},
year={2025},
url={https://openreview.net/forum?id=t1utIThKHD},
note={}
}

@online{GDPR2016a,
  date       = {2016-05-04},
  location   = {OJ L 119, 4.5.2016, p. 1--88},
  title      = {Regulation ({EU}) 2016/679 of the {European} {Parliament} and of the {Council}},
  url        = {https://data.europa.eu/eli/reg/2016/679/oj},
  titleaddon = {of 27 {April} 2016 on the protection of natural persons with regard to the processing of personal data and on the free movement of such data, and repealing {Directive} 95/46/{EC} ({General} {Data} {Protection} {Regulation})},
  author     = {{European Parliament} and {Council of the European Union}},
  urldate    = {2024-04-13},
  year = {2016}
}

@misc{ccpa2018,
  author       = {{State of California}},
  title        = {California Consumer Privacy Act of 2018},
  year         = {2018},
  note         = {Cal. Civ. Code \S~1798.105, Right to Delete},
  howpublished = {\url{https://oag.ca.gov/privacy/ccpa}}
}

@inproceedings{cheng2026remaining,
  title={Remaining-data-free machine unlearning by suppressing sample contribution},
  author={Cheng, Xinwen and Huang, Zhehao and Zhou, Wenxing and He, Zhengbao and Yang, Ruikai and Wu, Yingwen and Huang, Xiaolin},
  booktitle={International Conference on Learning Representations},
  volume={2026},
  pages={27521--27549},
  year={2026}
}

@article{wang2024rkld,
  title={Rkld: Reverse kl-divergence-based knowledge distillation for unlearning personal information in large language models},
  author={Wang, Bichen and Zi, Yuzhe and Sun, Yixin and Zhao, Yanyan and Qin, Bing},
  journal={arXiv preprint arXiv:2406.01983},
  year={2024}
}

@article{cotogni2023duck,
  title={Duck: Distance-based unlearning via centroid kinematics},
  author={Cotogni, Marco and Bonato, Jacopo and Sabetta, Luigi and Pelosin, Francesco and Nicolosi, Alessandro},
  journal={arXiv preprint arXiv:2312.02052},
  year={2023}
}

@inproceedings{foster2024fast,
  title={Fast machine unlearning without retraining through selective synaptic dampening},
  author={Foster, Jack and Schoepf, Stefan and Brintrup, Alexandra},
  booktitle={Proceedings of the AAAI conference on artificial intelligence},
  volume={38},
  number={11},
  pages={12043--12051},
  year={2024}
}

@inproceedings{wu2025munba,
  title={Munba: Machine unlearning via nash bargaining},
  author={Wu, Jing and Harandi, Mehrtash},
  booktitle={2025 IEEE/CVF International Conference on Computer Vision (ICCV)},
  pages={1--12},
  year={2025},
  organization={IEEE}
}

@inproceedings{ye2025towards,
  title={Towards safe machine unlearning: A paradigm that mitigates performance degradation},
  author={Ye, Shanshan and Lu, Jie and Zhang, Guangquan},
  booktitle={Proceedings of the ACM on Web Conference 2025},
  pages={4635--4652},
  year={2025}
}

@inproceedings{ijcai2025zspag,
  title     = {Zero-Shot Machine Unlearning with Proxy Adversarial Data Generation },
  author    = {Chen, Huiqiang and Zhu, Tianqing  and Yu, Xin and Zhou, Wanlei },
  booktitle = {Proceedings of the Thirty-Fourth International Joint Conference on
               Artificial Intelligence, {IJCAI-25}},
  publisher = {International Joint Conferences on Artificial Intelligence Organization},
  editor    = {James Kwok},
  pages     = {339--347},
  year      = {2025},
  month     = {8},
  note      = {Main Track},
  doi       = {10.24963/ijcai.2025/39},
  url       = {https://doi.org/10.24963/ijcai.2025/39},
}

@article{jia2023model,
  title={Model sparsity can simplify machine unlearning},
  author={Jia, Jinghan and Liu, Jiancheng and Ram, Parikshit and Yao, Yuguang and Liu, Gaowen and Liu, Yang and Sharma, Pranay and Liu, Sijia},
  journal={Advances in neural information processing systems},
  volume={36},
  pages={51584--51605},
  year={2023}
}

@article{chundawat2023zero,
  title={Zero-shot machine unlearning},
  author={Chundawat, Vikram S and Tarun, Ayush K and Mandal, Murari and Kankanhalli, Mohan},
  journal={IEEE Transactions on Information Forensics and Security},
  volume={18},
  pages={2345--2354},
  year={2023},
  publisher={IEEE}
}

@article{tarun2023fast,
  title={Fast yet effective machine unlearning},
  author={Tarun, Ayush K and Chundawat, Vikram S and Mandal, Murari and Kankanhalli, Mohan},
  journal={IEEE transactions on neural networks and learning systems},
  volume={35},
  number={9},
  pages={13046--13055},
  year={2023},
  publisher={IEEE}
}

@inproceedings{chen2023boundary,
  title={Boundary unlearning: Rapid forgetting of deep networks via shifting the decision boundary},
  author={Chen, Min and Gao, Weizhuo and Liu, Gaoyang and Peng, Kai and Wang, Chen},
  booktitle={2023 IEEE/CVF Conference on Computer Vision and Pattern Recognition (CVPR)},
  pages={7766--7775},
  year={2023},
  organization={IEEE}
}

@inproceedings{mehta2022deep,
  title={Deep unlearning via randomized conditionally independent hessians},
  author={Mehta, Ronak and Pal, Sourav and Singh, Vikas and Ravi, Sathya N},
  booktitle={2022 IEEE/CVF Conference on Computer Vision and Pattern Recognition (CVPR)},
  pages={10412--10421},
  year={2022},
  organization={IEEE}
}

@article{khalil2026coun,
  title={Coun: Empowering machine unlearning via contrastive learning},
  author={Khalil, Yasser and Setayesh, Mehdi and Li, Hongliang},
  journal={Advances in Neural Information Processing Systems},
  volume={38},
  pages={131254--131283},
  year={2026}
}

@inproceedings{cha2024learning,
  title={Learning to unlearn: Instance-wise unlearning for pre-trained classifiers},
  author={Cha, Sungmin and Cho, Sungjun and Hwang, Dasol and Lee, Honglak and Moon, Taesup and Lee, Moontae},
  booktitle={Proceedings of the AAAI conference on artificial intelligence},
  volume={38},
  number={10},
  pages={11186--11194},
  year={2024}
}

@InProceedings{qian2026cvpr,
    author    = {Qian, Chengyao and Wu, Jing and Le, Trung and Phung, Dinh and Harandi, Mehrtash},
    title     = {pH-Strips for Selective Forgetting: A Blunt but Fast Diagnostic Baseline for Machine Unlearning},
    booktitle = {Proceedings of the IEEE/CVF Conference on Computer Vision and Pattern Recognition (CVPR)},
    month     = {June},
    year      = {2026},
    pages     = {3306-3315}
}

@article{hinton2015distilling,
  title={Distilling the knowledge in a neural network},
  author={Hinton, Geoffrey and Vinyals, Oriol and Dean, Jeff},
  journal={arXiv preprint arXiv:1503.02531},
  year={2015}
}

@article{gou2021knowledge,
  title={Knowledge distillation: A survey},
  author={Gou, Jianping and Yu, Baosheng and Maybank, Stephen J and Tao, Dacheng},
  journal={International journal of computer vision},
  volume={129},
  number={6},
  pages={1789--1819},
  year={2021},
  publisher={Springer}
}

@inproceedings{shokri2017membership,
  title={Membership inference attacks against machine learning models},
  author={Shokri, Reza and Stronati, Marco and Song, Congzheng and Shmatikov, Vitaly},
  booktitle={2017 IEEE symposium on security and privacy (SP)},
  pages={3--18},
  year={2017},
  organization={IEEE}
}

@inproceedings{song2021systematic,
  title={Systematic evaluation of privacy risks of machine learning models},
  author={Song, Liwei and Mittal, Prateek},
  booktitle={30th USENIX Security Symposium (USENIX Security 21)},
  pages={2615--2632},
  year={2021}
}

@inproceedings{song2019privacy,
  author       = {Liwei Song and
                  Reza Shokri and
                  Prateek Mittal},
  editor       = {Lorenzo Cavallaro and
                  Johannes Kinder and
                  XiaoFeng Wang and
                  Jonathan Katz},
  title        = {Privacy Risks of Securing Machine Learning Models against Adversarial
                  Examples},
  booktitle    = {Proceedings of the 2019 {ACM} {SIGSAC} Conference on Computer and
                  Communications Security, {CCS} 2019, London, UK, November 11-15, 2019},
  pages        = {241--257},
  publisher    = {{ACM}},
  year         = {2019},
  url          = {https://doi.org/10.1145/3319535.3354211},
  doi          = {10.1145/3319535.3354211},
  bibsource    = {dblp computer science bibliography, https://dblp.org}
}

@inproceedings{yeom2018privacy,
  title={Privacy risk in machine learning: Analyzing the connection to overfitting},
  author={Yeom, Samuel and Giacomelli, Irene and Fredrikson, Matt and Jha, Somesh},
  booktitle={2018 IEEE 31st computer security foundations symposium (CSF)},
  pages={268--282},
  year={2018},
  organization={IEEE}
}

@inproceedings{carlini2022membership,
  title={Membership inference attacks from first principles},
  author={Carlini, Nicholas and Chien, Steve and Nasr, Milad and Song, Shuang and Terzis, Andreas and Tramer, Florian},
  booktitle={2022 IEEE symposium on security and privacy (SP)},
  pages={1897--1914},
  year={2022},
  organization={IEEE}
}

@article{liu2022membership,
  title={Membership inference attacks against machine learning models via prediction sensitivity},
  author={Liu, Lan and Wang, Yi and Liu, Gaoyang and Peng, Kai and Wang, Chen},
  journal={IEEE Transactions on Dependable and Secure Computing},
  volume={20},
  number={3},
  pages={2341--2347},
  year={2022},
  publisher={IEEE}
}

@techreport{krizhevsky2009learning,
  title={Learning Multiple Layers of Features from Tiny Images},
  author={Krizhevsky, Alex},
  year={2009},
  institution={University of Toronto}
}

@inproceedings{bossard2014food,
  title={Food-101 -- Mining Discriminative Components with Random Forests},
  author={Bossard, Lukas and Guillaumin, Matthieu and Van Gool, Luc},
  booktitle={European Conference on Computer Vision},
  pages={446--461},
  year={2014},
  publisher={Springer},
  doi={10.1007/978-3-319-10599-4_29}
}

@InProceedings{parkhi12a,
  author    = {Omkar M. Parkhi and Andrea Vedaldi and Andrew Zisserman and C. V. Jawahar},
  title     = {Cats and Dogs},
  booktitle = {IEEE Conference on Computer Vision and Pattern Recognition},
  year      = {2012}
}

@InProceedings{krause2013_cars,
  author    = {Krause, Jonathan and Stark, Michael and Deng, Jia and Fei-Fei, Li},
  title     = {3D Object Representations for Fine-Grained Categorization},
  booktitle = {Proceedings of the IEEE International Conference on Computer Vision (ICCV) Workshops},
  month     = {June},
  year      = {2013}
}

@inproceedings{deng2009imagenet,
  title={ImageNet: A large-scale hierarchical image database},
  author={Deng, Jia and Dong, Wei and Socher, Richard and Li, Li-Jia and Li, Kai and Fei-Fei, Li},
  booktitle={IEEE Conference on Computer Vision and Pattern Recognition (CVPR)},
  pages={248--255},
  year={2009}
}

@article{le2015tiny,
  title={Tiny imagenet visual recognition challenge},
  author={Le, Ya and Yang, Xuan},
  journal={CS 231N},
  volume={7},
  number={7},
  pages={3},
  year={2015}
}

@inproceedings{touvron2021training,
  title={Training data-efficient image transformers \& distillation through attention},
  author={Touvron, Hugo and Cord, Matthieu and Douze, Matthijs and Massa, Francisco and Sablayrolles, Alexandre and J{\'e}gou, Herv{\'e}},
  booktitle={International conference on machine learning},
  pages={10347--10357},
  year={2021},
  organization={PMLR}
}

@article{dosovitskiy2020image,
  title={An image is worth 16x16 words: Transformers for image recognition at scale},
  author={Dosovitskiy, Alexey},
  journal={arXiv preprint arXiv:2010.11929},
  year={2020}
}

@inproceedings{nasr2019comprehensive,
  title={Comprehensive privacy analysis of deep learning: Passive and active white-box inference attacks against centralized and federated learning},
  author={Nasr, Milad and Shokri, Reza and Houmansadr, Amir},
  booktitle={2019 IEEE symposium on security and privacy (SP)},
  pages={739--753},
  year={2019},
  organization={IEEE}
}

@inproceedings{leino2020stolen,
  title={Stolen memories: Leveraging model memorization for calibrated $\{$White-Box$\}$ membership inference},
  author={Leino, Klas and Fredrikson, Matt},
  booktitle={29th USENIX security symposium (USENIX Security 20)},
  pages={1605--1622},
  year={2020}
}

@article{lee2018simple,
  title={A simple unified framework for detecting out-of-distribution samples and adversarial attacks},
  author={Lee, Kimin and Lee, Kibok and Lee, Honglak and Shin, Jinwoo},
  journal={Advances in neural information processing systems},
  volume={31},
  year={2018}
}

@inproceedings{jeon2026information,
  title={An information theoretic evaluation metric for strong unlearning},
  author={Jeon, Dongjae and Jeung, Wonje and Kim, Taeheon and No, Albert and Choi, Jonghyun},
  booktitle={Proceedings of the AAAI Conference on Artificial Intelligence},
  volume={40},
  number={26},
  pages={22173--22181},
  year={2026}
}

\clearpage
\appendix
\section{Notation and Abbreviations}
\label{sec:appendix-notation}

\major{Table~\ref{tab:notation-glossary} summarizes the notation used in Sections~3--6 and the diagnostic appendix. Model superscripts indicate the source of a probability distribution, whereas subscripts identify samples and classes.}

\major{The subscript \(i\) indexes a sample and \(c\) a class. The predictive distributions and targets (\(p_i^M\), \(\bar p_i^R\), \(\hat p_i\), \(p_i^{\mathrm{stable}}\), \(p_i^{\mathrm{change}}\)), the receiver distributions (\(r_i\), \(r_i^{\mathrm{RUF}}\)), the one-hot vectors (\(e_c\)) and the logits \(z_i\) are vectors over the \(C\) classes, and an additional class index selects one entry (e.g., \(r_{i,c}\)). Apart from the input \(x_i\), all other quantities indexed by \(i\) are scalars.}

\begingroup
\small
\setlength{\tabcolsep}{5pt}
\renewcommand{\arraystretch}{1.12}
\begin{longtable}{@{}p{0.23\textwidth}p{0.72\textwidth}@{}}
\caption{\major{Notation and abbreviations. A change budget, a realized argmax-change
rate, and a change frequency across retraining seeds are distinct quantities.}}
\label{tab:notation-glossary}\\
\toprule
Symbol or abbreviation & Meaning \\
\midrule
\endfirsthead
\toprule
Symbol or abbreviation & Meaning (continued) \\
\midrule
\endhead
\bottomrule
\endfoot
\multicolumn{2}{@{}l}{\textbf{Data and model references}}\\
\(\mathcal D\) & Training dataset.\\
\(N\) & Number of training samples.\\
\((x_i,y_i)\) & Input--label pair for sample \(i\).\\
\(i\) & Sample index.\\
\(c\) & Class index.\\
\(C\) & Number of classes.\\
\(\mathcal F\) & Forget set.\\
\(\mathcal D_{\mathrm r}\) & Retain set, \(\mathcal D\setminus\mathcal F\).\\
\(O\) & Original model.\\
\(R\) & Retrained reference.\\
\(U\) & Unlearned model.\\
\(R_s\) & Reference model from retraining run \(s\).\\
\(S\) & Number of same-split retraining runs.\\
\(p_i^M\) & Predictive distribution of model \(M\) on \(x_i\)\major{, for \(M\in\{O,R,R_s,U\}\): the vector of class probabilities (softmax output)}. \\
\(p_{i,c}^M\) & Probability assigned to class \(c\) by model \(M\) on \(x_i\)\major{; e.g., \(p^O_{i,c}\) for the original model}. \\
\(\bar p_i^R\) & Mean predictive distribution \(S^{-1}\sum_s p_i^{R_s}\).\\
\(\hat p_i\) & Synthetic distillation target for sample \(i\).\\
\major{\(\hat p_{i,c}\)} & \major{Probability assigned to class \(c\) by the synthetic target \(\hat p_i\).} \\
\midrule
\multicolumn{2}{@{}l}{\textbf{Class changes and probability-mass diagnostics}}\\
\(a_i,b_i\) & Original and single-reference retrained top-1 classes.\\
\(\chi_i,\hat\chi_i\) & Indicators that the retrained prediction or synthetic target, respectively, differs from the original top-1 class.\\
\(\chi_i^{\bar R}\) & Mean-reference change indicator: \(\major{\ind}[a_i\ne\arg\max_c\bar p_{i,c}^R]\).\\
\(\pi_i^R\) & Fraction of retraining seeds whose predicted class differs from \(a_i\). Values \(0\), \(1\), and strictly between them indicate consensus-stable, consensus-changed, and ambiguous samples.\\
\major{\(N_{\mathrm{chg}}\)} & \major{Number of forget samples whose original and mean-retrained predictions differ, \(\sum_{i\in\mathcal F}\chi_i^{\bar R}\).} \\
\(H(p)\) & Predictive entropy, \(-\sum_c p_c\log p_c\).\\
\((z)_+,\major{\ind}[\cdot]\) & Positive part \(\max(0,z)\), and indicator of a true condition.\\
\(\ell_{i,c}\) & Positive probability loss for class \(c\) relative to the original output, using the retrained reference specified in the diagnostic.\\
\major{\(v_{i,c}\)} & \major{Positive probability gain for class \(c\) relative to the original output, using the retrained reference specified in the diagnostic.} \\
\(M_i^-,\omega_i^{\mathrm{top1}}\) & Total removed mass \(\sum_c\ell_{i,c}\), and its fraction supplied by the original top-1 class, \(\ell_{i,a_i}/M_i^-\), when \(M_i^->0\).\\
\midrule
\multicolumn{2}{@{}l}{\textbf{RSF target construction}}\\
\(\rho,g_i(\rho)\) & Change budget and binary entropy gate selecting that fraction of forget samples for the changing branch. The budget is not the realized post-KD change rate.\\
\(p_i^{\mathrm{stable}}\) & Calibrated distribution used as the stable-branch target.\\
\(p_i^{\mathrm{change}}\) & Changing-branch target.\\
\(T_i\) & Original non-top-1 mass, \(1-p_{i,a_i}^O\).\\
\(\tilde p_i^{\mathrm{top}}\) & Calibrated probability assigned to the original top-1 class.\\
\(\tilde T_i\) & Calibrated tail mass, \(1-\tilde p_i^{\mathrm{top}}\).\\
\(\tau,\tau_S\) & Full-temperature diagnostic parameter and top-1-tail calibration temperature; RSF fixes \(\tau_S=1.5\).\\
\(c_i^{(2)}\) & Highest-probability alternative to \(a_i\) under \(p_i^{\mathrm{stable}}\).\\
\(e_{a_i}\) & One-hot vector for the original top-1 class \(a_i\).\\
\(r_i,m_i\) & Receiver distribution over alternatives and probability mass transferred from the original top-1 class.\\
\(\varepsilon_{\mathrm{num}}\) & Small additional probability-mass transfer to break the top-1/runner-up tie.\\
\(\mathcal L_U^{\mathrm F}\) & Forget-only distillation objective, averaging \(D_{\mathrm{KL}}(\hat p_i\|p_i^U)\) over \(\mathcal F\).\\
\midrule
\multicolumn{2}{@{}l}{\textbf{Methods, architectures, and evaluation}}\\
MU; KD & Machine unlearning; knowledge distillation.\\
RSF; RUF & Rank-Spread Flip; Runner-Up Flip (one-receiver ablation).\\
Retrain-KD & Oracle baseline distilled directly from retrained-model predictions.\\
RL; NegGrad & Random Labels; negative-gradient unlearning.\\
QUIT; UniLogit; UNDIAL; SalUn; JiT; TLN & Cited baseline method names; their objectives and adaptations are specified in the experimental protocol appendix. TLN denotes targeted label noise.\\
DeiT-T; ViT-S; ResNet-18 & DeiT-Tiny; Vision Transformer Small; 18-layer residual network.\\
FA; RA; TA & Forget-, retain-, and test-set classification accuracy.\\
MIA & Membership inference attack.\\
AUROC & Area under the receiver operating characteristic curve.\\
Avg. Gap & Mean absolute difference from Retrain across FA, RA, TA, and U-MIA accuracy, on a common scale.\\
KL; TV & Kullback--Leibler divergence and total variation distance. Directional comparisons use \(D_{\mathrm{KL}}(p^R\|p^U)\), or the synthetic target in place of \(p^U\).\\
Symmetric KL & \(\tfrac12[D_{\mathrm{KL}}(p\|q)+D_{\mathrm{KL}}(q\|p)]\), averaged over samples for pairwise retraining comparisons.\\
JSD & Jensen--Shannon divergence, \(\tfrac12D_{\mathrm{KL}}(p\|m)+\tfrac12D_{\mathrm{KL}}(q\|m)\), where \(m=(p+q)/2\). Natural logarithms give range \([0,\log 2]\).\\
ArgAgree; Chg.; Chg. \(F_1\) & Top-1 agreement with the reference; argmax-change rate relative to \(O\); and \(F_1\) agreement between predicted and reference change masks.\\
Moved & Mean \(D_{\mathrm{TV}}(p_i^O,\hat p_i)\).\\
RTE & Runtime efficiency: retraining time divided by unlearning time, as defined in Section~6.\\
\major{pp} & \major{Percentage points: the unit of a difference between two accuracies.} \\
\end{longtable}
\endgroup

\paragraph{Reference conventions.}
The argmax of \(\bar p_i^R\) need not coincide with the prediction of every
\(R_s\). In particular, \(\chi_i^{\bar R}\) is a binary decision based on
the mean probability vector, whereas \(\pi_i^R\) measures disagreement with
the original prediction across individual retraining seeds. Mean-reference
stable samples satisfy \(\chi_i^{\bar R}=0\); consensus-stable samples satisfy
\(\pi_i^R=0\). These conditions are not interchangeable.

\section{Evaluation Metrics and Diagnostic Quantities}
\label{sec:appendix-evaluation-objective}

\noindent\textbf{Predictive entropy.}
Predictive uncertainty is measured by entropy:
\begin{equation}
    H(p)=-\sum_{c=1}^{C}p_c\log p_c.
    \label{eq:entropy}
\end{equation}

\medskip
\noindent\textbf{KL divergence.}
For probability vectors \(p\) and \(q\), the Kullback--Leibler
(KL) divergence is
\begin{equation}
    D_{\mathrm{KL}}(p\|q)
    =\sum_{c=1}^{C}p_c\log\frac{p_c}{q_c}.
    \label{eq:kl-divergence}
\end{equation}
\major{We compute divergence for each forget sample and then average.
Target-only diagnostics compare \(\hat p_i\) with \(\bar p_i^R\);
end-to-end evaluation compares \(p_i^U=p^U(x_i)\) with the
designated retrained reference \(p_i^R\). For directional comparisons to Retrain, the retrained distribution is the first argument.
For pairwise retraining variability, symmetric KL is
\(\tfrac12[D_{\mathrm{KL}}(p\|q)+D_{\mathrm{KL}}(q\|p)]\).}

\medskip
\noindent\textbf{Total variation.}
Total variation (TV) measures the probability mass that must be
redistributed to turn one distribution into the other:
\begin{equation}
    D_{\mathrm{TV}}(p,q)
    =\frac12\sum_{c=1}^{C}|p_c-q_c|.
    \label{eq:tv-distance}
\end{equation}
\major{We average per-sample TV using the same references as for KL.
The diagnostic ``Moved'' instead measures
\(D_{\mathrm{TV}}(p_i^O,\hat p_i)\): the change from the original
output to the synthetic target.}

\medskip
\noindent\textbf{Jensen--Shannon divergence.}
\major{For \(m=(p+q)/2\), Jensen--Shannon divergence (JSD) is}
\begin{equation}
    D_{\mathrm{JS}}(p,q)
    =\frac12 D_{\mathrm{KL}}(p\|m)
    +\frac12 D_{\mathrm{KL}}(q\|m).
    \label{eq:jsd}
\end{equation}
\major{With natural logarithms,
\(0\leq D_{\mathrm{JS}}(p,q)\leq\log 2\).
For an unlearned model, we report}
\begin{equation}
    \mathrm{JSD}_{\mathcal F}(R,U)
    =\frac{1}{|\mathcal F|}
    \sum_{i\in\mathcal F}
    D_{\mathrm{JS}}(p_i^R,p_i^U).
    \label{eq:forget-jsd}
\end{equation}
\major{Equation~\ref{eq:forget-jsd} averages divergences between
corresponding predictions, not between dataset-averaged probability
vectors. Target-only diagnostics instead compare
\(\bar p_i^R\) with \(\hat p_i\).
For KL, TV, and JSD, lower values indicate closer distributional
alignment; zero indicates identical distributions.}

\medskip
\noindent\textbf{Prediction agreement and change.}
We report top-1 agreement with retraining and
precision/recall/\(F_1\) for the predicted change mask.
\major{For target-only diagnostics, the predicted mask is
\(\hat\chi_i=\major{\ind}[a_i\neq\arg\max_c\hat p_{i,c}]\);
for end-to-end evaluation, \(\hat p_i\) is replaced by \(p_i^U\).
These masks are compared with the corresponding retrained
change mask. Change rate is the fraction of predictions that
differ from the original model.}
Accuracy gaps are absolute differences from the retrained
reference on the same split.

\medskip
\noindent\textbf{Probability-mass diagnostics.}
\major{For the mean-reference diagnostics in Section~\ref{sec:understanding-retraining},
positive gain and removed probability are}
\begin{equation}
    \major{v_{i,c}}
    =\max\{0,\bar p_{i,c}^R-p_{i,c}^O\},
    \qquad
    \ell_{i,c}
    =\max\{0,p_{i,c}^O-\bar p_{i,c}^R\}.
    \label{eq:gain-loss}
\end{equation}
\major{Because both probability vectors sum to one,
\(\sum_c v_{i,c}=\sum_c\ell_{i,c}\):
total gained mass equals total removed mass.
The probability removed from the original top-1 class is
\(\ell_{i,a_i}\).
Receiver-rank diagnostics group gained mass by class rank under
the original probabilities, with rank \(1\) assigned to \(a_i\).}

\clearpage
\section{Extended Related Work}
MU methods can be categorized according to the information available during unlearning. We organize related work into three regimes: methods that access retain data, methods that avoid retain data but rely on auxiliary or generated data, and methods that operate strictly on forget data. Our approach belongs to the latter category. We conclude by discussing the methods most closely related to ours in terms of mechanism, namely approaches based on perturbing the supervision on forget samples, since Section~\ref{sec:method} derives our unlearning procedure as a form of synthetic supervision.

\Circled[fill color=black, inner color=white]{A} \textbf{Retain-data-aware unlearning.}
Classical unlearning methods typically assume access to retain data during the unlearning phase.
DUCK~\citep{cotogni2023duck} moves embeddings of forget data toward incorrect class centroids while preserving feature geometry of retain data.
SalUn~\citep{salun2024} uses forget data to compute a gradient-based weight-saliency mask, then performs unlearning with randomized labels on forget samples while preserving retain performance with retain data.
SSD~\citep{foster2024fast} finds parameters disproportionately important for the forget set compared with the overall training data, then dampens those parameters in proportion to their relative forget importance.
MUNBa~\citep{wu2025munba} formulates unlearning as a two-player Nash bargaining problem between a forgetting objective and a preservation objective.
UNSIR~\citep{tarun2023fast} performs an impair-repair procedure, using error-maximizing noise to damage forget-class behavior and retain data to repair utility.
CoUn~\citep{khalil2026coun} uses retain-data contrastive learning and supervised preservation so forget representations move toward semantically similar retain clusters.
Sparsity-aware unlearning~\citep{jia2023model} is orthogonal to these data-access regimes: it shows that pruning can simplify subsequent approximate unlearning, e.g., by pruning first and then applying an unlearner.
A group of works interleave perturbed supervision on forget data with supervision on retain data~\citep{golatkar2020eternal,badteaching2023,wang2024rkld,unilogit2025,undial2025,lotus2025,fedquit2026}. We discuss their specific supervision-perturbation mechanisms in the final paragraph of this section, as they are the most closely related to our approach from a methodological perspective.

\Circled[fill color=black, inner color=white]{B} \textbf{Unlearning via auxiliary data.}
A second line avoids the original retain set but introduces auxiliary information to protect non-forgotten behavior.
Zero-shot unlearning~\citep{chundawat2023zero} removes class information using generated noise/proxy patterns and teacher-student filtering when original training samples are unavailable.
SCAR~\citep{bonato2024retain} uses metric learning on forget samples and distills the original model on out-of-distribution (OOD) images.
RUAGO~\citep{lee2026ruago} combines adversarial soft forget targets with an OOD generator aligned to the original model.
ZS-PAG~\citep{ijcai2025zspag} generates proxy adversarial samples to approximate inaccessible retain data and constrain the unlearning update.
DIET~\citep{kunananthaseelan2026diet} performs retain-free unlearning from a small data diet by pushing forget embeddings toward mismatched hyperbolic prototypes.
These approaches weaken the retain-data assumption, but still assume auxiliary data, generated samples, or task-specific proxy structure; our method does not.

\Circled[fill color=black, inner color=white]{C} \textbf{Retain-data-free unlearning.}
Closest to our setting are methods that use only the trained model and the forget samples.
JiT~\citep{foster2024information} suppresses local sensitivity around forget samples through input perturbations.
MU-MIs~\citep{cheng2026remaining} suppresses the contribution of each forget point by reducing the model's sensitivity for the sample's original class and redirecting it toward an irrelevant class.
TLN~\citep{ye2025towards} relabels correctly classified forget samples to the second-ranked class and self-distills with powered cross-entropy.
Boundary Unlearning~\citep{chen2023boundary} shifts the decision boundary of the forget class, either by reassigning forget samples toward neighboring classes or by dispersing their activations through an auxiliary shadow class.
Instance-wise unlearning for pretrained classifiers~\citep{cha2024learning} intentionally misclassifies forget samples using adversarial examples and weight-importance regularization.
RCI-Hessian unlearning~\citep{mehta2022deep} selects parameter blocks via perturbation-based conditional-dependence tests and applies a localized Hessian update.
pH-Strips \major{(MUpHT)}~\citep{qian2026cvpr} provides a training-free, retain-set-free diagnostic baseline by estimating the forget feature subspace and removing model sensitivity along it. \major{UNDIAL \citep{undial2025} self-distills on forget data from targets in which the logit of the label is lowered by a fixed amount for every sample.}
\citet{ahmed2025towards} study source-free unlearning in a setting where the feature extractor is fixed or linearized and only the classifier head is updated; they approximate the parameter correction induced by removing forget samples using Hessian information.
These methods share our information constraint more closely, but they generally suppress sensitivity, force misclassification, modify parameter subspaces, or approximate parameter updates. We instead construct soft forget targets intended to approximate retrained outputs.

\textbf{Synthetic supervision.}
Teacher-based unlearning methods are typically used within retain-aware unlearning procedures, where perturbed supervision on forget data is interleaved with preservation of knowledge on retain data (e.g., through objectives with separate loss terms for forget and retain samples).
Random labels~\citep{golatkar2020eternal,deepunlearn2025}, incompetent teachers~\citep{badteaching2023}, teacher-student divergence maximization~\citep{scrub2023}, logit suppression~\citep{fedquit2026}, uniform-logit targets~\citep{unilogit2025}, reverse-KL distillation~\citep{wang2024rkld}, and Gumbel-based output smoothing~\citep{lotus2025} all define alternative forget-side supervision signals.
\textbf{Importantly,} this class of methods does not explicitly aim to approximate the supervision that would be produced by a retrained model on forget data; rather, the forget-side targets are often intentionally more aggressive, over-penalizing the original prediction or confusing the model, knowing that this effect will be counterbalanced by retain-data supervision.
Our diagnostics show that this can be mismatched to retraining: only a subset of forget samples changes argmax, and the probability mass removed from the original top prediction is redistributed in a structured, rank-dependent way, as we show in \ref{sec:understanding-retraining}.

\textbf{Output-based memorization signals.}
Membership-inference and memorization studies show that trained models expose
sample-level information through prediction vectors, confidence, entropy, loss,
likelihood ratios, or prediction sensitivity
\citep{shokri2017membership,yeom2018privacy,song2019privacy,
song2021systematic,carlini2022membership,liu2022membership}. We use these
works only as motivation for an output-space diagnostic: our goal is not to
infer membership, but to test whether synthetic
output targets are sufficient to approximate retrained forget-sample behavior.
\clearpage

\section{Extended Empirical Observations}
\label{sec:appendix-diagnostics}

This section completes the results from Section~\ref{sec:understanding-retraining} with empirical observations from additional settings, which are excluded from main text for the sake of space. 

\begin{figure*}[t]
    \centering
    \includegraphics[width=\textwidth]{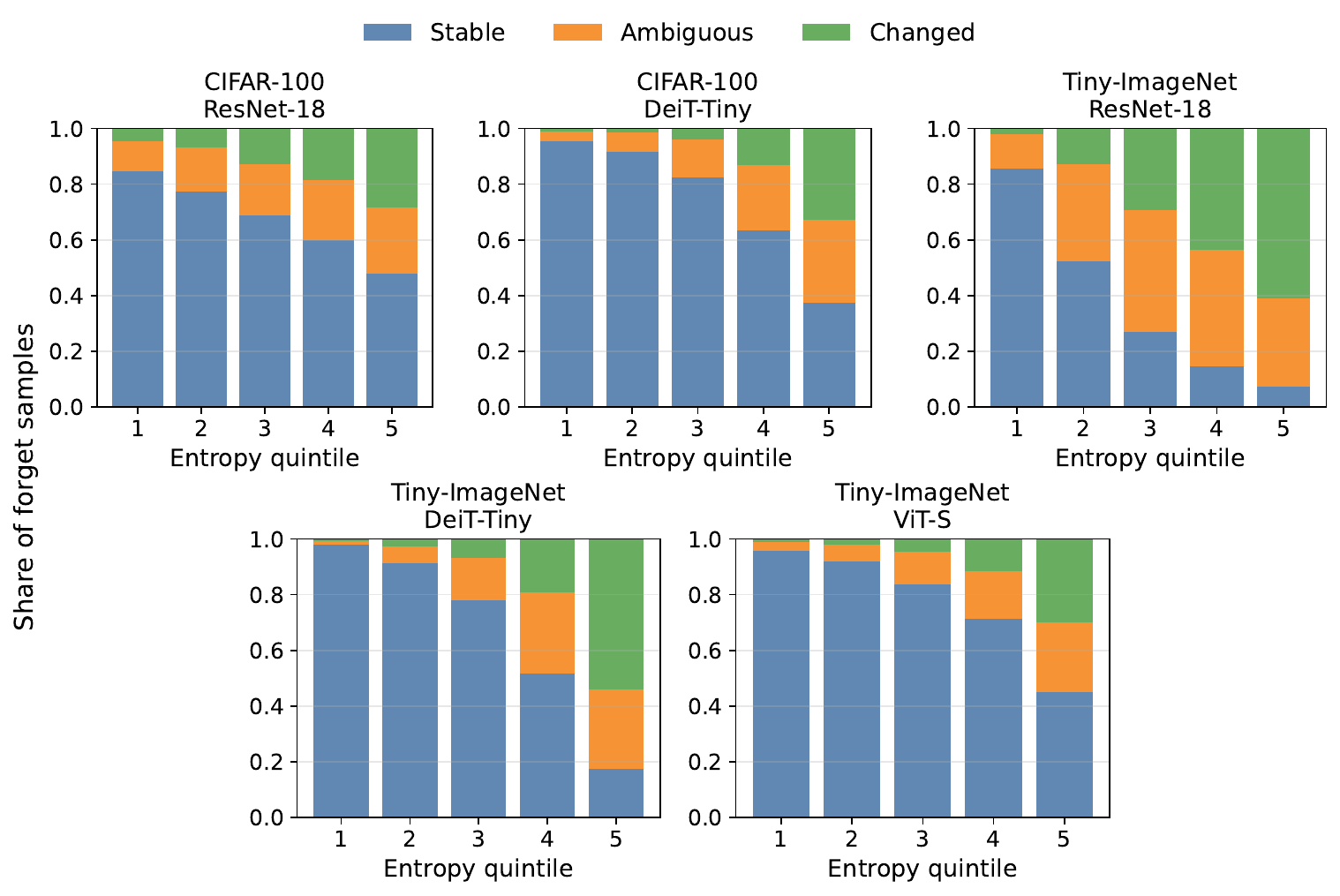}
    \caption{Retraining-change groups across original entropy quintiles for
    all balanced-10 settings.  Stable samples have \(\pi_i^R=0\), changed
    samples have \(\pi_i^R=1\), and ambiguous samples have
    \(0<\pi_i^R<1\).  Across architectures, higher entropy shifts mass away
    from stable samples and toward ambiguous or changed samples.}
    \label{fig:appendix-balanced10-change-probability}
\end{figure*}

\textbf{Which Samples Change Argmax?} Figure~\ref{fig:appendix-balanced10-change-probability} shows retraining-change groups across original entropy quintiles for every
setting.  Table~\ref{tab:appendix-balanced10-change-predictors} directly
compares entropy, low confidence, and low margin as mean-reference
argmax-change predictors; they provide comparable AUROC against retrain-induced argmax change. We select entropy as indicator for our method design in Section \ref{sec:method}.

\begin{table*}[t]
\centering
\caption{Original-output predictors of mean-reference argmax changes in balanced-10 settings.  AUROC is computed against the mask \(\major{\ind}[\arg\max_c p^O_{i,c}\neq\arg\max_c \bar p^R_{i,c}]\).  Entropy, low confidence, and low margin are consistently informative in high-fit regimes, supporting the entropy gate used by RSF.}
\label{tab:appendix-balanced10-change-predictors}
\small
\begin{tabular}{lcccc}
\toprule
Setting & Entropy & Low confidence & Low margin & Change rate \\
\midrule
CIFAR-100 / DeiT-Tiny & 0.829 & 0.831 & 0.831 & 0.160 \\
Tiny-ImageNet / ResNet-18 & 0.803 & 0.811 & 0.810 & 0.405 \\
Tiny-ImageNet / DeiT-Tiny & 0.871 & 0.869 & 0.865 & 0.224 \\
Tiny-ImageNet / ViT-S & 0.818 & 0.817 & 0.814 & 0.141 \\
\bottomrule
\end{tabular}
\end{table*}

\begin{table*}[t]
\centering
\caption{\major{Source of probability mass removed by mean retraining under
class-balanced 10\% deletion.
FA \(O/\bar R\) gives forget accuracy for the original and mean-retrained
predictions, and Change is their argmax-disagreement rate.
\(M_i^-=\sum_c\ell_{i,c}\) is the total mass removed from sample \(i\).
The pooled top-1 fraction divides the total mass removed from original
top-1 classes by the total mass removed across the forget set.
The mean top-1 fractions instead compute this ratio per sample and then
average it over all forget samples with nonzero removed mass (all), or
only those whose argmax changes (\(\chi_i^{\bar R}=1\); changed).
The latter is the quantity reported in
Table~\ref{tab:top1-source-compact}.}}
\label{tab:appendix-balanced10-top1-source}
\small
\setlength{\tabcolsep}{3pt}
\resizebox{\textwidth}{!}{%
\begin{tabular}{lccccccc}
\toprule
Setting & \(|\mathcal F|\) & FA \(O/\bar R\) & Change
& Mean \(M_i^-\) & Pooled top-1 fraction
& \major{Mean top-1 fraction (all)} & \major{Mean top-1 fraction (changed)} \\
\midrule
CIFAR-100 / DeiT-Tiny & 5000 & 1.000 / 0.840 & 0.160 & 0.186 & 0.997 & 0.760 & 0.997 \\
Tiny-ImageNet / ResNet-18 & 10000 & 0.764 / 0.539 & 0.405 & 0.401 & 0.673 & 0.635 & 0.633 \\
Tiny-ImageNet / DeiT-Tiny & 10000 & 0.992 / 0.773 & 0.224 & 0.253 & 0.963 & 0.765 & 0.961 \\
Tiny-ImageNet / ViT-S & 10000 & 1.000 / 0.859 & 0.141 & 0.170 & 0.997 & 0.766 & 0.998 \\
\bottomrule
\end{tabular}
}
\end{table*}

\begin{table*}[t]
\centering
\caption{Original-output predictors of mean-reference argmax change in balanced-10 settings.  Values are Spearman correlations with the mean-retrained top-1 mass removal \major{\(\ell_{i,a_i}\)}, reported over all forget samples and only over samples whose mean-retrained argmax differs from the original argmax.  The all-sample correlations mainly reflect whether a sample enters the transition region; the changed-only correlations are weak or unstable.}
\label{tab:appendix-balanced10-moved-mass}
\scriptsize
\setlength{\tabcolsep}{2.6pt}
\resizebox{\textwidth}{!}{%
\begin{tabular}{lcccccccc}
\toprule
Setting & Ent. all & Ent. chg. & Low conf. all & Low conf. chg. & Low margin all & Low margin chg. & Min-flip all & Min-flip chg. \\
\midrule
CIFAR-100 / ResNet-18 & 0.373 & 0.115 & 0.382 & 0.109 & 0.396 & 0.098 & -0.396 & -0.098 \\
CIFAR-100 / DeiT-Tiny & 0.515 & 0.068 & 0.519 & 0.062 & 0.525 & 0.055 & -0.525 & -0.055 \\
Tiny-ImageNet / ResNet-18 & 0.004 & -0.883 & -0.018 & -0.949 & -0.019 & -0.919 & 0.019 & 0.919 \\
Tiny-ImageNet / DeiT-Tiny & 0.635 & -0.414 & 0.631 & -0.449 & 0.624 & -0.466 & -0.624 & 0.466 \\
Tiny-ImageNet / ViT-S & 0.524 & 0.050 & 0.523 & 0.039 & 0.521 & 0.025 & -0.521 & -0.025 \\
\bottomrule
\end{tabular}
}
\end{table*}

\begin{table*}[h]
\centering
\caption{Receiver-side rank profile for mean-reference changed samples in balanced-10 settings.  Entries are fractions of positive gain assigned to original-probability rank bins; wide bins report aggregate bin mass.  The last columns report where the mean-retrained new top-1 class lies in the original ranking.}
\label{tab:appendix-balanced10-receiver-rank}
\small
\setlength{\tabcolsep}{3pt}
\resizebox{\textwidth}{!}{%
\begin{tabular}{lcccccccc}
\toprule
Setting & Rank 2 & Rank 3 & 4--5 & 6--10 & 11--20 & \(>20\) & New top-1 2--5 & New top-1 2--10 \\
\midrule
CIFAR-100 / ResNet-18 & 0.286 & 0.114 & 0.103 & 0.106 & 0.093 & 0.298 & 0.719 & 0.846 \\
CIFAR-100 / DeiT-Tiny & 0.452 & 0.134 & 0.113 & 0.090 & 0.077 & 0.134 & 0.732 & 0.822 \\
Tiny-ImageNet / ResNet-18 & 0.145 & 0.079 & 0.099 & 0.136 & 0.132 & 0.409 & 0.630 & 0.793 \\
Tiny-ImageNet / DeiT-Tiny & 0.356 & 0.126 & 0.114 & 0.122 & 0.085 & 0.196 & 0.683 & 0.812 \\
Tiny-ImageNet / ViT-S & 0.343 & 0.123 & 0.129 & 0.121 & 0.095 & 0.189 & 0.641 & 0.764 \\
\bottomrule
\end{tabular}
}
\end{table*}

\begin{table*}[h]
\centering
\caption{Stable-sample full-temperature diagnostic across balanced-10 settings. Stable samples are those whose original and mean-retrained argmax agree; their fraction is given under each setting. KL/TV are to \(\bar p^R\); Moved is \(D_{\mathrm{TV}}(p^O,\hat p)\).}
\label{tab:appendix-stable-temperature-sweep}
\footnotesize
\setlength{\tabcolsep}{3.5pt}
\begin{tabular}{@{}lcccccccccccc@{}}
\toprule
& \multicolumn{3}{c}{CIFAR-100 / DeiT-T} & \multicolumn{3}{c}{Tiny-ImageNet / DeiT-T} & \multicolumn{3}{c}{CIFAR-100 / ResNet-18} & \multicolumn{3}{c}{Tiny-ImageNet / ViT-S} \\
& \multicolumn{3}{c}{(stable 0.840)} & \multicolumn{3}{c}{(stable 0.776)} & \multicolumn{3}{c}{(stable 0.796)} & \multicolumn{3}{c}{(stable 0.859)} \\
\cmidrule(lr){2-4}\cmidrule(lr){5-7}\cmidrule(lr){8-10}\cmidrule(lr){11-13}
Target & KL & TV & Moved & KL & TV & Moved & KL & TV & Moved & KL & TV & Moved \\
\midrule
Identity & 0.381 & 0.057 & 0.000 & 0.367 & 0.083 & 0.000 & 0.851 & 0.168 & 0.000 & 0.417 & 0.055 & 0.000 \\
\(\tau=1.5\) & 0.218 & 0.067 & 0.023 & 0.207 & 0.101 & 0.064 & 0.352 & 0.160 & 0.062 & 0.228 & 0.057 & 0.012 \\
\(\tau=2.0\) & 0.257 & 0.158 & 0.143 & 0.363 & 0.262 & 0.273 & 0.319 & 0.242 & 0.259 & 0.207 & 0.106 & 0.085 \\
\(\tau=3.0\) & 0.841 & 0.547 & 0.560 & 1.232 & 0.693 & 0.718 & 0.868 & 0.562 & 0.664 & 0.693 & 0.465 & 0.477 \\
\bottomrule
\end{tabular}
\end{table*}

\textbf{Which Class Loses Mass?}
For each forget sample, define the total mass removed by mean retraining as:
\begin{equation}
    M_i^- = \sum_{c=1}^{C}\max\{0,\ p^O_{i,c}-\bar p^R_{i,c}\},
    \label{eq:appendix-total-removed-mass}
\end{equation}
and the per-sample top-1 source share as:
\begin{equation}
    \omega_i^{\mathrm{top1}}
=
\frac{\ell_{i,a_i}}{M_i^-},
\qquad M_i^- > 0.
    \label{eq:appendix-top1-source-share}
\end{equation}
where \(\ell_{i,a_i}=\max\{0,p^O_{i,a_i}-\bar p^R_{i,a_i}\}\) is the
mass removed from the original top-1 class \(a_i\) under mean retraining.
The changed-sample analysis conditions on \(\chi_i^{\bar R}=1\), meaning
that the original and mean-retrained argmax differ. It asks whether the
original top-1 class supplies most of the removed mass when the prediction
changes.
Table~\ref{tab:appendix-balanced10-top1-source} is the expanded version of
the donor diagnostic cited in the main text. The top-1 donor assumption is
near-exact for high-forget-accuracy settings.

\textbf{How Much Mass Should Move?} 
Section~\ref{sec:premise-moved-mass} separates two questions: whether a
forget sample should move at all, and how much top-1 mass should be removed
after conditioning on movement.  The correlations in
Table~\ref{tab:appendix-balanced10-moved-mass} show that original uncertainty (measured as entropy, low confidence, or low margin) is unreliable as a direct conditional mass regressor. 

\begin{figure*}[t!]
    \centering
    \includegraphics[width=\textwidth]{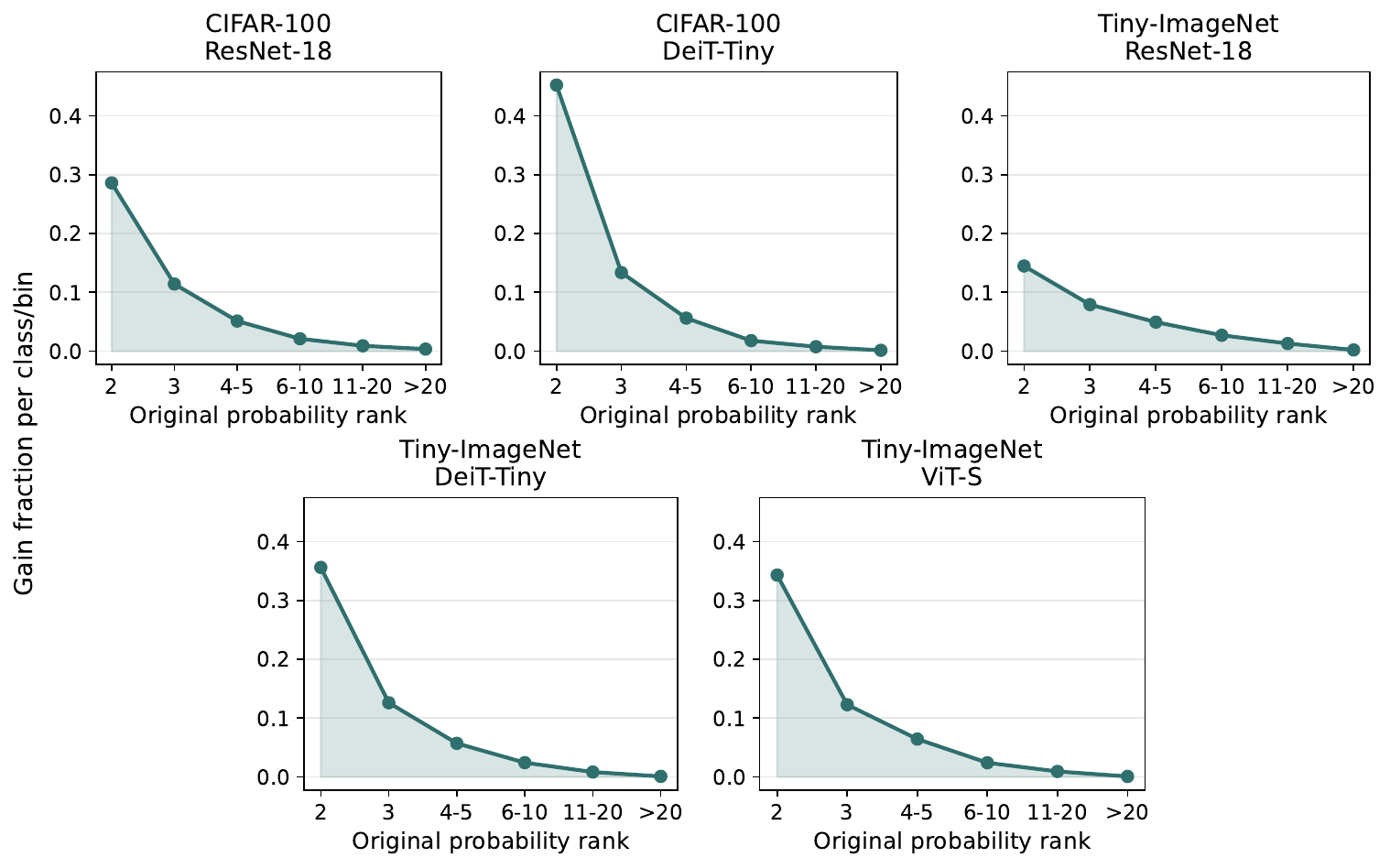}
    \caption{\major{Fraction of positive retraining gain by original probability rank for changed samples (whose original and mean-retrained argmax differ) on various settings. Wide bins are per-class averages. Gain concentrates on high-ranked alternatives.}}
    \label{fig:appendix-balanced10-receiver-rank}
\end{figure*}

\textbf{Where Should Mass Go?} Figure~\ref{fig:appendix-balanced10-receiver-rank} reports positive gain as a function of original probability rank across all settings we considered. 
Table~\ref{tab:appendix-balanced10-receiver-rank} gives the corresponding
numeric shares. The pattern shows that gained mass concentrates on high-ranked alternatives, but ranks beyond the runner-up receive nontrivial
mass.  This is the empirical reason for the rank-spread receiver in
Section~\ref{sec:method}.

\begin{table*}[t!]
\centering
\caption{Argmax-stable calibration diagnostic in balanced-10 settings. Stable samples are those for which the original and mean-retrained argmax agree; their fraction and FA are given under each setting. Identity keeps \(p_i^O\); full temperature smooths all classes; top-1-tail calibration smooths only the original top-1/tail split, both with a mild $\tau=1.5$. All three targets preserve the argmax (agreement 1.000). Nonzero identity KL/TV shows that stable samples still undergo distributional calibration under retraining.}
\label{tab:appendix-balanced10-stable-calibration}
\footnotesize
\setlength{\tabcolsep}{4pt}
\begin{tabular}{@{}lccccccccc@{}}
\toprule
& \multicolumn{3}{c}{CIFAR-100 / DeiT-T} & \multicolumn{3}{c}{Tiny-ImageNet / DeiT-T} & \multicolumn{3}{c}{Tiny-ImageNet / ViT-S} \\
& \multicolumn{3}{c}{(stable 0.840, FA 1.000)} & \multicolumn{3}{c}{(stable 0.776, FA 0.995)} & \multicolumn{3}{c}{(stable 0.859, FA 1.000)} \\
\cmidrule(lr){2-4}\cmidrule(lr){5-7}\cmidrule(lr){8-10}
Target & KL & TV & Moved & KL & TV & Moved & KL & TV & Moved \\
\midrule
Identity & 0.381 & 0.057 & 0.000 & 0.367 & 0.083 & 0.000 & 0.417 & 0.055 & 0.000 \\
Full temperature & 0.218 & 0.067 & 0.023 & 0.207 & 0.101 & 0.064 & 0.228 & 0.057 & 0.012 \\
Top-1-tail & 0.254 & 0.058 & 0.007 & 0.247 & 0.082 & 0.018 & 0.278 & 0.055 & 0.004 \\
\bottomrule
\end{tabular}
\end{table*}

\textbf{Argmax-Stable Samples Still Need Calibration.}
Table~\ref{tab:appendix-stable-temperature-sweep} extends the main-text
stable-sample diagnostic to additional balanced-10 settings.  We restrict to
samples whose original and mean-retrained argmax agree, then compare identity
targets with full temperature smoothing of \(p_i^O\).  Across settings,
identity already preserves the argmax but remains separated from
\(\bar p_i^R\) in KL, confirming that retraining changes more than the
predicted class.  Mild smoothing usually reduces this gap, whereas larger
temperatures move substantially farther from the original output and can
worsen KL.  This supports using a mild, argmax-preserving stable branch rather
than leaving stable samples exactly unchanged.
Table~\ref{tab:appendix-balanced10-stable-calibration} shows that identity is
not an adequate model even on mean-stable samples: KL and TV to
\(\bar p_i^R\) remain nonzero in every setting.  Full smoothing often gives
the lowest KL, but moves more probability mass.  The top-1-tail rule keeps TV
close to identity while reducing KL, motivating the tradeoff used by the stable
branch in Section~\ref{sec:method}.
\textbf{}

\section{Rank-Spread Flip Algorithm}
\label{sec:appendix-rsf-algorithm}

Algorithm~\ref{alg:rsf-targets} summarizes the deployable RSF target
construction used in Section~\ref{sec:method}.  The algorithm
uses only original probabilities on the forget set and the hyperparameters
\(\rho\) and \(\tau_S\).  It does not use
retrained outputs, retain data, or oracle change masks.

\begin{algorithm}[h]
\caption{Rank-Spread Flip target construction}
\label{alg:rsf-targets}
\begin{algorithmic}[1]
\REQUIRE Original probabilities \(\{p_i^O\}_{i\in\mathcal F}\),
change budget \(\rho\), calibration temperature \(\tau_S\),
tie-breaking mass \(\varepsilon_{\mathrm{num}}\)
\STATE Compute \(H_i=-\sum_c p^O_{i,c}\log p^O_{i,c}\)
\STATE Set \(g_i=1\) for the top \(\rho|\mathcal F|\) samples
by \(H_i\), and \(g_i=0\) otherwise
\FOR{each forget sample \(i\)}
    \STATE \(a_i\leftarrow\arg\max_c p^O_{i,c}\),
    \(T_i\leftarrow 1-p^O_{i,a_i}\)
    \IF{\(T_i=0\)}
        \STATE \(p_i^{\mathrm{stable}}\leftarrow p_i^O\)
    \ELSE
       \STATE \(p^{\mathrm{stable}}_{i,a_i} \leftarrow
        \frac{(p^O_{i,a_i})^{1/\tau_S}}
             {(p^O_{i,a_i})^{1/\tau_S}+T_i^{1/\tau_S}}\)
        \STATE \(p^{\mathrm{stable}}_{i,c} \leftarrow
        (1-p^{\mathrm{stable}}_{i,a_i})\frac{p^O_{i,c}}{T_i}\)
        for \(c\neq a_i\)
    \ENDIF
    \IF{\(g_i=0\)}
        \STATE \(\hat p_i\leftarrow p_i^{\mathrm{stable}}\)
    \ELSE
        \STATE \(\displaystyle
        r_{i,c}\leftarrow
        \frac{p^{\mathrm{stable}}_{i,c}\major{\ind}[c\neq a_i]}
        {1-p^{\mathrm{stable}}_{i,a_i}}\)
        \STATE \(\displaystyle
        c_i^{(2)}\leftarrow
        \arg\max_{c\neq a_i}p^{\mathrm{stable}}_{i,c}\)
        \STATE \(\displaystyle
        m_i\leftarrow\min\left\{
        p^{\mathrm{stable}}_{i,a_i},
        \frac{p^{\mathrm{stable}}_{i,a_i}
              -p^{\mathrm{stable}}_{i,c_i^{(2)}}}
             {1+r_{i,c_i^{(2)}}}
        +\varepsilon_{\mathrm{num}}
        \right\}\)
        \STATE \(p_i^{\mathrm{change}}\leftarrow
        p_i^{\mathrm{stable}}-m_i e_{a_i}+m_i r_i\),
        where \(e_{a_i}\) is one-hot on class \(a_i\)
        \STATE \(\hat p_i\leftarrow p_i^{\mathrm{change}}\)
    \ENDIF
\ENDFOR
\RETURN \(\{\hat p_i\}_{i\in\mathcal F}\)
\end{algorithmic}
\end{algorithm}

\section{\major{The changing branch in logit space}}
\label{sec:appendix-rsf-logit}
We show that the changing branch of Section~\ref{sec:method} only lowers the logit of the original top-1 class. For a gated sample \(i\), let \(z_i \in \mathbb{R}^C\) be logits of the calibrated distribution, i.e.\ any vector with \(\mathrm{softmax}(z_i) = p_i^{\mathrm{stable}}\), for instance \(z_{i,c} = \log p^{\mathrm{stable}}_{i,c}\). Substituting the receiver of Eq.~\ref{eq:rank-spread-receiver} into Eq.~\ref{eq:method-flip-target} gives
\begin{equation}
    p^{\mathrm{change}}_{i,a_i} = p^{\mathrm{stable}}_{i,a_i} - m_i,
    \qquad
    p^{\mathrm{change}}_{i,c} = \kappa_i\, p^{\mathrm{stable}}_{i,c}
    \quad\text{for } c \neq a_i,
    \qquad
    \kappa_i = \frac{1 - p^{\mathrm{stable}}_{i,a_i} + m_i}{1 - p^{\mathrm{stable}}_{i,a_i}} .
    \label{eq:change-branch-scaling}
\end{equation}
All non-top-1 probabilities are multiplied by the same factor \(\kappa_i\), so their logits change by the common constant \(\log \kappa_i\), to which the softmax is invariant. Hence, whenever \(m_i < p^{\mathrm{stable}}_{i,a_i}\),
\begin{equation}
    p_i^{\mathrm{change}} = \mathrm{softmax}\!\left(z_i - \delta_i\, e_{a_i}\right),
    \qquad
    \delta_i = \log
    \frac{p^{\mathrm{stable}}_{i,a_i}\,\bigl(1 - p^{\mathrm{stable}}_{i,a_i} + m_i\bigr)}
         {\bigl(p^{\mathrm{stable}}_{i,a_i} - m_i\bigr)\,\bigl(1 - p^{\mathrm{stable}}_{i,a_i}\bigr)} ,
    \label{eq:change-branch-logit}
\end{equation}
where \(\delta_i > 0\) is the reduction applied to the top-1 logit and \(e_{a_i}\) is the one-hot vector of class \(a_i\); all other logits are unchanged. For \(\varepsilon_{\mathrm{num}} = 0\), the moved mass of Eq.~\ref{eq:rank-spread-flip} gives \(p^{\mathrm{change}}_{i,a_i} = p^{\mathrm{change}}_{i,c_i^{(2)}}\), that is,
    $\delta_i = z_{i,a_i} - z_{i,c_i^{(2)}},$
the margin between the calibrated top-1 and runner-up logits: the top-1 logit is lowered exactly to the runner-up logit. With \(\varepsilon_{\mathrm{num}} > 0\), \(\delta_i\) is slightly larger, so the runner-up overtakes the original top-1 class.

\section{Rank-Spread vs Runner-Up Flip Ablation}
\label{sec:appendix-target-ladder}

We ablate the changing-branch target construction before training any
unlearned model. This target-only diagnostic compares each synthetic target
\(\hat p_i\) directly with the mean retrained output \(\bar p_i^R\), isolating
target geometry from KD optimization. To separate receiver design from gate
quality, all flip and oracle rows use the mean-reference change mask
\[
    \chi_i^{\bar R}
    =
    \major{\ind}\!\left[
    a_i \neq \arg\max_c \bar p^R_{i,c}
    \right],
\]
which is available only for analysis. Thus, in this diagnostic, the samples
treated as changing are fixed, and the question is how well different target
geometries match the full retrained output distribution.

The first ablation is \emph{Runner-Up Flip} (RUF), a one-class minimal flip.
Using the notation of Section~\ref{sec:method}, RUF sends all moved mass to
the calibrated runner-up \(c_i^{(2)}\), i.e.,
\[
    r_i^{\mathrm{RUF}}=e_{c_i^{(2)}},
\]
where \(e_{c_i^{(2)}}\) is the one-hot vector for that class.
It moves only enough mass for that class to overtake the original top-1:
\begin{equation}
    m_i^{\mathrm{RUF}}
    =
    \min\left\{
        p^{\mathrm{stable}}_{i,a_i},
        \frac{p^{\mathrm{stable}}_{i,a_i}
              -p^{\mathrm{stable}}_{i,c_i^{(2)}}}{2}
        + \varepsilon_{\mathrm{num}}
    \right\}.
    \label{eq:runner-up-flip}
\end{equation}
RUF tests whether merely crossing the nearest decision boundary is sufficient.
RSF uses the same change mask and the same minimal-intervention principle, but
spreads moved mass over the calibrated high-ranked tail; it therefore tests
whether matching retraining requires distributional redistribution beyond the
runner-up.

\begin{wraptable}{r}{0.54\textwidth}
\vspace{-0.8em}
\centering
\caption{Target-only diagnostic on all forget samples against the mean retrained reference \(\bar p_i^R\) for DeiT-Tiny.  Stable samples use the top-1-tail calibrated branch; flip rows use the oracle changed set only to isolate receiver quality. Lower KL/TV and higher top-1 agreement with retraining indicate closer approximation.}
\label{tab:mean-retrained-flip-summary}
\scriptsize
\setlength{\tabcolsep}{3pt}
\begin{tabular}{lcccccc}
\toprule
& \multicolumn{3}{c}{CIFAR-100} & \multicolumn{3}{c}{Tiny-ImageNet} \\
\cmidrule(lr){2-4}\cmidrule(lr){5-7}
Target & KL & TV & Top-1 agr. & KL & TV & Top-1 agr. \\
\midrule
Calibrated & 0.976 & 0.184 & 0.840 & 0.957 & 0.245 & 0.776 \\
RUF & 0.733 & \textbf{0.145} & 0.917 & 0.805 & 0.206 & 0.871 \\
RSF & \textbf{0.479} & 0.152 & 0.917 & \textbf{0.549} & \textbf{0.198} & 0.871 \\
\midrule
Oracles\\
\midrule
Destination & 0.409 & 0.112 & 1.000 & 0.469 & 0.163 & 0.997 \\
Destination + Drop & 0.364 & 0.080 & 1.000 & 0.411 & 0.127 & 0.999 \\
\bottomrule
\end{tabular}
\vspace{-0.8em}
\end{wraptable}

Table~\ref{tab:mean-retrained-flip-summary} reports the resulting
target-only ladder. Calibration alone improves KL but cannot change the
argmax. RUF improves top-1 agreement but is too concentrated because all
moved mass is assigned to \(c_i^{(2)}\). RSF improves distributional matching
by spreading mass over plausible high-ranked alternatives, not merely by
changing the top-1 class. The oracle rows separate the remaining sources of
error. The \textit{Destination} oracle is additionally given the
mean-reference winning class, instead of using the calibrated runner-up;
the \textit{Destination + Drop} oracle is also given \(\ell_{i,a_i}\),
the exact amount of probability mass removed from the original top-1
class by the mean reference. Even this strongest oracle is not perfect,
because it still does not know how retraining distributes probability
among the other non-destination classes. At deployment time, RSF replaces
\(\chi_i^{\bar R}\) with the entropy gate \(g_i(\rho)\).

\section{Experimental Setup}
\label{sec:appendix-experimental-results}

\subsection{Tuning of Original, Retrained and Baselines}
\label{sec:tuning-orig-models}

\paragraph{Data splits.}   
The data split follows the protocol of
\citet{deepunlearn2025} and are reported in Table~\ref{tab:deepunlearn-partitions}. In particular, \(15\%\) of
training examples are first reserved as a validation set \(\mathcal{D}_{\mathrm{v}}\).
The remaining \(85\%\) are used for training of models. The forget set \(\mathcal{F}\) is sampled uniformly as
either \(10\%\) or \(20\%\) among such training data, and the retain set
\(\mathcal{D}_{\mathrm{r}}\) is the rest of the training corpus. The official test split is held out. The validation set
\(\mathcal{D}_{\mathrm{v}}\) is used to compute the U-MIA as in \citep{deepunlearn2025}.

\begin{table}[h!]
\caption{Data partitions. \emph{Train} and \emph{Test}: official splits (for Tiny-ImageNet, the official validation images serve as test set). Following \citet{deepunlearn2025}, $15\%$ of the training split is reserved as validation $\mathcal{D}_{\mathrm{v}}$ before sampling $\mathcal{F}$ (10\% or 20\%) from the rest; the retain set $\mathcal{D}_{\mathrm{r}}$ is the complement. $\mathcal{D}_{\mathrm{v}}$ is used for hyperparameter selection and U-MIA, never for unlearning updates.}
\label{tab:deepunlearn-partitions}
\centering
\footnotesize
\setlength{\tabcolsep}{4pt}
\begin{tabular}{@{}lrrrrr@{}}
\toprule
Dataset & Train & Test & $|\mathcal{D}_{\mathrm{v}}|$ & $|\mathcal{F}|$ (10\% / 20\%) & $|\mathcal{D}_{\mathrm{r}}|$ (10\% / 20\%) \\
\midrule
CIFAR-100 & 50{,}000 & 10{,}000 & 7{,}500 & 4{,}250 / 8{,}500 & 38{,}250 / 34{,}000 \\
Tiny-ImageNet & 100{,}000 & 10{,}000 & 15{,}000 & 8{,}500 / 17{,}000 & 76{,}500 / 68{,}000 \\
Food-101 & 75{,}750 & 25{,}250 & 11{,}362 & 6{,}439 / 12{,}878 & 57{,}949 / 51{,}510 \\
Oxford-IIIT Pets & 3{,}680 & 3{,}669 & 552 & 313 / 626 & 2{,}815 / 2{,}502 \\
Stanford Cars & 8{,}144 & 8{,}041 & 1{,}222 & 692 / 1{,}384 & 6{,}230 / 5{,}538 \\
\bottomrule
\end{tabular}
\end{table}

\paragraph{Hyperparameter tuning and selection.}
Table \ref{tab:reference-training-configs} reports the default
configuration to train original and retrained models for every setting used in Section \ref{sec:experimental-results}.
\major{For all unlearning methods, including RSF, we follow \citep{deepunlearn2025}. For each method, a configuration is scored by how closely the unlearned model matches the retrained model: the absolute gaps in retain accuracy (on $D_r$), forget accuracy (on $\mathcal{F}$) and validation accuracy (on $D_v$), each weighted by $1/3$, plus the discrepancy of a membership-inference attack that separates forget from validation losses, which is zero when the attack is at chance. The configuration with the lowest score is selected. The test split is never used for selection, only for the reported results. 
This selection uses the retrained model for every method, including RSF; Appendix~\ref{app:rho} shows how $\rho$ can be chosen without it. For every method, we search the hyperparameter configurations outlined in Table~\ref{tab:hparam-grids}. The configuration we report is selected from these candidates as described above, and the selected values for each setting are listed in Tables~\ref{tab:eval1-hp-cifar100_deit}--~\ref{tab:eval1-hp-stanford_cars_vits}.}

\begin{table*}[h!]
\caption{Default training hyperparameters for reference models.  The same
configuration is used to train \(O\) on the full training pool and \(R\) on
the retain set after removing \(\mathcal{F}\).  All runs use cosine learning rate decay. }
\label{tab:reference-training-configs}
\centering
\small
\setlength{\tabcolsep}{4pt}
\resizebox{\textwidth}{!}{%
\begin{tabular}{llccccccccc}
\toprule
Dataset & Model & Init. & Image & Norm. & Epochs & Batch & Optim. & LR & WD & Warmup \\
\midrule
CIFAR-100 & ResNet-18 & scratch & \(32{\times}32\) & CIFAR-100 & 200 & 256 & SGD & \(1.0{\times}10^{-1}\) & \(5.0{\times}10^{-4}\) & 5 \\
CIFAR-100 & DeiT-Tiny & ImageNet & \(224{\times}224\) & ImageNet & 50 & 128 & AdamW & \(5.0{\times}10^{-5}\) & \(5.0{\times}10^{-2}\) & 5 \\
Tiny-ImageNet & ResNet-18 & scratch & \(64{\times}64\) & ImageNet & 100 & 256 & SGD & \(1.0{\times}10^{-1}\) & \(5.0{\times}10^{-4}\) & 5 \\
Tiny-ImageNet & DeiT-Tiny & ImageNet & \(224{\times}224\) & ImageNet & 30 & 128 & AdamW & \(5.0{\times}10^{-5}\) & \(5.0{\times}10^{-2}\) & 5 \\
Tiny-ImageNet & ViT-S & ImageNet & \(224{\times}224\) & ImageNet & 20 & 128 & AdamW & \(1.0{\times}10^{-4}\) & \(5.0{\times}10^{-2}\) & 2 \\
Food-101 & ViT-S & ImageNet & \(224{\times}224\) & ImageNet & 20 & 128 & AdamW & \(1.0{\times}10^{-4}\) & \(5.0{\times}10^{-2}\) & 2 \\
Oxford-IIIT Pets & ViT-S & ImageNet & \(224{\times}224\) & ImageNet & 20 & 128 & AdamW & \(1.0{\times}10^{-4}\) & \(5.0{\times}10^{-2}\) & 2 \\
Stanford Cars & ViT-S & ImageNet & \(224{\times}224\) & ImageNet & 20 & 128 & AdamW & \(1.0{\times}10^{-4}\) & \(5.0{\times}10^{-2}\) & 2 \\
\bottomrule
\end{tabular}%
}
\end{table*}

\section{Extended Experimental Results}
\begin{table*}[h]
\centering
\scriptsize
\setlength{\tabcolsep}{3pt}
\renewcommand{\arraystretch}{1.15}
\caption{Hyperparameter grids: values tried in at least one setting; the grid of each setting is a subset, given in the released code. Unless stated otherwise, methods use AdamW, batch size 128 and no weight decay.}
\label{tab:hparam-grids}
\begin{tabular}{@{}l>{\raggedright\arraybackslash}p{0.8\textwidth}@{}}
\toprule
Method & Searched \\
\midrule
RSF & epochs $\{3,5,10\}$; LR $\{10^{-5}, 3\text{e-}5, 10^{-4}\}$; $\rho$: 4--8 values per setting in $[0.05, 0.8]$; $\tau_S = 1.5$ fixed \\
Retrain-KD & epochs $\{1,3,5,10,20\}$; LR $\{10^{-6}, 3\text{e-}6, 10^{-5}, 3\text{e-}5, 10^{-4}\}$; weight decay $\{0, 0.05\}$ \\
NegGrad & epochs $\{1,3,5,10\}$; LR in $[10^{-6}, 3\text{e-}4]$; gradient clipping 1 \\
RL & epochs $\{1,3,5,10\}$; LR in $[10^{-5}, 3\text{e-}4]$ \\
JiT & epochs $\{1,3,5\}$; LR in $[10^{-6}, 2.4\text{e-}2]$; AdamW or SGD (momentum 0 or 0.9); noise $\sigma \in [0.05, 0.15]$; perturbations $\{1, 3, 10, 25\}$ \\
TLN & epochs $\{1,3,5,10\}$; LR $\{10^{-5}, 3\text{e-}5, 10^{-4}\}$; $\delta \in [0, 1]$; $\lambda \in \{0.5, 1, 3\}$; Adam or AdamW, weight decay 0 or $10^{-5}$ \\
pH-Strips (MUpHT) & rank $k \in \{8, 16, \dots, 168\}$; $\alpha \in \{0.1, \dots, 1.0\}$; training-free \\
MU-MIs & LR in $[3\text{e-}6, 10^{-4}]$; loss weight $\{0.27, 0.5, 1, 2\}$; official setting otherwise (Adam, batch 32, weight decay $5\text{e-}4$, native stopping, $\le$10 epochs) \\
UNDIAL & epochs $\{3,5,10\}$; LR $\{10^{-5}, 3\text{e-}5, 10^{-4}\}$; $\gamma \in [2, 14]$; target class true or original top-1 \\
\midrule
QUIT$^\dagger$ & epochs $\{3,5,10\}$; LR $\{10^{-5}, 3\text{e-}5, 10^{-4}\}$; logits-min variant, temperature 1 \\
UniLogit$^\dagger$ & epochs $\{3,5,10\}$; LR $\{10^{-5}, 3\text{e-}5, 10^{-4}\}$; target class true or original top-1; reverse KL, temperature 1 \\
SalUn$^\dagger$ & epochs $\{1,3,5,10\}$; LR in $[10^{-5}, 3\text{e-}4]$; mask fraction in $[0.05, 0.7]$ \\
\bottomrule
\end{tabular}
\end{table*}

\subsection{Results on all Settings}
\label{sec:appendix-rsf-sensitivity}

Table~\ref{tab:eval1-compact-random20-settings} reports the main settings of Table~\ref{tab:eval1-compact-main-settings} (Tiny-ImageNet / DeiT-T, Food-101 / ViT-S and Oxford-IIIT Pets / ViT-S) under 20\% random deletion. Tables~\ref{tab:eval1-compact-appendix-settings-random10} and~\ref{tab:eval1-compact-appendix-settings-random20} report the remaining settings, CIFAR-100 / DeiT-T and Stanford Cars / ViT-S, under 10\% and 20\% deletion. 
\FloatBarrier
\begin{table*}[t]
\centering
\scriptsize
\setlength{\tabcolsep}{1.6pt}
\resizebox{\textwidth}{!}{%
\begin{tabular}{lccccccccc}
\toprule
\midrule
\multicolumn{10}{c}{\textbf{Tiny-ImageNet / DeiT-Tiny}} \\
\midrule
Method & FA & RA & TA & U-MIA & Avg. Gap & KL & TV & \major{JSD} & RTE \\
\midrule
Original & 99.22\,{\scriptsize\textcolor{blue}{(24.94)}} & 99.14\,{\scriptsize\textcolor{blue}{(0.01)}} & 74.44\,{\scriptsize\textcolor{blue}{(0.95)}} & 64.13\,{\scriptsize\textcolor{blue}{(14.29)}} & 10.05 & -- & -- & -- & -- \\
Retrained & 74.27$_{\pm0.11}$\,{\scriptsize\textcolor{blue}{(0.00)}} & 99.15$_{\pm0.03}$\,{\scriptsize\textcolor{blue}{(0.00)}} & 73.49$_{\pm0.07}$\,{\scriptsize\textcolor{blue}{(0.00)}} & 49.84$_{\pm0.15}$\,{\scriptsize\textcolor{blue}{(0.00)}} & 0.00 & 0.00 & 0.00 & \major{0.00} & 1.00 \\
\midrule
Retrain-KD & 74.61$_{\pm0.17}$\,{\scriptsize\textcolor{blue}{(0.33)}} & 83.62$_{\pm0.50}$\,{\scriptsize\textcolor{blue}{(15.53)}} & 70.00$_{\pm0.53}$\,{\scriptsize\textcolor{blue}{(3.49)}} & 52.41$_{\pm0.04}$\,{\scriptsize\textcolor{blue}{(2.57)}} & 5.51 & 0.21 & 0.13 & \major{0.05} & 6.22 \\
\midrule
QUIT\textsuperscript{$\dagger$} & 70.57$_{\pm0.33}$\,{\scriptsize\textcolor{blue}{(3.70)}} & 73.73$_{\pm0.76}$\,{\scriptsize\textcolor{blue}{(25.42)}} & 56.91$_{\pm0.37}$\,{\scriptsize\textcolor{blue}{(16.58)}} & 56.13$_{\pm0.06}$\,{\scriptsize\textcolor{blue}{(6.29)}} & 13.00 & 1.90 & 0.77 & \major{0.41} & 7.92 \\
UniLogit\textsuperscript{$\dagger$} & 0.24$_{\pm0.12}$\,{\scriptsize\textcolor{blue}{(74.03)}} & 0.33$_{\pm0.15}$\,{\scriptsize\textcolor{blue}{(98.82)}} & 0.31$_{\pm0.12}$\,{\scriptsize\textcolor{blue}{(73.18)}} & 49.93$_{\pm0.61}$\,{\scriptsize\textcolor{blue}{(0.09)}} & 61.53 & 5.32 & 0.96 & \major{0.63} & 7.90 \\
SalUn\textsuperscript{$\dagger$} & 4.40$_{\pm0.95}$\,{\scriptsize\textcolor{blue}{(69.87)}} & 4.49$_{\pm1.01}$\,{\scriptsize\textcolor{blue}{(94.66)}} & 4.09$_{\pm0.92}$\,{\scriptsize\textcolor{blue}{(69.40)}} & 50.95$_{\pm0.32}$\,{\scriptsize\textcolor{blue}{(1.11)}} & 58.76 & 4.64 & 0.95 & \major{0.62} & 9.30 \\

\midrule
NegGrad & 0.51$_{\pm0.04}$\,{\scriptsize\textcolor{blue}{(73.77)}} & 0.49$_{\pm0.01}$\,{\scriptsize\textcolor{blue}{(98.66)}} & 0.50$_{\pm0.01}$\,{\scriptsize\textcolor{blue}{(72.99)}} & 50.30$_{\pm0.31}$\,{\scriptsize\textcolor{blue}{(0.47)}} & 61.47 & 21.21 & 0.99 & \major{0.69} & 7.93 \\
RL & 2.92$_{\pm0.66}$\,{\scriptsize\textcolor{blue}{(71.36)}} & 3.05$_{\pm0.75}$\,{\scriptsize\textcolor{blue}{(96.10)}} & 2.93$_{\pm0.65}$\,{\scriptsize\textcolor{blue}{(70.57)}} & 50.82$_{\pm0.20}$\,{\scriptsize\textcolor{blue}{(0.99)}} & 59.75 & 4.68 & 0.95 & \major{0.62} & 10.76 \\
TLN & 73.16$_{\pm2.14}$\,{\scriptsize\textcolor{blue}{(1.11)}} & 73.34$_{\pm2.08}$\,{\scriptsize\textcolor{blue}{(25.81)}} & 60.56$_{\pm1.05}$\,{\scriptsize\textcolor{blue}{(12.93)}} & 54.57$_{\pm0.54}$\,{\scriptsize\textcolor{blue}{(4.74)}} & 11.32 & 1.53 & 0.69 & \major{0.34} & 10.23 \\
JiT & 74.13$_{\pm0.89}$\,{\scriptsize\textcolor{blue}{(0.14)}} & 73.63$_{\pm0.90}$\,{\scriptsize\textcolor{blue}{(25.53)}} & 60.45$_{\pm0.54}$\,{\scriptsize\textcolor{blue}{(13.04)}} & 56.90$_{\pm0.13}$\,{\scriptsize\textcolor{blue}{(7.06)}} & 11.54 & 1.46 & 0.35 & \major{0.19} & 5.86 \\
UNDIAL & 76.17$_{\pm1.05}$\,{\scriptsize\textcolor{blue}{(1.90)}} & 77.32$_{\pm1.00}$\,{\scriptsize\textcolor{blue}{(21.83)}} & 60.17$_{\pm1.59}$\,{\scriptsize\textcolor{blue}{(13.32)}} & 56.07$_{\pm0.21}$\,{\scriptsize\textcolor{blue}{(6.23)}} & 10.78 & 1.73 & 0.73 & \major{0.38} & 7.91 \\
\major{MUpHT} & \major{75.86$_{\pm0.11}$\,{\scriptsize\textcolor{blue}{(1.63)}}} & \major{76.58$_{\pm0.03}$\,{\scriptsize\textcolor{blue}{(22.58)}}} & \major{56.30$_{\pm0.11}$\,{\scriptsize\textcolor{blue}{(17.23)}}} & \major{56.92$_{\pm0.14}$\,{\scriptsize\textcolor{blue}{(7.02)}}} & \major{12.12} & \major{4.16} & \major{0.95} & \major{0.61} & \major{11.66} \\
\major{MU-MIs} & \major{54.10$_{\pm37.60}$\,{\scriptsize\textcolor{blue}{(20.17)}}} & \major{51.50$_{\pm40.64}$\,{\scriptsize\textcolor{blue}{(47.65)}}} & \major{42.24$_{\pm32.79}$\,{\scriptsize\textcolor{blue}{(31.25)}}} & \major{55.26$_{\pm4.64}$\,{\scriptsize\textcolor{blue}{(5.42)}}} & \major{26.12} & \major{2.85} & \major{0.55} & \major{0.33} & \major{2.01} \\
\midrule
\rowcolor{gray!12} RSF & 72.70$_{\pm0.69}$\,{\scriptsize\textcolor{blue}{(1.57)}} & 86.40$_{\pm0.32}$\,{\scriptsize\textcolor{blue}{(12.76)}} & 68.08$_{\pm0.35}$\,{\scriptsize\textcolor{blue}{(5.41)}} & 51.37$_{\pm0.15}$\,{\scriptsize\textcolor{blue}{(1.53)}} & 5.31 & 0.96 & 0.41 & \major{0.19} & 4.48 \\
\midrule
\multicolumn{10}{c}{\textbf{Food-101 / ViT-S}} \\
\midrule
Method & FA & RA & TA & U-MIA & Avg. Gap & KL & TV & \major{JSD} & RTE \\
\midrule
Original & 99.64\,{\scriptsize\textcolor{blue}{(15.18)}} & 99.69\,{\scriptsize\textcolor{blue}{(0.05)}} & 89.30\,{\scriptsize\textcolor{blue}{(0.61)}} & 60.66\,{\scriptsize\textcolor{blue}{(10.85)}} & 6.64 & -- & -- & -- & -- \\
Retrained & 84.46$_{\pm0.21}$\,{\scriptsize\textcolor{blue}{(0.00)}} & 99.64$_{\pm0.01}$\,{\scriptsize\textcolor{blue}{(0.00)}} & 88.69$_{\pm0.07}$\,{\scriptsize\textcolor{blue}{(0.00)}} & 49.81$_{\pm0.25}$\,{\scriptsize\textcolor{blue}{(0.00)}} & 0.00 & 0.00 & 0.00 & \major{0.00} & 1.00 \\
\midrule
Retrain-KD & 84.46$_{\pm0.16}$\,{\scriptsize\textcolor{blue}{(0.01)}} & 95.03$_{\pm0.35}$\,{\scriptsize\textcolor{blue}{(4.61)}} & 86.28$_{\pm0.17}$\,{\scriptsize\textcolor{blue}{(2.41)}} & 52.68$_{\pm0.17}$\,{\scriptsize\textcolor{blue}{(2.87)}} & 2.50 & 0.09 & 0.07 & \major{0.02} & 2.98 \\
\midrule
QUIT\textsuperscript{$\dagger$} & 69.63$_{\pm0.90}$\,{\scriptsize\textcolor{blue}{(14.83)}} & 73.94$_{\pm0.54}$\,{\scriptsize\textcolor{blue}{(25.70)}} & 62.99$_{\pm0.38}$\,{\scriptsize\textcolor{blue}{(25.70)}} & 54.34$_{\pm0.25}$\,{\scriptsize\textcolor{blue}{(4.53)}} & 17.72 & 1.65 & 0.75 & \major{0.39} & 5.07 \\
UniLogit\textsuperscript{$\dagger$} & 0.52$_{\pm0.23}$\,{\scriptsize\textcolor{blue}{(83.95)}} & 0.59$_{\pm0.16}$\,{\scriptsize\textcolor{blue}{(99.05)}} & 0.53$_{\pm0.19}$\,{\scriptsize\textcolor{blue}{(88.16)}} & 49.97$_{\pm0.05}$\,{\scriptsize\textcolor{blue}{(0.16)}} & 67.86 & 4.37 & 0.97 & \major{0.64} & 4.33 \\
SalUn\textsuperscript{$\dagger$} & 4.99$_{\pm0.70}$\,{\scriptsize\textcolor{blue}{(79.47)}} & 5.03$_{\pm0.84}$\,{\scriptsize\textcolor{blue}{(94.61)}} & 5.23$_{\pm0.83}$\,{\scriptsize\textcolor{blue}{(83.46)}} & 50.42$_{\pm0.23}$\,{\scriptsize\textcolor{blue}{(0.61)}} & 64.57 & 4.49 & 0.96 & \major{0.63} & 5.70 \\
\midrule
NegGrad & 62.80\,{\scriptsize\textcolor{blue}{(21.67)}} & 62.72\,{\scriptsize\textcolor{blue}{(36.92)}} & 56.39\,{\scriptsize\textcolor{blue}{(32.30)}} & 60.13$_{\pm0.11}$\,{\scriptsize\textcolor{blue}{(10.31)}} & 25.33 & 3.04 & 0.43 & \major{0.27} & 5.07 \\
RL & 1.11$_{\pm0.37}$\,{\scriptsize\textcolor{blue}{(83.35)}} & 1.18$_{\pm0.33}$\,{\scriptsize\textcolor{blue}{(98.46)}} & 1.18$_{\pm0.38}$\,{\scriptsize\textcolor{blue}{(87.51)}} & 50.08$_{\pm0.51}$\,{\scriptsize\textcolor{blue}{(0.27)}} & 67.43 & 4.36 & 0.97 & \major{0.64} & 5.04 \\
TLN & 83.88$_{\pm0.46}$\,{\scriptsize\textcolor{blue}{(0.58)}} & 87.26$_{\pm0.82}$\,{\scriptsize\textcolor{blue}{(12.38)}} & 74.79$_{\pm0.49}$\,{\scriptsize\textcolor{blue}{(13.90)}} & 56.71$_{\pm0.15}$\,{\scriptsize\textcolor{blue}{(6.89)}} & 8.47 & 0.89 & 0.43 & \major{0.20} & 5.51 \\
JiT & 80.18$_{\pm0.60}$\,{\scriptsize\textcolor{blue}{(4.29)}} & 80.15$_{\pm0.57}$\,{\scriptsize\textcolor{blue}{(19.49)}} & 71.32$_{\pm0.37}$\,{\scriptsize\textcolor{blue}{(17.37)}} & 56.75$_{\pm0.14}$\,{\scriptsize\textcolor{blue}{(6.93)}} & 12.05 & 1.28 & 0.30 & \major{0.17} & 6.18 \\
UNDIAL & 86.00$_{\pm0.27}$\,{\scriptsize\textcolor{blue}{(1.54)}} & 93.00$_{\pm0.16}$\,{\scriptsize\textcolor{blue}{(6.63)}} & 80.18$_{\pm0.27}$\,{\scriptsize\textcolor{blue}{(8.51)}} & 53.41$_{\pm0.18}$\,{\scriptsize\textcolor{blue}{(3.60)}} & 5.03 & 0.87 & 0.48 & \major{0.22} & 4.33 \\

\major{MUpHT} & \major{89.96$_{\pm0.22}$\,{\scriptsize\textcolor{blue}{(5.59)}}} & \major{90.68$_{\pm0.01}$\,{\scriptsize\textcolor{blue}{(8.96)}}} & \major{76.41$_{\pm0.08}$\,{\scriptsize\textcolor{blue}{(12.31)}}} & \major{56.91$_{\pm0.07}$\,{\scriptsize\textcolor{blue}{(6.95)}}} & \major{8.45} & \major{2.33} & \major{0.85} & \major{0.49} & \major{5.36} \\
\major{MU-MIs} & \major{44.47$_{\pm38.65}$\,{\scriptsize\textcolor{blue}{(39.99)}}} & \major{44.42$_{\pm38.65}$\,{\scriptsize\textcolor{blue}{(55.22)}}} & \major{41.75$_{\pm34.32}$\,{\scriptsize\textcolor{blue}{(46.94)}}} & \major{53.49$_{\pm3.23}$\,{\scriptsize\textcolor{blue}{(3.68)}}} & \major{36.46} & \major{2.70} & \major{0.63} & \major{0.38} & \major{2.78} \\
\midrule
\rowcolor{gray!12} RSF & 83.90$_{\pm0.34}$\,{\scriptsize\textcolor{blue}{(0.57)}} & 95.33$_{\pm0.07}$\,{\scriptsize\textcolor{blue}{(4.31)}} & 84.14$_{\pm0.17}$\,{\scriptsize\textcolor{blue}{(4.55)}} & 50.84$_{\pm0.13}$\,{\scriptsize\textcolor{blue}{(1.02)}} & 2.64 & 0.62 & 0.30 & \major{0.14} & 4.75 \\
\midrule
\multicolumn{10}{c}{\textbf{Oxford-IIIT Pets / ViT-S}} \\
\midrule
Method & FA & RA & TA & U-MIA & Avg. Gap & KL & TV & \major{JSD} & RTE \\
\midrule
Original & 99.84\,{\scriptsize\textcolor{blue}{(7.35)}} & 99.84\,{\scriptsize\textcolor{blue}{(0.04)}} & 91.91\,{\scriptsize\textcolor{blue}{(0.87)}} & 59.51\,{\scriptsize\textcolor{blue}{(9.03)}} & 4.23 & -- & -- & -- & -- \\
Retrained & 92.49$_{\pm0.49}$\,{\scriptsize\textcolor{blue}{(0.00)}} & 99.88\,{\scriptsize\textcolor{blue}{(0.00)}} & 91.04$_{\pm0.18}$\,{\scriptsize\textcolor{blue}{(0.00)}} & 50.48$_{\pm0.59}$\,{\scriptsize\textcolor{blue}{(0.00)}} & 0.00 & 0.00 & 0.00 & \major{0.00} & 1.00 \\
\midrule
Retrain-KD & 91.05$_{\pm1.36}$\,{\scriptsize\textcolor{blue}{(1.44)}} & 98.75$_{\pm0.55}$\,{\scriptsize\textcolor{blue}{(1.13)}} & 89.79$_{\pm0.40}$\,{\scriptsize\textcolor{blue}{(1.25)}} & 47.98$_{\pm0.43}$\,{\scriptsize\textcolor{blue}{(2.51)}} & 1.52 & 0.04 & 0.04 & \major{0.01} & 0.61 \\
\midrule
QUIT\textsuperscript{$\dagger$} & 25.24$_{\pm20.92}$\,{\scriptsize\textcolor{blue}{(67.25)}} & 31.08$_{\pm25.76}$\,{\scriptsize\textcolor{blue}{(68.80)}} & 25.26$_{\pm23.55}$\,{\scriptsize\textcolor{blue}{(65.78)}} & 48.97$_{\pm2.21}$\,{\scriptsize\textcolor{blue}{(1.51)}} & 50.93 & 2.57 & 0.88 & \major{0.51} & 1.98 \\
UniLogit\textsuperscript{$\dagger$} & 3.35$_{\pm1.38}$\,{\scriptsize\textcolor{blue}{(89.14)}} & 3.66$_{\pm1.36}$\,{\scriptsize\textcolor{blue}{(96.22)}} & 3.64$_{\pm1.61}$\,{\scriptsize\textcolor{blue}{(87.40)}} & 49.52$_{\pm1.50}$\,{\scriptsize\textcolor{blue}{(0.97)}} & 68.52 & 5.54 & 0.95 & \major{0.63} & 2.70 \\
SalUn\textsuperscript{$\dagger$} & 82.69$_{\pm7.43}$\,{\scriptsize\textcolor{blue}{(9.80)}} & 84.37$_{\pm8.96}$\,{\scriptsize\textcolor{blue}{(15.51)}} & 71.66$_{\pm8.76}$\,{\scriptsize\textcolor{blue}{(19.37)}} & 54.80$_{\pm1.33}$\,{\scriptsize\textcolor{blue}{(4.32)}} & 12.34 & 0.67 & 0.28 & \major{0.13} & 2.91 \\

\midrule
NegGrad & 77.16$_{\pm15.31}$\,{\scriptsize\textcolor{blue}{(15.34)}} & 79.74$_{\pm15.10}$\,{\scriptsize\textcolor{blue}{(20.14)}} & 68.96$_{\pm14.39}$\,{\scriptsize\textcolor{blue}{(22.08)}} & 52.17$_{\pm1.90}$\,{\scriptsize\textcolor{blue}{(1.69)}} & 14.96 & 0.92 & 0.28 & \major{0.15} & 2.97 \\
RL & 3.94$_{\pm1.04}$\,{\scriptsize\textcolor{blue}{(88.55)}} & 4.80$_{\pm0.77}$\,{\scriptsize\textcolor{blue}{(95.08)}} & 3.56$_{\pm0.55}$\,{\scriptsize\textcolor{blue}{(87.48)}} & 50.54$_{\pm2.61}$\,{\scriptsize\textcolor{blue}{(0.06)}} & 67.89 & 3.45 & 0.94 & \major{0.59} & 2.97 \\
TLN & 91.27$_{\pm2.28}$\,{\scriptsize\textcolor{blue}{(1.22)}} & 94.62$_{\pm1.12}$\,{\scriptsize\textcolor{blue}{(5.26)}} & 83.25$_{\pm1.50}$\,{\scriptsize\textcolor{blue}{(7.79)}} & 54.23$_{\pm1.27}$\,{\scriptsize\textcolor{blue}{(3.74)}} & 4.76 & 0.39 & 0.16 & \major{0.07} & 2.82 \\
JiT & 93.66$_{\pm0.33}$\,{\scriptsize\textcolor{blue}{(1.17)}} & 94.74$_{\pm0.13}$\,{\scriptsize\textcolor{blue}{(5.14)}} & 83.76$_{\pm0.30}$\,{\scriptsize\textcolor{blue}{(7.27)}} & 56.22$_{\pm0.29}$\,{\scriptsize\textcolor{blue}{(5.74)}} & 4.76 & 0.36 & 0.13 & \major{0.06} & 2.36 \\
UNDIAL & 90.73$_{\pm1.15}$\,{\scriptsize\textcolor{blue}{(1.76)}} & 97.75$_{\pm0.58}$\,{\scriptsize\textcolor{blue}{(2.13)}} & 89.61$_{\pm1.04}$\,{\scriptsize\textcolor{blue}{(1.43)}} & 49.61$_{\pm1.15}$\,{\scriptsize\textcolor{blue}{(0.88)}} & 1.64 & 0.54 & 0.42 & \major{0.16} & 1.98 \\
\major{MUpHT} & \major{92.97$_{\pm0.56}$\,{\scriptsize\textcolor{blue}{(0.69)}}} & \major{94.52$_{\pm0.00}$\,{\scriptsize\textcolor{blue}{(5.36)}}} & \major{75.14$_{\pm0.26}$\,{\scriptsize\textcolor{blue}{(15.86)}}} & \major{53.08$_{\pm1.27}$\,{\scriptsize\textcolor{blue}{(2.99)}}} & \major{6.22} & \major{2.45} & \major{0.89} & \major{0.52} & \major{3.68} \\
\major{MU-MIs} & \major{98.24$_{\pm1.44}$\,{\scriptsize\textcolor{blue}{(5.75)}}} & \major{98.44$_{\pm1.95}$\,{\scriptsize\textcolor{blue}{(1.44)}}} & \major{88.26$_{\pm2.35}$\,{\scriptsize\textcolor{blue}{(2.78)}}} & \major{58.85$_{\pm0.98}$\,{\scriptsize\textcolor{blue}{(8.37)}}} & \major{4.58} & \major{0.32} & \major{0.10} & \major{0.04} & \major{3.31} \\
\midrule
\rowcolor{gray!12} RSF & 93.18$_{\pm0.51}$\,{\scriptsize\textcolor{blue}{(0.69)}} & 99.49$_{\pm0.08}$\,{\scriptsize\textcolor{blue}{(0.39)}} & 90.27$_{\pm0.49}$\,{\scriptsize\textcolor{blue}{(0.77)}} & 55.34$_{\pm0.36}$\,{\scriptsize\textcolor{blue}{(4.86)}} & 1.61 & 0.19 & 0.10 & \major{0.04} & 1.67 \\
\bottomrule
\end{tabular}%
}
\caption{Performance summary of MU methods under 20\% random data forgetting on Tiny-ImageNet / DeiT-Tiny, Food-101 / ViT-S, and Oxford-IIIT Pets / ViT-S. Entries are reported as \(a_{\pm b}\), with mean \(a\) and standard deviation \(b\). The absolute gap against Retrained is given in blue.  Smaller gaps indicate better alignment with Retrained. Methods marked with \(\dagger\) were originally proposed for retain-data-aware settings and are run here without retain data.  RTE is the ratio between retraining time and method time, so larger values indicate faster unlearning; the gray row highlights RSF.}
\label{tab:eval1-compact-random20-settings}
\end{table*}

\begin{table*}[t]
\centering
\scriptsize
\setlength{\tabcolsep}{1.6pt}
\resizebox{\textwidth}{!}{%
\begin{tabular}{lccccccccc}
\toprule
\midrule
\multicolumn{10}{c}{CIFAR-100 / DeiT-Tiny} \\
\midrule
\multicolumn{1}{c}{} & \multicolumn{9}{c}{Random Data Forgetting (10\%)} \\
\cmidrule(lr){2-10}
Method & FA & RA & TA & U-MIA & Avg. Gap & KL & TV & \major{JSD} & RTE$\uparrow$ \\
\midrule
Original & 99.95\,{\scriptsize\textcolor{blue}{(17.55)}} & 99.96\,{\scriptsize\textcolor{blue}{(0.01)}} & 82.04\,{\scriptsize\textcolor{blue}{(0.00)}} & 62.76\,{\scriptsize\textcolor{blue}{(13.05)}} & 7.64 & -- & -- & -- & -- \\
Retrained & 82.40$_{\pm0.52}$\,{\scriptsize\textcolor{blue}{(0.00)}} & 99.98$_{\pm0.01}$\,{\scriptsize\textcolor{blue}{(0.00)}} & 82.04$_{\pm0.17}$\,{\scriptsize\textcolor{blue}{(0.00)}} & 49.71$_{\pm0.40}$\,{\scriptsize\textcolor{blue}{(0.00)}} & 0.00 & 0.00 & 0.00 & \major{0.00} & 1.00 \\
\midrule
Retrain-KD & 82.08$_{\pm0.58}$\,{\scriptsize\textcolor{blue}{(0.32)}} & 91.36$_{\pm0.81}$\,{\scriptsize\textcolor{blue}{(8.62)}} & 77.72$_{\pm0.56}$\,{\scriptsize\textcolor{blue}{(4.33)}} & 51.31$_{\pm3.61}$\,{\scriptsize\textcolor{blue}{(1.60)}} & 3.72 & 0.08 & 0.06 & \major{0.02} & 10.35 \\
\midrule
QUIT\textsuperscript{$\dagger$} & 72.65$_{\pm1.00}$\,{\scriptsize\textcolor{blue}{(9.75)}} & 75.25$_{\pm1.49}$\,{\scriptsize\textcolor{blue}{(24.73)}} & 61.56$_{\pm1.36}$\,{\scriptsize\textcolor{blue}{(20.48)}} & 54.44$_{\pm0.32}$\,{\scriptsize\textcolor{blue}{(4.73)}} & 14.94 & 2.40 & 0.87 & \major{0.50} & 11.10 \\
UniLogit\textsuperscript{$\dagger$} & 1.22$_{\pm0.28}$\,{\scriptsize\textcolor{blue}{(81.18)}} & 1.23$_{\pm0.28}$\,{\scriptsize\textcolor{blue}{(98.75)}} & 1.18$_{\pm0.28}$\,{\scriptsize\textcolor{blue}{(80.86)}} & 50.07$_{\pm0.57}$\,{\scriptsize\textcolor{blue}{(0.36)}} & 65.30 & 7.80 & 0.98 & \major{0.67} & 14.77 \\
SalUn\textsuperscript{$\dagger$} & 14.13$_{\pm3.70}$\,{\scriptsize\textcolor{blue}{(68.27)}} & 14.25$_{\pm3.61}$\,{\scriptsize\textcolor{blue}{(85.73)}} & 12.97$_{\pm3.31}$\,{\scriptsize\textcolor{blue}{(69.07)}} & 51.08$_{\pm0.77}$\,{\scriptsize\textcolor{blue}{(1.37)}} & 56.13 & 4.00 & 0.94 & \major{0.60} & 16.04 \\
\midrule
NegGrad & 0.97$_{\pm0.18}$\,{\scriptsize\textcolor{blue}{(81.43)}} & 1.01$_{\pm0.03}$\,{\scriptsize\textcolor{blue}{(98.97)}} & 1.00$_{\pm0.02}$\,{\scriptsize\textcolor{blue}{(81.04)}} & 49.87$_{\pm0.18}$\,{\scriptsize\textcolor{blue}{(0.16)}} & 65.42 & 27.16 & 0.99 & \major{0.69} & 14.89 \\
RL & 3.55$_{\pm0.70}$\,{\scriptsize\textcolor{blue}{(78.85)}} & 3.46$_{\pm0.57}$\,{\scriptsize\textcolor{blue}{(96.52)}} & 3.38$_{\pm0.59}$\,{\scriptsize\textcolor{blue}{(78.67)}} & 50.66$_{\pm1.10}$\,{\scriptsize\textcolor{blue}{(0.95)}} & 63.76 & 4.41 & 0.97 & \major{0.64} & 17.26 \\
TLN & 80.80$_{\pm1.23}$\,{\scriptsize\textcolor{blue}{(1.60)}} & 82.27$_{\pm1.59}$\,{\scriptsize\textcolor{blue}{(17.71)}} & 67.61$_{\pm0.98}$\,{\scriptsize\textcolor{blue}{(14.43)}} & 56.18$_{\pm0.14}$\,{\scriptsize\textcolor{blue}{(6.47)}} & 10.07 & 1.16 & 0.30 & \major{0.16} & 16.80 \\
JiT & 82.59$_{\pm0.84}$\,{\scriptsize\textcolor{blue}{(0.19)}} & 83.06$_{\pm0.80}$\,{\scriptsize\textcolor{blue}{(16.91)}} & 68.35$_{\pm0.44}$\,{\scriptsize\textcolor{blue}{(13.69)}} & 57.46$_{\pm0.11}$\,{\scriptsize\textcolor{blue}{(7.75)}} & 9.71 & 1.27 & 0.28 & \major{0.16} & 12.79 \\
UNDIAL& 82.37$_{\pm0.50}$\,{\scriptsize\textcolor{blue}{(0.03)}} & 94.62$_{\pm0.48}$\,{\scriptsize\textcolor{blue}{(5.36)}} & 76.53$_{\pm0.11}$\,{\scriptsize\textcolor{blue}{(5.52)}} & 53.25$_{\pm0.30}$\,{\scriptsize\textcolor{blue}{(3.54)}} & 3.69 & 1.12 & 0.59 & \major{0.28} & 11.06 \\
\major{MUpHT} & \major{88.26$_{\pm0.68}$\,{\scriptsize\textcolor{blue}{(5.86)}}} & \major{91.59$_{\pm0.01}$\,{\scriptsize\textcolor{blue}{(8.39)}}} & \major{71.39$_{\pm0.18}$\,{\scriptsize\textcolor{blue}{(10.65)}}} & \major{53.74$_{\pm0.22}$\,{\scriptsize\textcolor{blue}{(4.03)}}} & \major{7.23} & \major{3.44} & \major{0.95} & \major{0.60} & \major{21.00} \\
\major{MU-MIs} & \major{96.39$_{\pm3.00}$\,{\scriptsize\textcolor{blue}{(13.99)}}} & \major{95.81$_{\pm2.46}$\,{\scriptsize\textcolor{blue}{(4.17)}}} & \major{77.37$_{\pm1.72}$\,{\scriptsize\textcolor{blue}{(4.67)}}} & \major{60.75$_{\pm0.64}$\,{\scriptsize\textcolor{blue}{(11.04)}}} & \major{8.47} & \major{1.13} & \major{0.20} & \major{0.11} & \major{16.56} \\
\midrule
\rowcolor{gray!12} RSF & 80.16$_{\pm0.29}$\,{\scriptsize\textcolor{blue}{(2.24)}} & 95.62$_{\pm0.45}$\,{\scriptsize\textcolor{blue}{(4.36)}} & 78.54$_{\pm0.20}$\,{\scriptsize\textcolor{blue}{(3.50)}} & 52.90$_{\pm0.33}$\,{\scriptsize\textcolor{blue}{(3.18)}} & 3.24 & 0.83 & 0.28 & \major{0.14} & 10.36 \\
\midrule
\multicolumn{10}{c}{Stanford Cars / ViT-S} \\
\midrule
\multicolumn{1}{c}{} & \multicolumn{9}{c}{Random Data Forgetting (10\%)} \\
\cmidrule(lr){2-10}
Method & FA & RA & TA & U-MIA & Avg. Gap & KL & TV & \major{JSD} & RTE$\uparrow$ \\
\midrule
Original & 96.39\,{\scriptsize\textcolor{blue}{(27.37)}} & 96.52\,{\scriptsize\textcolor{blue}{(0.22)}} & 73.50\,{\scriptsize\textcolor{blue}{(2.46)}} & 69.36\,{\scriptsize\textcolor{blue}{(19.77)}} & 12.35 & -- & -- & -- & -- \\
Retrained & 69.02$_{\pm0.57}$\,{\scriptsize\textcolor{blue}{(0.00)}} & 96.74$_{\pm0.14}$\,{\scriptsize\textcolor{blue}{(0.00)}} & 71.03$_{\pm0.42}$\,{\scriptsize\textcolor{blue}{(0.00)}} & 49.59$_{\pm1.41}$\,{\scriptsize\textcolor{blue}{(0.00)}} & 0.00 & 0.00 & 0.00 & \major{0.00} & 1.00 \\
\midrule
Retrain-KD & 63.10$_{\pm1.59}$\,{\scriptsize\textcolor{blue}{(5.92)}} & 82.67$_{\pm1.54}$\,{\scriptsize\textcolor{blue}{(14.07)}} & 59.48$_{\pm1.41}$\,{\scriptsize\textcolor{blue}{(11.55)}} & 55.03$_{\pm1.26}$\,{\scriptsize\textcolor{blue}{(5.44)}} & 9.19 & 0.33 & 0.28 & \major{0.08} & 2.78 \\
\midrule
QUIT\textsuperscript{$\dagger$} & 66.18$_{\pm1.30}$\,{\scriptsize\textcolor{blue}{(2.83)}} & 84.99$_{\pm0.71}$\,{\scriptsize\textcolor{blue}{(11.75)}} & 59.30$_{\pm0.64}$\,{\scriptsize\textcolor{blue}{(11.74)}} & 55.56$_{\pm1.50}$\,{\scriptsize\textcolor{blue}{(5.97)}} & 8.16 & 1.06 & 0.59 & \major{0.24} & 2.46 \\
UniLogit\textsuperscript{$\dagger$} & 0.53$_{\pm0.30}$\,{\scriptsize\textcolor{blue}{(68.49)}} & 0.69$_{\pm0.22}$\,{\scriptsize\textcolor{blue}{(96.05)}} & 0.66$_{\pm0.20}$\,{\scriptsize\textcolor{blue}{(70.38)}} & 49.45$_{\pm2.18}$\,{\scriptsize\textcolor{blue}{(0.14)}} & 58.85 & 5.01 & 0.90 & \major{0.57} & 3.00 \\
SalUn\textsuperscript{$\dagger$} & 44.46$_{\pm8.66}$\,{\scriptsize\textcolor{blue}{(24.56)}} & 46.72$_{\pm8.31}$\,{\scriptsize\textcolor{blue}{(50.02)}} & 29.90$_{\pm5.28}$\,{\scriptsize\textcolor{blue}{(41.13)}} & 59.20$_{\pm1.71}$\,{\scriptsize\textcolor{blue}{(9.61)}} & 31.42 & 1.63 & 0.62 & \major{0.30} & 2.88 \\
\midrule
NegGrad & 19.80$_{\pm6.97}$\,{\scriptsize\textcolor{blue}{(49.22)}} & 22.94$_{\pm7.33}$\,{\scriptsize\textcolor{blue}{(73.80)}} & 14.84$_{\pm4.38}$\,{\scriptsize\textcolor{blue}{(56.20)}} & 54.79$_{\pm0.47}$\,{\scriptsize\textcolor{blue}{(5.20)}} & 46.19 & 2.74 & 0.75 & \major{0.42} & 3.20 \\
RL & 0.58$_{\pm0.29}$\,{\scriptsize\textcolor{blue}{(68.44)}} & 0.47$_{\pm0.10}$\,{\scriptsize\textcolor{blue}{(96.27)}} & 0.46$_{\pm0.07}$\,{\scriptsize\textcolor{blue}{(70.58)}} & 49.06$_{\pm1.99}$\,{\scriptsize\textcolor{blue}{(0.53)}} & 59.04 & 3.42 & 0.83 & \major{0.48} & 2.44 \\
TLN & 70.13$_{\pm1.55}$\,{\scriptsize\textcolor{blue}{(1.12)}} & 86.01$_{\pm0.86}$\,{\scriptsize\textcolor{blue}{(10.72)}} & 59.56$_{\pm0.79}$\,{\scriptsize\textcolor{blue}{(11.48)}} & 58.86$_{\pm0.22}$\,{\scriptsize\textcolor{blue}{(9.27)}} & 8.16 & 0.98 & 0.43 & \major{0.18} & 2.92 \\
JiT & 65.85$_{\pm1.37}$\,{\scriptsize\textcolor{blue}{(3.17)}} & 68.67$_{\pm0.96}$\,{\scriptsize\textcolor{blue}{(28.07)}} & 43.63$_{\pm0.70}$\,{\scriptsize\textcolor{blue}{(27.40)}} & 61.97$_{\pm0.54}$\,{\scriptsize\textcolor{blue}{(12.38)}} & 17.84 & 1.02 & 0.46 & \major{0.20} & 2.96 \\
UNDIAL& 66.04$_{\pm0.95}$\,{\scriptsize\textcolor{blue}{(2.98)}} & 85.01$_{\pm0.57}$\,{\scriptsize\textcolor{blue}{(11.73)}} & 59.34$_{\pm0.77}$\,{\scriptsize\textcolor{blue}{(11.69)}} & 56.14$_{\pm0.88}$\,{\scriptsize\textcolor{blue}{(6.55)}} & 8.33 & 1.05 & 0.59 & \major{0.24} & 2.45 \\
\major{MUpHT} & \major{66.76$_{\pm0.65}$\,{\scriptsize\textcolor{blue}{(2.26)}}} & \major{81.67$_{\pm0.19}$\,{\scriptsize\textcolor{blue}{(15.07)}}} & \major{47.14$_{\pm0.58}$\,{\scriptsize\textcolor{blue}{(23.89)}}} & \major{56.07$_{\pm0.88}$\,{\scriptsize\textcolor{blue}{(6.48)}}} & \major{11.92} & \major{2.51} & \major{0.80} & \major{0.43} & \major{0.46} \\
\major{MU-MIs} & \major{83.77$_{\pm8.26}$\,{\scriptsize\textcolor{blue}{(14.75)}}} & \major{84.81$_{\pm6.69}$\,{\scriptsize\textcolor{blue}{(11.93)}}} & \major{57.83$_{\pm7.34}$\,{\scriptsize\textcolor{blue}{(13.20)}}} & \major{65.22$_{\pm2.22}$\,{\scriptsize\textcolor{blue}{(15.63)}}} & \major{13.88} & \major{0.78} & \major{0.40} & \major{0.15} & \major{0.83} \\
\midrule
\rowcolor{gray!12} RSF & 68.79$_{\pm1.01}$\,{\scriptsize\textcolor{blue}{(0.23)}} & 85.97$_{\pm0.59}$\,{\scriptsize\textcolor{blue}{(10.77)}} & 62.36$_{\pm0.77}$\,{\scriptsize\textcolor{blue}{(8.68)}} & 58.29$_{\pm0.29}$\,{\scriptsize\textcolor{blue}{(8.69)}} & 7.20 & 0.58 & 0.35 & \major{0.12} & 2.10 \\
\bottomrule
\end{tabular}%
}
\caption{Performance summary of MU methods under 10\% random data forgetting on CIFAR-100 / DeiT-Tiny and Stanford Cars / ViT-S. Entries are reported as \(a_{\pm b}\), with mean \(a\) and standard deviation \(b\) over independent runs.  The absolute performance gap against Retrained is given in blue parentheses.  Smaller gaps indicate better alignment with Retrained.  Retrain-KD is an oracle baseline that distills directly from the retrained model.  Methods marked with \(\dagger\) were originally proposed for retain-data-aware settings and are run here without retain data.  RTE is the ratio between retraining time and method time, so larger values indicate faster unlearning; the gray row highlights RSF.}
\label{tab:eval1-compact-appendix-settings-random10}
\end{table*}

\begin{table*}[t]
\centering
\scriptsize
\setlength{\tabcolsep}{1.6pt}
\resizebox{\textwidth}{!}{%
\begin{tabular}{lccccccccc}
\toprule
\midrule
\multicolumn{10}{c}{CIFAR-100 / DeiT-Tiny} \\
\midrule
\multicolumn{1}{c}{} & \multicolumn{9}{c}{Random Data Forgetting (20\%)} \\
\cmidrule(lr){2-10}
Method & FA & RA & TA & U-MIA & Avg. Gap & KL & TV & \major{JSD} & RTE$\uparrow$ \\
\midrule
Original & 99.95\,{\scriptsize\textcolor{blue}{(18.64)}} & 99.96\,{\scriptsize\textcolor{blue}{(0.01)}} & 82.04\,{\scriptsize\textcolor{blue}{(0.31)}} & 63.33\,{\scriptsize\textcolor{blue}{(13.12)}} & 8.01 & -- & -- & -- & -- \\
Retrained & 81.31$_{\pm0.25}$\,{\scriptsize\textcolor{blue}{(0.00)}} & 99.97$_{\pm0.01}$\,{\scriptsize\textcolor{blue}{(0.00)}} & 81.73$_{\pm0.20}$\,{\scriptsize\textcolor{blue}{(0.00)}} & 50.21$_{\pm0.23}$\,{\scriptsize\textcolor{blue}{(0.00)}} & 0.00 & 0.00 & 0.00 & \major{0.00} & 1.00 \\
\midrule
Retrain-KD & 80.84$_{\pm0.12}$\,{\scriptsize\textcolor{blue}{(0.47)}} & 90.92$_{\pm0.48}$\,{\scriptsize\textcolor{blue}{(9.05)}} & 77.73$_{\pm0.49}$\,{\scriptsize\textcolor{blue}{(4.00)}} & 47.36$_{\pm0.70}$\,{\scriptsize\textcolor{blue}{(2.85)}} & 4.09 & 0.09 & 0.06 & \major{0.02} & 9.06 \\
\midrule
QUIT\textsuperscript{$\dagger$} & 73.05$_{\pm0.66}$\,{\scriptsize\textcolor{blue}{(8.26)}} & 75.80$_{\pm0.61}$\,{\scriptsize\textcolor{blue}{(24.17)}} & 61.58$_{\pm0.62}$\,{\scriptsize\textcolor{blue}{(20.15)}} & 54.28$_{\pm0.08}$\,{\scriptsize\textcolor{blue}{(4.07)}} & 14.17 & 2.25 & 0.86 & \major{0.48} & 9.74 \\
UniLogit\textsuperscript{$\dagger$} & 0.41$_{\pm0.12}$\,{\scriptsize\textcolor{blue}{(80.90)}} & 0.41$_{\pm0.03}$\,{\scriptsize\textcolor{blue}{(99.56)}} & 0.33$_{\pm0.05}$\,{\scriptsize\textcolor{blue}{(81.40)}} & 50.24$_{\pm0.43}$\,{\scriptsize\textcolor{blue}{(0.03)}} & 65.48 & 4.43 & 0.97 & \major{0.64} & 11.22 \\
SalUn\textsuperscript{$\dagger$} & 18.45$_{\pm5.62}$\,{\scriptsize\textcolor{blue}{(62.86)}} & 18.36$_{\pm5.61}$\,{\scriptsize\textcolor{blue}{(81.61)}} & 16.56$_{\pm4.94}$\,{\scriptsize\textcolor{blue}{(65.17)}} & 51.08$_{\pm0.37}$\,{\scriptsize\textcolor{blue}{(0.87)}} & 52.64 & 3.77 & 0.90 & \major{0.57} & 12.91 \\
\midrule
NegGrad & 2.50$_{\pm1.59}$\,{\scriptsize\textcolor{blue}{(78.81)}} & 2.61$_{\pm1.56}$\,{\scriptsize\textcolor{blue}{(97.36)}} & 2.59$_{\pm1.53}$\,{\scriptsize\textcolor{blue}{(79.14)}} & 60.22$_{\pm0.39}$\,{\scriptsize\textcolor{blue}{(10.01)}} & 66.34 & 11.33 & 0.98 & \major{0.67} & 12.82 \\
RL & 2.00$_{\pm0.19}$\,{\scriptsize\textcolor{blue}{(79.31)}} & 1.99$_{\pm0.18}$\,{\scriptsize\textcolor{blue}{(97.98)}} & 1.94$_{\pm0.43}$\,{\scriptsize\textcolor{blue}{(79.79)}} & 50.24$_{\pm0.45}$\,{\scriptsize\textcolor{blue}{(0.03)}} & 64.29 & 4.35 & 0.97 & \major{0.64} & 12.62 \\
TLN & 77.36$_{\pm0.99}$\,{\scriptsize\textcolor{blue}{(3.95)}} & 87.51$_{\pm1.10}$\,{\scriptsize\textcolor{blue}{(12.46)}} & 69.09$_{\pm0.59}$\,{\scriptsize\textcolor{blue}{(12.64)}} & 54.27$_{\pm0.11}$\,{\scriptsize\textcolor{blue}{(4.06)}} & 8.29 & 1.37 & 0.36 & \major{0.19} & 10.91 \\
JiT & 80.75$_{\pm0.08}$\,{\scriptsize\textcolor{blue}{(0.56)}} & 81.13$_{\pm0.08}$\,{\scriptsize\textcolor{blue}{(18.84)}} & 67.30$_{\pm0.03}$\,{\scriptsize\textcolor{blue}{(14.43)}} & 57.10$_{\pm0.06}$\,{\scriptsize\textcolor{blue}{(6.88)}} & 10.19 & 1.34 & 0.29 & \major{0.17} & 8.65 \\
UNDIAL & 82.34$_{\pm0.10}$\,{\scriptsize\textcolor{blue}{(1.03)}} & 94.92$_{\pm0.24}$\,{\scriptsize\textcolor{blue}{(5.05)}} & 76.57$_{\pm0.49}$\,{\scriptsize\textcolor{blue}{(5.16)}} & 52.75$_{\pm0.32}$\,{\scriptsize\textcolor{blue}{(2.54)}} & 3.37 & 1.10 & 0.59 & \major{0.28} & 7.26 \\
\major{MUpHT} & \major{79.29$_{\pm0.29}$\,{\scriptsize\textcolor{blue}{(2.02)}}} & \major{81.72$_{\pm0.01}$\,{\scriptsize\textcolor{blue}{(18.25)}}} & \major{62.18$_{\pm0.22}$\,{\scriptsize\textcolor{blue}{(19.55)}}} & \major{55.07$_{\pm0.25}$\,{\scriptsize\textcolor{blue}{(4.86)}}} & \major{11.17} & \major{3.77} & \major{0.96} & \major{0.62} & \major{18.87} \\
\major{MU-MIs} & \major{88.82$_{\pm4.91}$\,{\scriptsize\textcolor{blue}{(7.51)}}} & \major{87.78$_{\pm4.76}$\,{\scriptsize\textcolor{blue}{(12.19)}}} & \major{71.57$_{\pm2.96}$\,{\scriptsize\textcolor{blue}{(10.16)}}} & \major{58.72$_{\pm0.96}$\,{\scriptsize\textcolor{blue}{(8.51)}}} & \major{9.59} & \major{1.18} & \major{0.26} & \major{0.19} & \major{8.28} \\
\midrule
\rowcolor{gray!12} RSF & 80.91$_{\pm0.48}$\,{\scriptsize\textcolor{blue}{(0.40)}} & 93.93$_{\pm0.36}$\,{\scriptsize\textcolor{blue}{(6.04)}} & 76.63$_{\pm0.37}$\,{\scriptsize\textcolor{blue}{(5.10)}} & 49.52$_{\pm0.30}$\,{\scriptsize\textcolor{blue}{(0.69)}} & 3.07 & 0.94 & 0.37 & \major{0.17} & 6.71 \\
\midrule
\multicolumn{10}{c}{Stanford Cars / ViT-S} \\
\midrule
\multicolumn{1}{c}{} & \multicolumn{9}{c}{Random Data Forgetting (20\%)} \\
\cmidrule(lr){2-10}
Method & FA & RA & TA & U-MIA & Avg. Gap & KL & TV & \major{JSD} & RTE$\uparrow$ \\
\midrule
Original & 97.04\,{\scriptsize\textcolor{blue}{(31.36)}} & 96.37\,{\scriptsize\textcolor{blue}{(0.20)}} & 73.50\,{\scriptsize\textcolor{blue}{(6.26)}} & 69.57\,{\scriptsize\textcolor{blue}{(19.75)}} & 14.37 & -- & -- & -- & -- \\
Retrained & 65.68$_{\pm0.28}$\,{\scriptsize\textcolor{blue}{(0.00)}} & 96.57$_{\pm0.01}$\,{\scriptsize\textcolor{blue}{(0.00)}} & 67.23$_{\pm0.10}$\,{\scriptsize\textcolor{blue}{(0.00)}} & 49.82$_{\pm1.63}$\,{\scriptsize\textcolor{blue}{(0.00)}} & 0.00 & 0.00 & 0.00 & \major{0.00} & 1.00 \\
\midrule
Retrain-KD & 60.38$_{\pm1.10}$\,{\scriptsize\textcolor{blue}{(5.30)}} & 79.98$_{\pm0.66}$\,{\scriptsize\textcolor{blue}{(16.58)}} & 57.56$_{\pm0.22}$\,{\scriptsize\textcolor{blue}{(9.67)}} & 55.34$_{\pm0.28}$\,{\scriptsize\textcolor{blue}{(5.51)}} & 9.25 & 0.34 & 0.29 & \major{0.09} & 2.66 \\
\midrule
QUIT\textsuperscript{$\dagger$} & 77.41$_{\pm1.26}$\,{\scriptsize\textcolor{blue}{(11.73)}} & 83.76$_{\pm1.10}$\,{\scriptsize\textcolor{blue}{(12.80)}} & 59.17$_{\pm1.23}$\,{\scriptsize\textcolor{blue}{(8.06)}} & 61.22$_{\pm0.23}$\,{\scriptsize\textcolor{blue}{(11.40)}} & 10.95 & 0.95 & 0.55 & \major{0.22} & 2.33 \\
UniLogit\textsuperscript{$\dagger$} & 0.12$_{\pm0.04}$\,{\scriptsize\textcolor{blue}{(65.56)}} & 0.54$_{\pm0.08}$\,{\scriptsize\textcolor{blue}{(96.02)}} & 0.50$_{\pm0.12}$\,{\scriptsize\textcolor{blue}{(66.73)}} & 50.33$_{\pm2.23}$\,{\scriptsize\textcolor{blue}{(0.51)}} & 57.22 & 3.51 & 0.82 & \major{0.47} & 2.32 \\
SalUn\textsuperscript{$\dagger$} & 52.72$_{\pm11.52}$\,{\scriptsize\textcolor{blue}{(12.96)}} & 54.88$_{\pm11.49}$\,{\scriptsize\textcolor{blue}{(41.69)}} & 34.42$_{\pm7.93}$\,{\scriptsize\textcolor{blue}{(32.81)}} & 60.80$_{\pm0.82}$\,{\scriptsize\textcolor{blue}{(10.97)}} & 24.63 & 1.41 & 0.57 & \major{0.27} & 2.72 \\
\midrule
NegGrad & 53.88$_{\pm14.78}$\,{\scriptsize\textcolor{blue}{(11.80)}} & 57.61$_{\pm14.37}$\,{\scriptsize\textcolor{blue}{(38.96)}} & 37.07$_{\pm10.09}$\,{\scriptsize\textcolor{blue}{(30.16)}} & 60.62$_{\pm2.02}$\,{\scriptsize\textcolor{blue}{(10.80)}} & 23.71 & 1.39 & 0.54 & \major{0.25} & 2.15 \\
RL & 0.92$_{\pm0.18}$\,{\scriptsize\textcolor{blue}{(64.76)}} & 0.99$_{\pm0.17}$\,{\scriptsize\textcolor{blue}{(95.57)}} & 0.87$_{\pm0.20}$\,{\scriptsize\textcolor{blue}{(66.36)}} & 49.52$_{\pm2.31}$\,{\scriptsize\textcolor{blue}{(0.30)}} & 56.77 & 3.17 & 0.80 & \major{0.45} & 2.47 \\
TLN & 65.37$_{\pm1.15}$\,{\scriptsize\textcolor{blue}{(0.31)}} & 79.04$_{\pm2.00}$\,{\scriptsize\textcolor{blue}{(17.53)}} & 54.01$_{\pm1.76}$\,{\scriptsize\textcolor{blue}{(13.22)}} & 57.82$_{\pm1.42}$\,{\scriptsize\textcolor{blue}{(8.00)}} & 9.93 & 1.19 & 0.48 & \major{0.21} & 2.63 \\
JiT & 60.21$_{\pm0.59}$\,{\scriptsize\textcolor{blue}{(5.47)}} & 60.65$_{\pm0.34}$\,{\scriptsize\textcolor{blue}{(35.91)}} & 38.71$_{\pm0.16}$\,{\scriptsize\textcolor{blue}{(28.52)}} & 62.13$_{\pm0.20}$\,{\scriptsize\textcolor{blue}{(12.31)}} & 20.57 & 1.19 & 0.51 & \major{0.23} & 2.65 \\
UNDIAL & 64.84$_{\pm1.08}$\,{\scriptsize\textcolor{blue}{(0.84)}} & 82.03$_{\pm0.80}$\,{\scriptsize\textcolor{blue}{(14.53)}} & 58.17$_{\pm0.38}$\,{\scriptsize\textcolor{blue}{(9.06)}} & 57.00$_{\pm0.77}$\,{\scriptsize\textcolor{blue}{(7.18)}} & 7.96 & 0.94 & 0.55 & \major{0.22} & 2.32 \\
\major{MUpHT} & \major{63.37$_{\pm0.45}$\,{\scriptsize\textcolor{blue}{(2.31)}}} & \major{75.82$_{\pm0.04}$\,{\scriptsize\textcolor{blue}{(20.75)}}} & \major{40.16$_{\pm0.11}$\,{\scriptsize\textcolor{blue}{(27.07)}}} & \major{61.96$_{\pm1.47}$\,{\scriptsize\textcolor{blue}{(12.14)}}} & \major{15.57} & \major{2.45} & \major{0.79} & \major{0.41} & \major{0.41} \\
\major{MU-MIs} & \major{61.15$_{\pm2.60}$\,{\scriptsize\textcolor{blue}{(4.53)}}} & \major{60.76$_{\pm18.45}$\,{\scriptsize\textcolor{blue}{(35.81)}}} & \major{39.54$_{\pm14.18}$\,{\scriptsize\textcolor{blue}{(27.69)}}} & \major{61.32$_{\pm2.53}$\,{\scriptsize\textcolor{blue}{(11.50)}}} & \major{19.88} & \major{1.29} & \major{0.56} & \major{0.25} & \major{0.73} \\
\midrule
\rowcolor{gray!12} RSF & 67.20$_{\pm0.22}$\,{\scriptsize\textcolor{blue}{(1.52)}} & 83.96$_{\pm0.21}$\,{\scriptsize\textcolor{blue}{(12.61)}} & 60.10$_{\pm0.43}$\,{\scriptsize\textcolor{blue}{(7.13)}} & 57.38$_{\pm0.35}$\,{\scriptsize\textcolor{blue}{(7.56)}} & 7.15 & 0.59 & 0.36 & \major{0.12} & 1.67 \\
\bottomrule
\end{tabular}%
}
\caption{Performance summary of MU methods under 20\% random data forgetting on CIFAR-100 / DeiT-Tiny and Stanford Cars / ViT-S. Entries are reported as \(a_{\pm b}\), with mean \(a\) and standard deviation \(b\) over independent runs.  The absolute performance gap against Retrained is given in blue parentheses.  Smaller gaps indicate better alignment with Retrained.  Retrain-KD is an oracle baseline that distills directly from the retrained model.  Methods marked with \(\dagger\) were originally proposed for retain-data-aware settings and are run here without retain data.  RTE is the ratio between retraining time and method time, so larger values indicate faster unlearning; the gray row highlights RSF.}
\label{tab:eval1-compact-appendix-settings-random20}
\end{table*}

\subsection{RSF Change-Budget Sensitivity}
\label{sec:appendix-rsf-sensitivity}

RSF uses a change budget \(\rho\), the fraction of forget samples
sent to the changing branch.  The experiments in this section isolate this
parameter: for each setting we fix the RSF target construction and KD
optimization hyperparameters used in the corresponding selected row, vary only
\(\rho\in\{0,0.05,\ldots,1\}\), and average over the available same-split
training seeds.  The shaded regions report one standard deviation.  The
vertical dashed line marks the retrained argmax-change rate; it is shown only
as a diagnostic reference and is not used to choose \(\rho\) at deployment.

\begin{figure*}[t]
    \centering
    \includegraphics[width=0.92\textwidth]{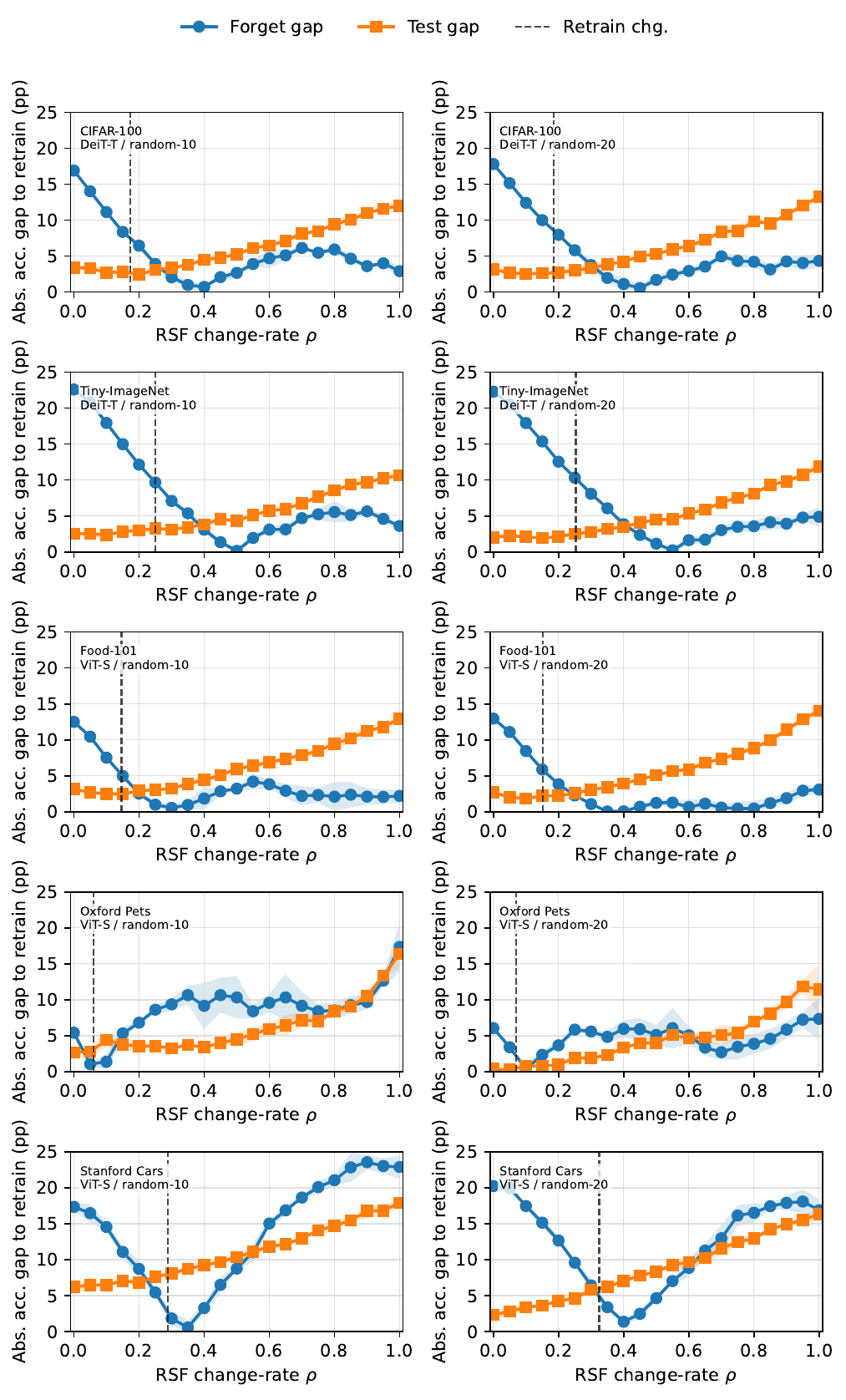}
    \caption{RSF sensitivity to the change budget \(\rho\), reported as
    absolute gaps to retraining in forget accuracy (FA) and test accuracy
    (TA).  Lower is better.  Across settings, increasing \(\rho\) first
    sharply reduces the FA gap while the TA gap changes more gradually; after
    moderate budgets, additional interventions tend to enter an
    over-forgetting regime.}
    \label{fig:appendix-rsf-gap-forget-test}
\end{figure*}

\begin{figure*}[t]
    \centering
    \includegraphics[width=0.92\textwidth]{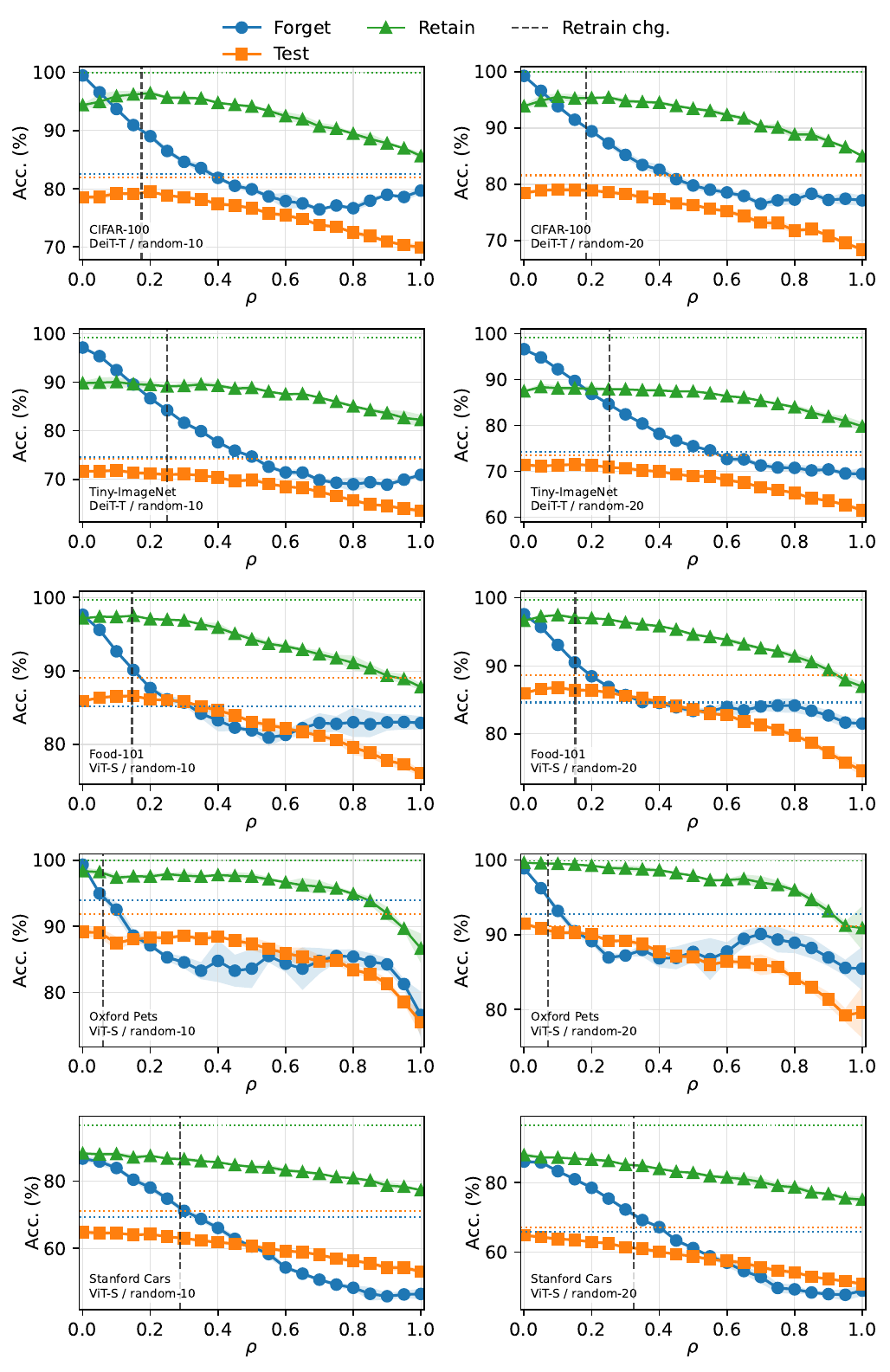}
    \caption{Full RSF accuracy sensitivity.  The curves show forget, retain,
    and test accuracy as \(\rho\) varies, with dotted horizontal lines
    denoting the corresponding retrained references.  Retain accuracy is
    comparatively stable over the useful middle range of \(\rho\), while very
    large budgets can degrade both retain and test utility.}
    \label{fig:appendix-rsf-accuracy-full}
\end{figure*}

\begin{figure*}[t]
    \centering
    \includegraphics[width=0.92\textwidth]{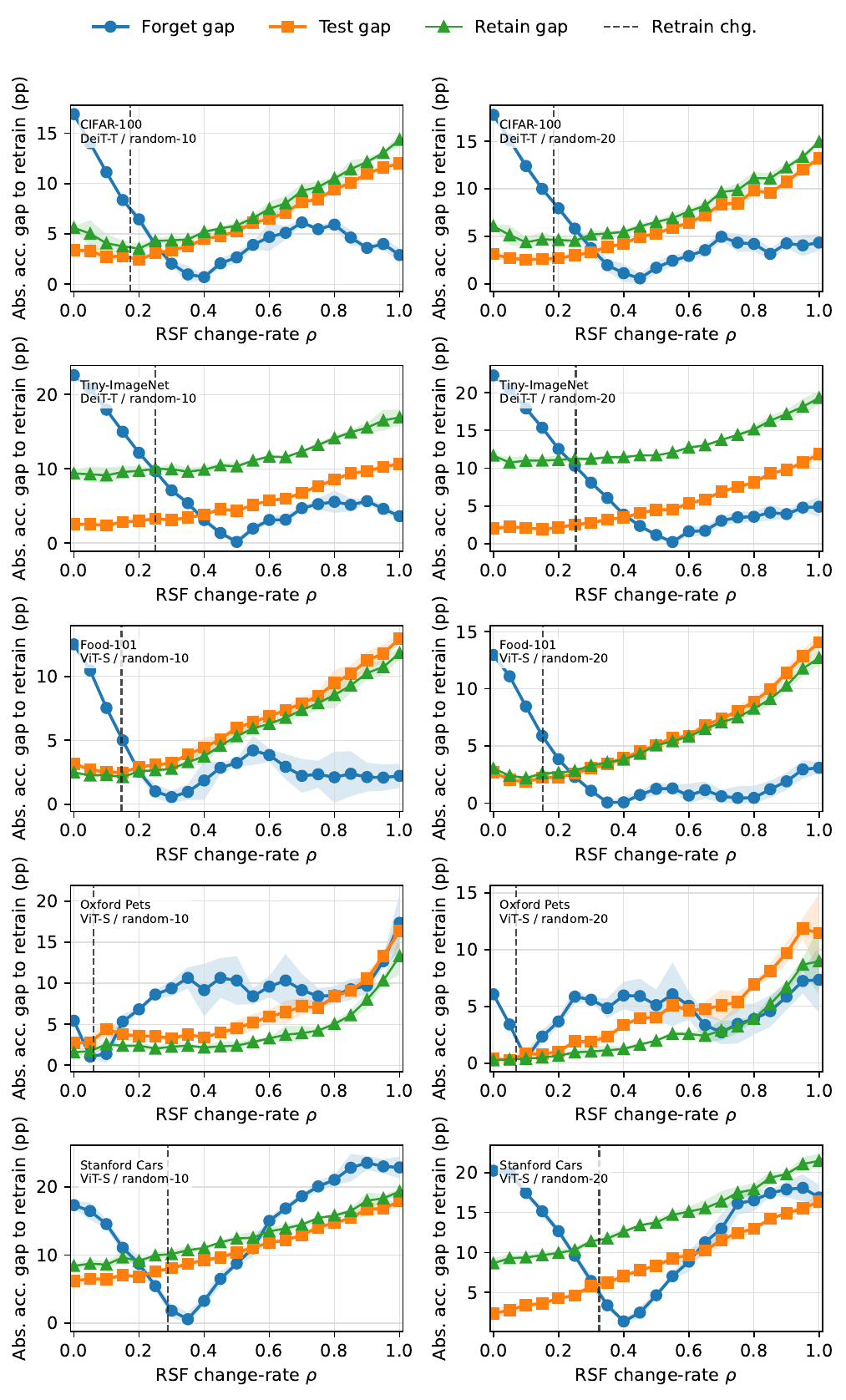}
    \caption{Full RSF accuracy-gap sensitivity, including forget, retain, and
    test gaps to retraining.  This view makes explicit that \(\rho\) controls
    a forgetting--utility tradeoff rather than only forget-set behavior:
    budgets that best match forget accuracy can still increase retain/test
    gaps if pushed too far.}
    \label{fig:appendix-rsf-gap-frt}
\end{figure*}

\begin{figure*}[t]
    \centering
    \includegraphics[width=0.92\textwidth]{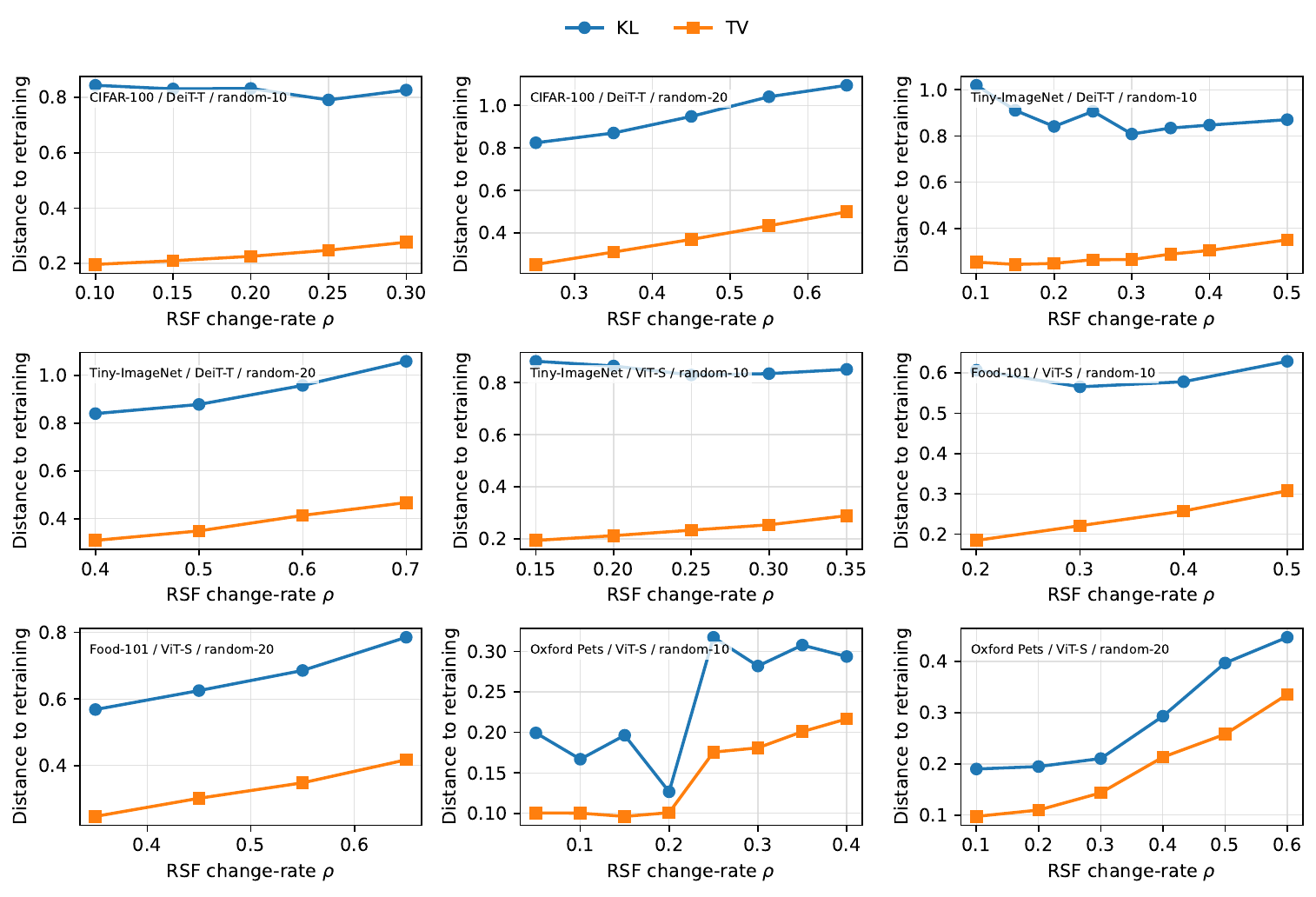}
    \caption{Distributional RSF sensitivity on forget samples.  KL denotes
    \(D_{\mathrm{KL}}(p^R\|p^U)\) and TV denotes total variation to the
    retrained reference.  Distributional alignment usually improves when
    \(\rho\) moves away from under-intervention, but very large budgets are
    not uniformly beneficial, matching the accuracy tradeoff in
    Figures~\ref{fig:appendix-rsf-gap-forget-test}--\ref{fig:appendix-rsf-gap-frt}.}
    \label{fig:appendix-rsf-distribution}
\end{figure*}

Figures~\ref{fig:appendix-rsf-gap-forget-test}--\ref{fig:appendix-rsf-gap-frt}
show the accuracy tradeoff induced by \(\rho\), including forget, retain, and
test behavior; Figure~\ref{fig:appendix-rsf-distribution} reports the
corresponding KL/TV sensitivity on forget samples. The fixed optimization
settings used for the sweeps are the same selected RSF rows reported in the 10\%-deletion
result tables
(Tables~\ref{tab:eval1-compact-main-settings}
and~\ref{tab:eval1-compact-appendix-settings-random10})
and the 20\% result tables
(Tables~\ref{tab:eval1-compact-random20-settings}
and~\ref{tab:eval1-compact-appendix-settings-random20}) and in the corresponding
hyperparameter tables (Tables~\ref{tab:eval1-hp-cifar100_deit},
\ref{tab:eval1-hp-tinyimagenet_deit}, \ref{tab:eval1-hp-food101_vits},
\ref{tab:eval1-hp-oxford_pets_vits}, \ref{tab:eval1-hp-stanford_cars_vits},
and \ref{tab:eval1-hp-tinyimagenet_vits_random10}).

\FloatBarrier

\section{\major{Choosing the change budget without the retrained model}}
\label{app:rho}

\begin{figure}[t]
\centering
\begin{minipage}[t]{0.43\linewidth}
\centering
\includegraphics[width=\linewidth]{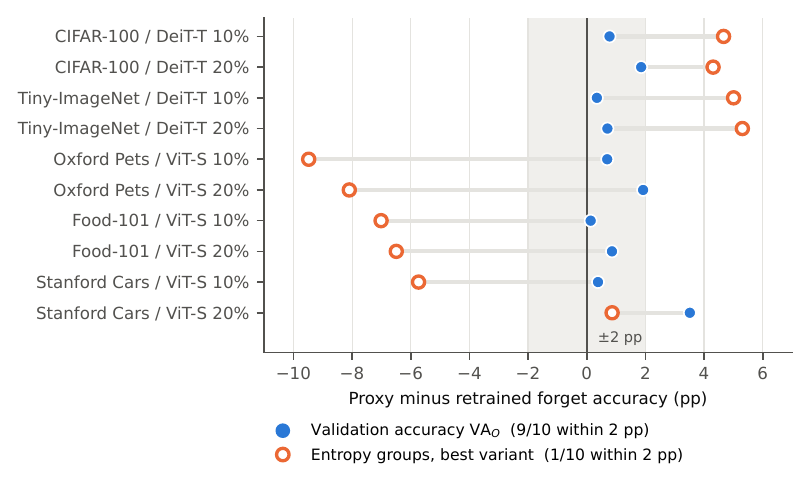}
\caption{Accuracy of the proxies for the retrained forget accuracy: proxy minus $\mathrm{FA}_R$ (pp). The original model's validation accuracy (blue) is within 2 points in 9 of 10 settings; the best entropy-group proxy (orange) in 1 of 10.}
\label{fig:rho-proxy}
\end{minipage}\hfill
\begin{minipage}[t]{0.55\linewidth}
\centering
\includegraphics[width=\linewidth]{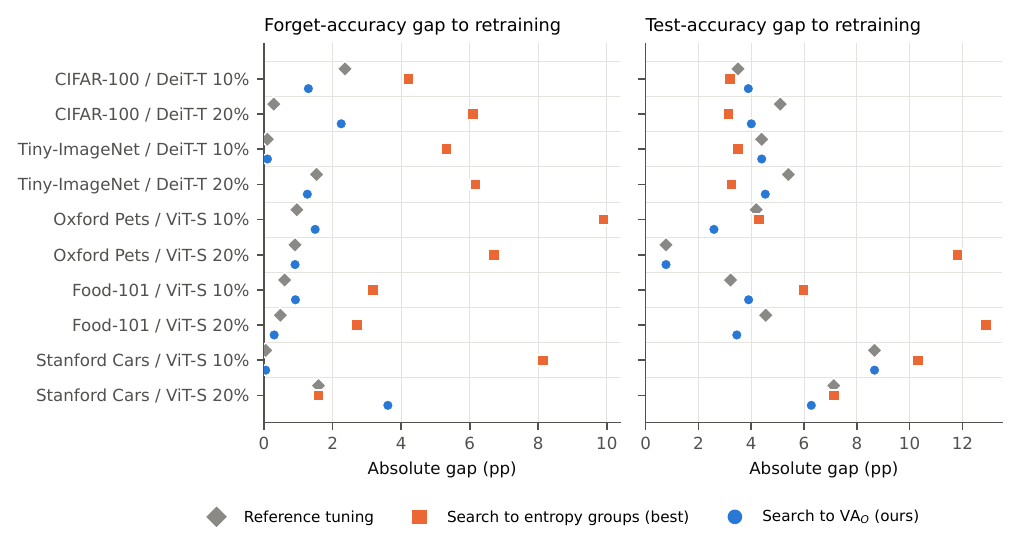}
\caption{Absolute gap to retraining per setting (three seeds). Searching toward the validation proxy (blue) stays close to reference tuning (gray), which uses the retrained model; searching toward the best entropy-group proxy (orange) does not.}
\label{fig:rho-outcome}
\end{minipage}
\end{figure}

\major{\textbf{What is available at deletion time.}\label{app:rho-setting}
In our main results, $\rho$ is selected like every other hyperparameter, by its gap to the retrained model (Section~\ref{sec:experimental-results}). That model does not exist when a deletion request arrives, so we ask whether $\rho$ can be set from what is available then: the original model, the labeled forget samples, and the original model's validation accuracy ($\mathrm{VA}_O$). This is a single number recorded at training time; it reveals no samples and cannot be used as retain data. The labels of the forget samples are needed to measure forget accuracy. In each setting, all approaches below use the same optimizer, learning rate and number of epochs indicated in Tables~\ref{tab:eval1-hp-cifar100_deit}--\ref{tab:eval1-hp-stanford_cars_vits} and differ only in how they choose $\rho$. We report the mean absolute gap to retraining over ten settings and three seeds, with the worst setting in parentheses.

\textbf{Validation accuracy as a proxy for retrained forget accuracy.}\label{app:rho-proxy}
Under random deletion, the forget samples are a random draw from the training pool that the retrained model never sees. It should therefore classify them about as accurately as the validation split, which is another unseen draw from the same pool. Previous work uses similar arguments (e.g., \citep{scrub2023}).

\textbf{Finding $\rho$ by bisection.}\label{app:rho-rule}
The unlearned model, obtained by distilling the original model on the RSF targets (Eq.~\ref{eq:forget-only-kd-objective}), does not reproduce every flip in these targets, so $\rho$ has to be found by measurement. We start at $\rho = 0.5$, distill, and measure the FA of the unlearned model. If it is above the proxy, the model forgot too little and we keep only the larger values of $\rho \in \{0, 0.05, \dots, 1\}$; otherwise only the smaller ones. We repeat from the middle of the remaining range and stop when the FA is within 1 point of the proxy, or after four trials, keeping the closest trial. For example, on CIFAR-100 at 10\% deletion the proxy is $\mathrm{VA}_O = 83.05\%$. The first trial, at $\rho = 0.5$, gives an FA of 80.47\%: this is below the proxy, so the model forgot too much and only $\rho < 0.5$ remains. The second trial, at the middle of that range ($\rho = 0.2$), gives 89.39\%: now the model forgot too little, which leaves $0.25 \le \rho \le 0.45$. The third trial, at $\rho = 0.35$, gives 83.69\%, which is 0.64 points from the proxy, so the search stops after three trials and selects $\rho = 0.35$.

\textbf{Alternatives we compare against.}\label{app:rho-alternatives}
All searched alternatives use the same procedure and change only the value they search toward. Three use retrained models. \emph{Reference tuning} is the $\rho$ of our main results. \emph{Search to $\mathrm{FA}_R$} is given the true retrained forget accuracy, so its distance from our rule is the cost of using a proxy. \emph{$\rho$ from other datasets} reuses the single $\rho$ with the lowest average FA and TA gap on the other datasets, as a practitioner might.

The forget-only alternative uses entropy groups. High-entropy forget samples are the most likely to change prediction under retraining (Section~\ref{sec:understanding-retraining}), so we count them. We cluster the forget samples by their log normalized entropy with $k$-means, take the fraction in the uncertain group as the fraction of predictions retraining would change, and subtract it from the original forget accuracy to obtain a proxy for $\mathrm{FA}_R$, denoted $\widehat{\mathrm{FA}}_H$. We tried six definitions of the uncertain group: the upper cluster of two (\emph{two clusters}); with three clusters, the top one (\emph{high-only}), the top plus half or all of the middle one (\emph{half-middle}, \emph{broad}), or the top plus the middle samples weighted by their runner-up to top-1 probability ratio (\emph{ambiguity-weighted}); and half-middle on a joint clustering of entropy and the probability mass RSF moves to flip a sample (\emph{joint half-middle}). Table~\ref{tab:rho-approaches} reports the best one, high-only.

\textbf{Results.}\label{app:rho-results}
$\mathrm{VA}_O$ is within 2 points of $\mathrm{FA}_R$ in 9 of 10 settings (mean absolute error 1.12; Figure~\ref{fig:rho-proxy}). It slightly overestimates $\mathrm{FA}_R$, more so at 20\% deletion, because the retrained model sees less data; the one miss is Stanford Cars at 20\% (3.52 points). The best entropy proxies are off by 5.7 points on average and within 2 points in 1 of 10 settings; the other four overestimate the changes by 16 to 40 points.
With $\mathrm{VA}_O$, the search reaches the 1-point tolerance in 9 of 10 settings, in 2.7 trials on average. On Oxford Pets at 20\%, one step of 0.05 moves the FA of the unlearned model by about 3 points, so no value lands within tolerance and the closest is kept.
Table~\ref{tab:rho-full} and Figure~\ref{fig:rho-outcome} compare all alternatives. Our rule is within 0.35 points of reference tuning in FA gap, slightly better in TA gap, and 0.4 points from searching toward the true $\mathrm{FA}_R$. With the same search, every entropy proxy is at least 4 points worse, since the search only reaches the value it is given. A $\rho$ reused from other datasets misses by 3.4 points: the selected $\rho$ ranges from 0.05 on Oxford Pets to 0.5 on Tiny-ImageNet.

\textbf{Limitation.}
The proxy assumes random deletion: for class-wise or user-specific forget sets, $\mathrm{VA}_O$ does not predict the retrained forget accuracy.}

\begin{table}[t]
\centering
\footnotesize
\setlength{\tabcolsep}{5pt}
\caption{\major{All ways of choosing $\rho$ we evaluated (ten settings). Mean absolute gap to retraining in pp over three seeds, worst setting in parentheses. \emph{Search to X}: start at $\rho = 0.5$ and bisect until the FA of the unlearned model is within 1 point of X, for at most four trials. \emph{Trials}: distillation runs of the search, mean (max). \emph{Hits}: settings where the search reached the 1-point tolerance. Entropy variants are defined in Appendix~\ref{app:rho-alternatives}.}}
\label{tab:rho-full}
\begin{tabular}{@{}lcccc@{}}
\toprule
Approach & FA gap $\downarrow$ & TA gap $\downarrow$ & Trials & Hits \\
\midrule
\multicolumn{5}{@{}l}{\emph{Using the retrained models}} \\
\quad Reference tuning & 0.88 {\scriptsize(2.36)} & 4.69 {\scriptsize(8.67)} & -- & -- \\
\quad Search to $\mathrm{FA}_R$ & 0.82 {\scriptsize(1.59)} & 4.72 {\scriptsize(8.67)} & 3.2 (4) & 7/10 \\
\quad $\rho$ from other datasets & 3.41 {\scriptsize(10.22)} & 4.63 {\scriptsize(9.20)} & -- & -- \\
\midrule
\multicolumn{5}{@{}l}{\emph{Search to entropy groups} ($\widehat{\mathrm{FA}}_H$)} \\
\quad two clusters & 8.49 {\scriptsize(22.93)} & 11.55 {\scriptsize(16.72)} & 4.0 (4) & 0/10 \\
\quad high-only (Table~\ref{tab:rho-approaches}) & 5.40 {\scriptsize(9.90)} & 6.55 {\scriptsize(12.89)} & 3.8 (4) & 5/10 \\
\quad half-middle & 8.49 {\scriptsize(22.93)} & 11.55 {\scriptsize(16.72)} & 3.9 (4) & 1/10 \\
\quad broad & 8.49 {\scriptsize(22.93)} & 11.55 {\scriptsize(16.72)} & 4.0 (4) & 0/10 \\
\quad ambiguity-weighted & 5.40 {\scriptsize(9.90)} & 6.55 {\scriptsize(12.89)} & 3.8 (4) & 4/10 \\
\quad joint half-middle & 7.65 {\scriptsize(16.23)} & 10.84 {\scriptsize(13.13)} & 3.8 (4) & 2/10 \\
\midrule
\rowcolor{gray!12} Search to $\mathrm{VA}_O$ & 1.22 {\scriptsize(3.61)} & 4.25 {\scriptsize(8.67)} & 2.7 (4) & 9/10 \\
\bottomrule
\end{tabular}
\end{table}

\clearpage

\section{\major{White-box membership audit}}
\label{app:whitebox-audit}

\major{
RSF approximates the retrained outputs on forget samples. Here we test whether forget samples remain distinguishable from unseen samples in the \emph{internal representations} of the unlearned model, with the retrained models as control.

\textbf{Setting.} We audit Tiny-ImageNet / DeiT-T and Food-101 / ViT-S at 10\% random deletion. Members are forget samples and non-members are validation samples, balanced by class (8{,}500 of each on Tiny-ImageNet, 6{,}439 on Food-101). We compare the original model, retrained models, RSF and Retrain-KD, which distills from the retrained model on the forget set only. Since the retrained models never saw the forget samples, every test should be at chance on them.

\textbf{Loss attack (control, output only).} The same protocol with the per-sample loss as the only input \citep{yeom2018privacy}; it is the output-level control.

\textbf{Representation attack.} Following white-box membership inference, which feeds the activations of internal layers to a learned attack model \citep{nasr2019comprehensive,leino2020stolen}, the attack receives only internal representations: the class token after each of the last three transformer blocks and the input of the classification head, with no access to outputs or loss. Each representation is summarized by its cosine similarity to the mean of its class and its Mahalanobis distance to a class-conditional Gaussian \citep{lee2018simple}, both estimated on half of the test set, which is used neither as members nor as non-members. The attack is a logistic regression (linear) or a one-hidden-layer MLP with 64 units, trained and evaluated with ten-fold cross-validation as in U-MIA \citep{scrub2023,deepunlearn2025}.

\textbf{Recovery test.} Following \citet{jeon2026information}, we freeze the encoder of each model, replace its classification head with a newly initialized one, and train only the new head on a random 2\% of the retain set; the optimization settings, not reported in that work, are ours (Adam, learning rate $10^{-3}$, 20 epochs, batch size 256, no early stopping). We report the accuracy of the recovered model on forget samples and its gap to the accuracy on unseen validation samples. Drawing the 2\% from the whole training set, or evaluating on the full forget and validation sets, changes the results by at most 0.3 points.

\begin{table}[h]
\centering
\footnotesize
\setlength{\tabcolsep}{3.5pt}
\caption{\major{White-box membership audit (10\% random deletion). Mean $\pm$ SD over three seeds; the original model has one seed. \emph{Top:} AUROC of an attack separating forget samples from unseen samples (0.5 is chance). \emph{Bottom:} after recovering a new head on the frozen encoder, accuracy on forget samples (FA, \%) and its gap to the accuracy on unseen samples (pp; 0 means no difference).}}
\label{tab:whitebox}
\begin{tabular}{@{}llcccc@{}}
\toprule
Setting & Test & Original & Retrained & Retrain-KD & RSF \\
\midrule
\multicolumn{6}{@{}c}{\emph{Membership attacks (AUROC)}} \\
\midrule
Tiny-ImageNet / DeiT-T & Loss & 0.630 & 0.502\sd{0.001} & 0.546\sd{0.003} & 0.570\sd{0.003} \\
 & Representations, linear & 0.645 & 0.498\sd{0.003} & 0.548\sd{0.003} & 0.553\sd{0.009} \\
 & Representations, MLP & 0.667 & 0.496\sd{0.005} & 0.554\sd{0.006} & 0.564\sd{0.015} \\
\addlinespace
Food-101 / ViT-S & Loss & 0.614 & 0.498\sd{0.009} & 0.564\sd{0.001} & 0.578\sd{0.003} \\
 & Representations, linear & 0.592 & 0.499\sd{0.001} & 0.553\sd{0.002} & 0.562\sd{0.002} \\
 & Representations, MLP & 0.602 & 0.492\sd{0.002} & 0.548\sd{0.005} & 0.559\sd{0.004} \\
\midrule
\multicolumn{6}{@{}c}{\emph{Recovery test: new head on the frozen encoder}} \\
\midrule
Tiny-ImageNet / DeiT-T & FA after recovery (\%) & 96.5 & 72.3\sd{0.2} & 73.6\sd{0.4} & 74.0\sd{0.3} \\
 & Forget $-$ unseen (pp) & 23.4 & $-$0.2\sd{0.4} & 5.0\sd{0.4} & 6.8\sd{0.1} \\
\addlinespace
Food-101 / ViT-S & FA after recovery (\%) & 97.6 & 82.3\sd{0.2} & 83.4\sd{0.5} & 84.3\sd{0.3} \\
 & Forget $-$ unseen (pp) & 15.2 & 0.4\sd{0.4} & 6.3\sd{0.3} & 6.7\sd{0.2} \\
\bottomrule
\end{tabular}
\end{table}

\textbf{Results.} Table~\ref{tab:whitebox} shows that all tests are at chance on the retrained models, and that RSF substantially reduces the membership signal of the original model. On the representation attacks, AUROC drops from 0.645 to 0.553 on Tiny-ImageNet (0.498 for the retrained models) and from 0.592 to 0.562 on Food-101. In the recovery test, where a new head is trained on the frozen encoder, RSF recovers forget samples within 2 points of the retrained models in both settings, against 24 and 15 points above them for the original model. Its gap to unseen samples (about 7 points) comes mostly from the unseen side: compared with the retrained models, its accuracy on unseen samples is 4--5 points lower, while its forget accuracy is less than 2 points higher. Retrain-KD distills the original model on the forget set, like RSF, but toward the retrained outputs themselves instead of RSF's synthetic targets; it thus shows what forget-set distillation achieves when the targets match the retrained outputs exactly. RSF stays close to it in every test, with representation attacks within 0.01 AUROC, and Retrain-KD also remains distinguishable from the retrained models. The residual signal is therefore not specific to RSF: distilling an unlearned model from exact retrained outputs on forget samples does not make the internal representations indistinguishable from those of the retrained models. 
}
\clearpage
\section{Selected hyperparameters per setting}
\label{app:hp-section}
Tables~\ref{tab:eval1-hp-cifar100_deit}-~\ref{tab:eval1-hp-stanford_cars_vits} list, for each setting, the hyperparameters selected for every method.

\begin{table*}[h]
\centering
\footnotesize
\setlength{\tabcolsep}{4pt}
\caption{Selected hyperparameters for CIFAR-100 / DeiT-Tiny.}
\label{tab:eval1-hp-cifar100_deit}
\begin{tabular}{@{}lccccl@{}}
\toprule
Method & Opt. & Ep. & LR & WD & Method-specific HPs \\
\midrule
\multicolumn{6}{@{}c}{\emph{10\% random deletion}} \\
\midrule
Retrain-KD & adamw & 10 & 1e-04 & 0 & -- \\
QUIT\textsuperscript{$\dagger$} & adamw & 10 & 1e-05 & 0 & tau=1, variant=logits\_min \\
UniLogit\textsuperscript{$\dagger$} & adamw & 3 & 1e-05 & 0 & tau=1 \\
UNDIAL & adamw & 10 & 1e-04 & 0 & \(\gamma\)=8, tau=1 \\
SalUn\textsuperscript{$\dagger$} & adamw & 1 & 3e-05 & 0 & mask=0.3 \\
NegGrad & adamw & 5 & 3e-04 & 0 & -- \\
RL & adamw & 1 & 3e-05 & 0 & -- \\
TLN & adam & 1 & 1e-05 & 1e-05 & delta=0, lambda=1 \\
JiT & sgd & 1 & 0.022 & 0 & sigma=0.09, pert.=25 \\
\major{MUpHT} & \major{--} & \major{--} & \major{--} & \major{--} & \major{\(k=64,\,\alpha=1.0\)} \\
\major{MU-MIs} & \major{adam} & \major{\(\leq 10\)} & \major{1e-05} & \major{0.0005} & \major{weight=0.5, stop=4, batch=32} \\
RSF & adamw & 10 & 1e-04 & 0 & \(\rho\)=0.3 \\
\midrule
\multicolumn{6}{@{}c}{\emph{20\% random deletion}} \\
\midrule
Retrain-KD & adamw & 10 & 1e-04 & 0 & -- \\
QUIT\textsuperscript{$\dagger$} & adamw & 5 & 3e-05 & 0 & tau=1, variant=logits\_min \\
UniLogit\textsuperscript{$\dagger$} & adamw & 3 & 1e-04 & 0 & tau=1 \\
UNDIAL & adamw & 10 & 1e-04 & 0 & \(\gamma\)=8, tau=1 \\
SalUn\textsuperscript{$\dagger$} & adamw & 1 & 3e-05 & 0 & mask=0.05 \\
NegGrad & adamw & 3 & 3e-06 & 0 & -- \\
RL & adamw & 3 & 3e-05 & 0 & -- \\
TLN & adamw & 5 & 3e-05 & 0 & delta=0.5, lambda=0.5 \\
JiT & sgd & 5 & 1e-04 & 0 & sigma=0.05, pert.=3 \\
\major{MUpHT} & \major{--} & \major{--} & \major{--} & \major{--} & \major{\(k=72,\,\alpha=1.0\)} \\
\major{MU-MIs} & \major{adam} & \major{\(\leq 10\)} & \major{1.05e-05} & \major{0.0005} & \major{weight=0.5, stop=4, batch=32} \\
RSF & adamw & 10 & 1e-04 & 0 & \(\rho\)=0.45 \\
\bottomrule
\end{tabular}
\end{table*}

\begin{table*}[t]
\centering
\footnotesize
\setlength{\tabcolsep}{4pt}
\caption{Selected hyperparameters for Tiny-ImageNet / DeiT-Tiny.}
\label{tab:eval1-hp-tinyimagenet_deit}
\begin{tabular}{@{}lccccl@{}}
\toprule
Method & Opt. & Ep. & LR & WD & Method-specific HPs \\
\midrule
\multicolumn{6}{@{}c}{\emph{10\% random deletion}} \\
\midrule
Retrain-KD & adamw & 10 & 3e-05 & 0 & -- \\
QUIT\textsuperscript{$\dagger$} & adamw & 10 & 1e-05 & 0 & tau=1, variant=logits\_min \\
UniLogit\textsuperscript{$\dagger$} & adamw & 5 & 3e-05 & 0 & tau=1 \\
UNDIAL & adamw & 3 & 3e-05 & 0 & \(\gamma\)=12, tau=1 \\
SalUn\textsuperscript{$\dagger$} & adamw & 3 & 1e-05 & 0 & mask=0.3 \\
NegGrad & adamw & 1 & 1e-05 & 0 & -- \\
RL & adamw & 3 & 1e-05 & 0 & -- \\
TLN & adam & 5 & 3e-05 & 1e-05 & delta=0.005, lambda=3 \\
JiT & sgd & 1 & 0.006 & 0 & sigma=0.1, pert.=25 \\
\major{MUpHT} & \major{--} & \major{--} & \major{--} & \major{--} & \major{\(k=104,\,\alpha=1.0\)} \\
\major{MU-MIs} & \major{adam} & \major{\(\leq 20\)} & \major{1e-5} & \major{0.0005} & \major{weight=1, stop=4, batch=32} \\
RSF & adamw & 10 & 1e-04 & 0 & \(\rho\)=0.5 \\
\midrule
\multicolumn{6}{@{}c}{\emph{20\% random deletion}} \\
\midrule
Retrain-KD & adamw & 5 & 1e-04 & 0 & -- \\
QUIT\textsuperscript{$\dagger$} & adamw & 3 & 3e-05 & 0 & tau=1, variant=logits\_min \\
UniLogit\textsuperscript{$\dagger$} & adamw & 3 & 1e-05 & 0 & tau=1 \\
UNDIAL & adamw & 3 & 1e-05 & 0 & \(\gamma\)=10, tau=1 \\
SalUn\textsuperscript{$\dagger$} & adamw & 1 & 1e-05 & 0 & mask=0.3 \\
NegGrad & adamw & 5 & 1e-05 & 0 & -- \\
RL & adamw & 1 & 1e-05 & 0 & -- \\
TLN & adam & 1 & 1e-04 & 1e-05 & delta=0.05, lambda=3 \\
JiT & sgd & 1 & 0.003 & 0 & sigma=0.1, pert.=25 \\
\major{MUpHT} & \major{--} & \major{--} & \major{--} & \major{--} & \major{\(k=104,\,\alpha=1.0\)} \\
\major{MU-MIs} & \major{adam} & \major{\(\leq 10\)} & \major{1e-05} & \major{0.0005} & \major{weight=1, stop=4, batch=32} \\
RSF & adamw & 10 & 1e-04 & 0 & \(\rho\)=0.6 \\
\bottomrule
\end{tabular}
\end{table*}

\begin{table*}[t]
\centering
\footnotesize
\setlength{\tabcolsep}{4pt}
\caption{Selected hyperparameters for Food-101 / ViT-S.}
\label{tab:eval1-hp-food101_vits}
\begin{tabular}{@{}lccccl@{}}
\toprule
Method & Opt. & Ep. & LR & WD & Method-specific HPs \\
\midrule
\multicolumn{6}{@{}c}{\emph{10\% random deletion}} \\
\midrule
Retrain-KD & adamw & 3 & 1e-04 & 0.05 & -- \\
QUIT\textsuperscript{$\dagger$} & adamw & 3 & 3e-05 & 0 & tau=1, variant=logits\_min \\
UniLogit\textsuperscript{$\dagger$} & adamw & 5 & 3e-05 & 0 & tau=1 \\
UNDIAL & adamw & 5 & 3e-05 & 0 & \(\gamma\)=10, tau=1 \\
SalUn\textsuperscript{$\dagger$} & adamw & 1 & 3e-05 & 0 & mask=0.05 \\
NegGrad & adamw & 10 & 1e-06 & 0 & -- \\
RL & adamw & 3 & 3e-05 & 0 & -- \\
TLN & adamw & 5 & 1e-05 & 0 & delta=0.5, lambda=1 \\
JiT & adamw & 3 & 1e-06 & 0 & sigma=0.05, pert.=3 \\
\major{MUpHT} & \major{--} & \major{--} & \major{--} & \major{--} & \major{\(k=56,\,\alpha=1.0\)} \\
\major{MU-MIs} & \major{adam} & \major{\(\leq 10\)} & \major{1e-5} & \major{0.0005} & \major{weight=0.27, stop=4, batch=32} \\
RSF & adamw & 3 & 1e-04 & 0 & \(\rho\)=0.3 \\
\midrule
\multicolumn{6}{@{}c}{\emph{20\% random deletion}} \\
\midrule
Retrain-KD & adamw & 10 & 3e-05 & 0.05 & -- \\
QUIT\textsuperscript{$\dagger$} & adamw & 3 & 3e-05 & 0 & tau=1, variant=logits\_min \\
UniLogit\textsuperscript{$\dagger$} & adamw & 5 & 1e-04 & 0 & tau=1 \\
UNDIAL & adamw & 5 & 3e-05 & 0 & \(\gamma\)=10, tau=1 \\
SalUn\textsuperscript{$\dagger$} & adamw & 1 & 3e-05 & 0 & mask=0.05 \\
NegGrad & adamw & 5 & 1e-06 & 0 & -- \\
RL & adamw & 5 & 3e-05 & 0 & -- \\
TLN & adamw & 3 & 3e-05 & 0 & delta=0.5, lambda=1 \\
JiT & sgd & 1 & 0.001 & 0 & sigma=0.05, pert.=3 \\
\major{MUpHT} & \major{--} & \major{--} & \major{--} & \major{--} & \major{\(k=56,\,\alpha=1.0\)} \\
\major{MU-MIs} & \major{adam} & \major{\(\leq 10\)} & \major{1.7e-05} & \major{0.0005} & \major{weight=0.5, stop=4, batch=32} \\
RSF & adamw & 3 & 1e-04 & 0 & \(\rho\)=0.45 \\
\bottomrule
\end{tabular}
\end{table*}

\begin{table*}[t]
\centering
\footnotesize
\setlength{\tabcolsep}{4pt}
\caption{Selected hyperparameters for Oxford-IIIT Pets / ViT-S.}
\label{tab:eval1-hp-oxford_pets_vits}
\begin{tabular}{@{}lccccl@{}}
\toprule
Method & Opt. & Ep. & LR & WD & Method-specific HPs \\
\midrule
\multicolumn{6}{@{}c}{\emph{10\% random deletion}} \\
\midrule
Retrain-KD & adamw & 5 & 1e-04 & 0 & -- \\
QUIT\textsuperscript{$\dagger$} & adamw & 3 & 3e-05 & 0 & tau=1, variant=logits\_min \\
UniLogit\textsuperscript{$\dagger$} & adamw & 3 & 3e-05 & 0 & tau=1 \\
UNDIAL & adamw & 3 & 1e-04 & 0 & \(\gamma\)=4, tau=1 \\
SalUn\textsuperscript{$\dagger$} & adamw & 3 & 3e-05 & 0 & mask=0.2 \\
NegGrad & adamw & 10 & 3e-06 & 0 & -- \\
RL & adamw & 3 & 3e-05 & 0 & -- \\
TLN & adamw & 5 & 1e-05 & 0 & delta=0.5, lambda=1 \\
JiT & adamw & 3 & 1e-05 & 0 & sigma=0.05, pert.=1 \\
\major{MUpHT} & \major{--} & \major{--} & \major{--} & \major{--} & \major{\(k=24,\,\alpha=0.9\)} \\
\major{MU-MIs} & \major{adam} & \major{\(\leq 10\)} & \major{5e-5} & \major{0.0005} & \major{weight=0.27, stop=4, batch=32} \\
RSF & adamw & 5 & 1e-04 & 0 & \(\rho\)=0.1 \\
\midrule
\multicolumn{6}{@{}c}{\emph{20\% random deletion}} \\
\midrule
Retrain-KD & adamw & 10 & 3e-05 & 0 & -- \\
QUIT\textsuperscript{$\dagger$} & adamw & 10 & 3e-05 & 0 & tau=1, variant=logits\_min \\
UniLogit\textsuperscript{$\dagger$} & adamw & 3 & 3e-05 & 0 & tau=1 \\
UNDIAL & adamw & 10 & 1e-04 & 0 & \(\gamma\)=6, tau=1 \\
SalUn\textsuperscript{$\dagger$} & adamw & 1 & 1e-04 & 0 & mask=0.1 \\
NegGrad & adamw & 3 & 1e-05 & 0 & -- \\
RL & adamw & 3 & 3e-05 & 0 & -- \\
TLN & adamw & 3 & 1e-05 & 0 & delta=0.5, lambda=0.5 \\
JiT & adamw & 5 & 3e-06 & 0 & sigma=0.1, pert.=3 \\
\major{MUpHT} & \major{--} & \major{--} & \major{--} & \major{--} & \major{\(k=72,\,\alpha=0.9\)} \\
\major{MU-MIs} & \major{adam} & \major{\(\leq 10\)} & \major{2e-05} & \major{0.0005} & \major{weight=0.27, stop=4, batch=32} \\
RSF & adamw & 10 & 3e-05 & 0 & \(\rho\)=0.1 \\
\bottomrule
\end{tabular}
\end{table*}

\begin{table*}[t]
\centering
\footnotesize
\setlength{\tabcolsep}{4pt}
\caption{Selected hyperparameters for Stanford Cars / ViT-S.}
\label{tab:eval1-hp-stanford_cars_vits}
\begin{tabular}{@{}lccccl@{}}
\toprule
Method & Opt. & Ep. & LR & WD & Method-specific HPs \\
\midrule
\multicolumn{6}{@{}c}{\emph{10\% random deletion}} \\
\midrule
Retrain-KD & adamw & 10 & 1e-04 & 0 & -- \\
QUIT\textsuperscript{$\dagger$} & adamw & 10 & 3e-05 & 0 & tau=1, variant=logits\_min \\
UniLogit\textsuperscript{$\dagger$} & adamw & 3 & 3e-05 & 0 & tau=1 \\
UNDIAL & adamw & 10 & 3e-05 & 0 & \(\gamma\)=14, tau=1 \\
SalUn\textsuperscript{$\dagger$} & adamw & 3 & 3e-05 & 0 & mask=0.05 \\
NegGrad & adamw & 3 & 1e-05 & 0 & -- \\
RL & adamw & 10 & 1e-04 & 0 & -- \\
TLN & adamw & 5 & 3e-05 & 0 & delta=0.5, lambda=0.5 \\
JiT & adamw & 5 & 3e-06 & 0 & sigma=0.05, pert.=1 \\
\major{MUpHT} & \major{--} & \major{--} & \major{--} & \major{--} & \major{\(k=64,\,\alpha=1.0\)} \\
\major{MU-MIs} & \major{adam} & \major{\(\leq 10\)} & \major{2e-05} & \major{0.0005} & \major{weight=0.27, stop=4, batch=32} \\
RSF & adamw & 10 & 1e-04 & 0 & \(\rho\)=0.35 \\
\midrule
\multicolumn{6}{@{}c}{\emph{20\% random deletion}} \\
\midrule
Retrain-KD & adamw & 10 & 1e-04 & 0 & -- \\
QUIT\textsuperscript{$\dagger$} & adamw & 5 & 3e-05 & 0 & tau=1, variant=logits\_min \\
UniLogit\textsuperscript{$\dagger$} & adamw & 5 & 1e-04 & 0 & tau=1 \\
UNDIAL & adamw & 5 & 1e-04 & 0 & \(\gamma\)=8, tau=1 \\
SalUn\textsuperscript{$\dagger$} & adamw & 1 & 3e-05 & 0 & mask=0.1 \\
NegGrad & adamw & 10 & 1e-06 & 0 & -- \\
RL & adamw & 5 & 3e-05 & 0 & -- \\
TLN & adamw & 3 & 1e-04 & 0 & delta=0.5, lambda=0.5 \\
JiT & adamw & 3 & 3e-06 & 0 & sigma=0.05, pert.=1 \\
\major{MUpHT} & \major{--} & \major{--} & \major{--} & \major{--} & \major{\(k=72,\,\alpha=1.0\)} \\
\major{MU-MIs} & \major{adam} & \major{\(\leq 10\)} & \major{2e-05} & \major{0.0005} & \major{weight=0.27, stop=4, batch=32} \\
RSF & adamw & 10 & 1e-04 & 0 & \(\rho\)=0.4 \\
\bottomrule
\end{tabular}
\end{table*}

\begin{table*}[t]
\centering
\scriptsize
\setlength{\tabcolsep}{3pt}
\resizebox{0.85\textwidth}{!}{%
\begin{tabular}{lccccc}
\toprule
Method & Opt. & Ep. & LR & WD & Method-specific HPs \\
\midrule
Retrain-KD & adamw & 3 & 1e-04 & 0 & -- \\
QUIT\textsuperscript{$\dagger$} & adamw & 5 & 1e-05 & 0 & tau=1, variant=logits\_min \\
UniLogit\textsuperscript{$\dagger$} & adamw & 3 & 1e-05 & 0 & tau=1 \\
UNDIAL & adamw & 3 & 3e-05 & 0 & \(\gamma\)=10, tau=1 \\
SalUn\textsuperscript{$\dagger$} & adamw & 1 & 1e-05 & 0 & mask=0.3 \\
NegGrad & adamw & 1 & 3e-05 & 0 & -- \\
RL & adamw & 1 & 1e-05 & 0 & -- \\
TLN & adam & 10 & 1e-05 & 1e-05 & delta=0, lambda=3 \\
JiT & sgd & 1 & 0.006 & 0 & sigma=0.05, pert.=10 \\
\major{MUpHT} & \major{--} & \major{--} & \major{--} & \major{--} & \major{\(k=120,\,\alpha=1.0\)} \\
\major{MU-MIs} & \major{adam} & \major{\(\leq 10\)} & \major{1.8e-05} & \major{0.0005} & \major{weight=0.27, stop=4, batch=32} \\
RSF & adamw & 3 & 1e-04 & 0 & \(\rho\)=0.35 \\
\bottomrule
\end{tabular}%
}
\caption{Selected hyperparameters for Tiny-ImageNet / ViT-S / random-10.}
\label{tab:eval1-hp-tinyimagenet_vits_random10}
\end{table*}

\end{document}